\documentclass{article}

\usepackage{microtype}
\usepackage{graphicx}
\usepackage{subcaption}
\usepackage{booktabs} 

\usepackage{hyperref}

\usepackage[preprint]{icml2027}
\hypersetup{pdfsubject={Preprint}}

\usepackage{amsmath}
\usepackage{amssymb}
\usepackage{mathtools}
\usepackage{amsthm}
\usepackage{enumitem}
\usepackage{array}
\usepackage{placeins}   
\usepackage{algorithm}    
\usepackage{algorithmic}

\newcommand{\E}{\mathbb{E}}
\newcommand{\Var}{\operatorname{Var}}
\newcommand{\Cov}{\operatorname{Cov}}
\newcommand{\sd}{\operatorname{sd}}
\newcommand{\cG}{\mathcal{G}}
\newcommand{\cT}{\mathcal{T}}
\newcommand{\cA}{\mathcal{A}}
\newcommand{\one}{\mathbf{1}}
\newcommand{\ind}{\mathbb{I}}
\newcommand{\R}{\mathbb{R}}
\newcommand{\thetapost}{\theta_{\mathrm{post}}}
\newcommand{\thetaE}{\bar\theta_{E}}
\newcommand{\Sboot}{\Sigma_{\mathrm{boot}}}
\newcommand{\Op}{O_p}
\newcommand{\op}{o_p}
\providecommand{\argmin}{\operatorname*{arg\,min}}
\DeclareUnicodeCharacter{2212}{\ensuremath{-}}
\newcommand{\method}{ARES}
\newcommand{\methodc}{ARES-C}

\usepackage[capitalize,noabbrev]{cleveref}
\crefname{assumption}{Assumption}{Assumptions}   

\graphicspath{{figures/}}

\theoremstyle{plain}
\newtheorem{theorem}{Theorem}[section]
\newtheorem{proposition}[theorem]{Proposition}
\newtheorem{lemma}[theorem]{Lemma}
\newtheorem{corollary}[theorem]{Corollary}
\theoremstyle{definition}

\newtheorem{assumption}[theorem]{Assumption}
\theoremstyle{remark}

\icmltitlerunning{On Candidate-Specific Bias for ATE Estimator Selection}

\begin{document}

\twocolumn[
  \icmltitle{On Candidate-Specific Bias for ATE Estimator Selection}

  \icmlsetsymbol{cor}{\ensuremath{\dagger}}
  \begin{icmlauthorlist}
    \icmlauthor{Yile Jiang}{thu}
    \icmlauthor{Yiyan Huang}{gbu,cor}
    \icmlauthor{Xing Yan}{bimsa,cor}
  \end{icmlauthorlist}

  \icmlaffiliation{thu}{Qiuzhen College, Tsinghua University, Beijing 100084, China}
  \icmlaffiliation{gbu}{School of Computing and Information Technology, Great Bay University, Dongguan 523808, China}
  \icmlaffiliation{bimsa}{Beijing Institute of Mathematical Sciences and Applications, Beijing 101408, China}

  \icmlcorrespondingauthor{Yiyan Huang}{\href{mailto:huangyiyan@gbu.edu.cn}{huangyiyan@gbu.edu.cn}}
  \icmlcorrespondingauthor{Xing Yan}{\href{mailto:yanxing@bimsa.cn}{yanxing@bimsa.cn}}

  \icmlkeywords{causal inference, average treatment effect, estimator selection, machine learning}

  \vskip 0.3in
]

\printAffiliationsAndNotice{\textsuperscript{\ensuremath{\dagger}}Corresponding authors.\enspace}

\begin{abstract}
Estimators of the average treatment effect (ATE) often disagree on the same
observational data, yet the true ATE is unknown. Many selection methods
infer bias from a reference ATE, agreement among candidates, or simulations.
The observed data alone cannot tell us which bias surrogate to trust. We
show that an outcome model can estimate the ATE poorly yet evaluate a
candidate's bias accurately. Bias is the difference between the candidate's
conditional expectation and the ATE. When the same model estimates both, its
errors can cancel. Our method, Augmented Risk Estimation for Selection
(\method{}), uses each candidate's outcome weights and the model's
predictions to estimate bias. \method{} updates the bias estimates using
pairwise differences between candidate estimates and selects the candidate
with the lowest estimated conditional risk. For candidates affine in the
outcomes of a separate evaluation sample, we trace initial bias-estimation
errors through this update to bound selection regret under independent
outcome redraws. On each of three held-out test suites, using CausalPFN as
the outcome model in \method{} yields lower normalized regret than using it
to supply a reference ATE or simulate data.
\end{abstract}

\section{Introduction}
\label{sec:intro}

The average treatment effect (ATE) is a central target of causal inference in
medicine, economics, and policy evaluation
\citep{rubin1974estimating,imbens2015causal,hernan2020causal}. Under
unconfoundedness and overlap, it is identified from observational data
\citep{rosenbaum1983central}, and researchers can estimate it via regression
adjustment, matching, inverse probability weighting, augmented inverse
probability weighting (AIPW), other doubly robust methods, and their
machine-learning variants
\citep{robins1994estimation,imbens2004nonparametric,chernozhukov2018double,balazadeh2025causalpfn}.
Most of these methods require fitting nuisance functions (an outcome regression,
a propensity score, or both), and each choice of learner yields a distinct
candidate, so even AIPW alone generates a large pool of estimators. On the same
observational dataset, however, these candidates often disagree sharply
\citep{lalonde1986evaluating,dorie2019automated}, so the reported effect depends
heavily on which estimator is chosen. Because counterfactual outcomes are never
observed, the true ATE is unknown and cannot settle this disagreement
\citep{holland1986statistics}. \textbf{\emph{How, then, should we choose an ATE
estimator?}}

\begin{figure}[t]
  \centering
  \IfFileExists{figures/fig1_gap_v2.pdf}{%
    \includegraphics[width=\columnwidth]{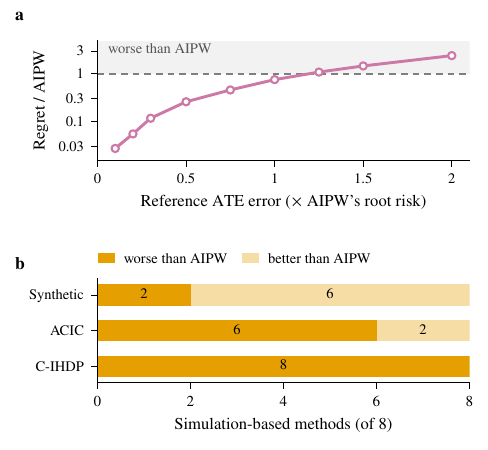}%
  }{%
    \fbox{\parbox[c][3.0in][c]{0.95\columnwidth}{\centering Figure 1 placeholder\\(a) reference ATE\\(b) simulated data}}%
  }
  \caption{Bias surrogates against a default AIPW: (a)~a reference ATE with
  growing error; (b)~simulation methods above or below AIPW per suite.}
  \label{fig:gap}
\end{figure}

Existing methods for ATE estimator selection fall into two main classes. The
first evaluates candidates directly on the observed data
\citep{brookhart2006semiparametric,vanderlaan2010collaborative,kitagawa2016model,rothenhausler2024,cui2024selective}.
The second builds simulated datasets with a known ATE and extrapolates candidate
performance from the simulation back to the observed data
\citep{huber2013performance,schuler2017synth,advani2019mostly,parikh2022validating,athey2024using,amaranath2026improving,berti2026estimating}.
To assess bias, methods in the first class can use a reference ATE or agreement
among candidates. Those in the second can use simulated bias as a surrogate
for bias on the observed data. The reliability of these surrogates hinges on
whether the reference ATE is unbiased, whether cross-candidate
agreement reflects low bias rather than shared bias, or whether the simulator
faithfully reproduces the bias on the observed data. However, the observed data
alone generally cannot establish whether these assumptions hold. Choosing a
reliable bias surrogate thus leads us in a circle back to the original
selection problem
\citep{curth2023search,huang2024robustness}.

An inaccurate surrogate can distort selection because bias accounts for
much of the disagreement among candidates. When a rule uses a reference ATE, an error in the reference shifts all bias estimates in the opposite direction and can favor candidates biased in the same direction as the reference (\Cref{fig:gap}a). Agreement alone cannot reveal a bias shared by the candidates,
since a common shift leaves all pairwise differences unchanged. A simulation that misrepresents the true bias on the observed data induces a ranking that need not
transfer to the target dataset \citep[\Cref{fig:gap}b;][]{advani2019mostly}. Combining
the two classes leaves these assumptions unverified.
Nor does always using AIPW or another fixed estimator resolve the problem,
since no single candidate dominates across datasets
\citep{dorie2019automated,parikh2022validating}.
\emph{When can we evaluate candidate bias accurately enough to select
an ATE estimator with low conditional risk?}
A candidate's conditional bias is the difference between its conditional
expectation and the true ATE. For most ATE estimators,
once the training data and the evaluation covariates and treatments are fixed,
both the candidate's conditional expectation and the true ATE are approximately
linear in the same outcome regressions. When a single
outcome model estimates both terms, its errors can cancel in the difference.
The extent of cancellation depends on the candidate's outcome weights.
Thus an outcome model can evaluate a candidate's bias accurately even
when it estimates the ATE poorly.

In this paper, we break this circularity with Augmented Risk Estimation for
Selection (\method{}), which uses the mathematical structure of each candidate
estimator to estimate its bias directly on observational data with an outcome
model. Its first module uses the outcome model's predictions and each
candidate's outcome weights to estimate the candidate's conditional expectation,
and subtracts that outcome model's ATE to form an initial bias estimate, so that
outcome-model errors entering both terms can cancel. Because outcome-model
errors may not cancel completely, we also use pairwise differences between
candidate estimates, which do not depend on that outcome model. In each
pairwise difference, the unknown ATE cancels, leaving the bias difference
between the two candidates plus sampling noise. However, pairwise differences
alone cannot determine the overall level of candidate bias relative to zero,
which the initial bias estimates supply. We derive the second module's
update from a Gaussian working model that combines both sources. \method{}
selects the candidate with the lowest estimated conditional risk. A conservative variant, \methodc{},
retains a default AIPW estimator unless the estimated improvement is reliable.
Both \method{} and \methodc{} can use outcome models ranging from simple
regressions to pretrained models such as TabPFN \citep{hollmann2025accurate}
and CausalPFN \citep{balazadeh2025causalpfn}, even when those outcome models
estimate the ATE itself poorly.

\textbf{Contributions.} (i) We show that an outcome model can evaluate a
candidate's bias with zero error even when it estimates the ATE poorly.
Conversely, an outcome model with zero ATE error can still evaluate that
candidate's bias poorly. (ii) For candidates affine in the evaluation outcomes,
we prove that the error of each initial bias estimate splits into a common term
and a candidate-specific term. The common term converges to zero in probability
under conditions that do not require the outcome model to estimate the ATE
consistently, and the candidate-specific term is bounded by the product of the
outcome-model error and the candidate's weight error. This product is small when
either error is small and the other is bounded. We trace the initial bias-estimation
errors and sampling noise through the update to bound the selection regret of \method{}
under independent outcome redraws. (iii) Controlled experiments show how the direction of
outcome-model error affects ATE estimation and bias evaluation
differently. On all three held-out test suites, using CausalPFN in \method{}
yields lower normalized regret than using CausalPFN to supply a reference ATE
or to generate simulated data. Across these three suites, \method{} and
\methodc{} have lower squared-bias components of normalized regret than the
reference-based methods tested, and \methodc{} achieves lower normalized regret
than always using AIPW. Moreover, for each of the nine outcome models tested,
\method{} achieves lower normalized regret than the selection rules tested that
use that outcome model's ATE as a reference.

\section{Related Work}
\label{sec:related}

\paragraph{Selection on observed data.}
\citet{brookhart2006semiparametric} select nuisance models by cross-validation
against a consistent initial estimator. \citet{rothenhausler2024} also uses a
reference estimator, assumed asymptotically unbiased, and derives
selection-adjusted confidence intervals.
For the average treatment effect on the treated (ATT), \citet{kitagawa2016model}
average estimators across propensity score specifications to minimize estimated
local asymptotic mean squared error. They assume consistent ATT estimation
under the largest model.
In doubly robust estimation, collaborative targeted maximum likelihood
estimation evaluates propensity models by the fit of the targeted outcome
regression \citep{vanderlaan2010collaborative}. The mixed-minimax rule of
\citet{cui2024selective} selects a pair of nuisance learners by measuring how
estimates vary when one learner is held fixed and the other varies. It
uses agreement among candidates without assuming that any learner is consistent.

\paragraph{Selection via simulated data.}
Simulation studies compare candidates on datasets with known effects.
Empirical Monte Carlo study (EMCS) designs use placebo treatments or fitted
parametric models \citep{huber2013performance,advani2019mostly}. Synth-Validation
\citep{schuler2017synth}, Credence \citep{parikh2022validating}, and
Wasserstein generative adversarial network (WGAN) simulations \citep{athey2024using}
fit generators to the observed sample. SBICE infers a posterior distribution
over generators and their parameters \citep{amaranath2026improving}.
\citet{berti2026estimating} also uses simulations to train a selector that
predicts each candidate's absolute error.

\paragraph{Conditional risk and outcome weights.}
\citet{kallus2020generalized} uses conditional mean squared error to construct
weights for the sample ATT. \citet{armstrong2021finite} derive optimal
estimators conditional on covariates and treatment, and
\citet{hirshberg2021augmented} correct regression estimates using weighted
residuals. \citet{knaus2024weighted} derives outcome weights for a range
of treatment effect estimators. We use these weights to evaluate each candidate's bias. For Hájek weighting, this links our approach to the
prognostic scores used by \citet{stuart2013prognostic} to assess balance.
If the outcome model predicts a constant treatment effect, our initial bias
estimate is the signed difference between the two arms' weighted mean
prognostic scores. These bias estimates let us compare the conditional
risks of candidates fitted to the same data.

\section{Problem Setup}
\label{sec:setup}
\label{sec:data}

We observe $D=\{(X_i,A_i,Y_i)\}$ with covariates $X_i$, binary treatment
$A_i\in\{0,1\}$, and outcome $Y_i$. We randomly split $D$ into a training
sample and an evaluation sample with index set $\cT$ of size $n=|\cT|$,
containing $n_1$ treated units and $n_0$ control units. Writing
$\mu_a(x)=\E[Y(a)\mid X=x]$ for the conditional mean potential outcome under
treatment $a\in\{0,1\}$, we target the sample average treatment effect over the
evaluation covariates,
\begin{equation}
  \theta=\frac1n\sum_{i\in\cT}\bigl(\mu_1(X_i)-\mu_0(X_i)\bigr).
\end{equation}
Candidate estimators $j=0,1,\dots,J$ fit their nuisance functions (such as
outcome regressions or propensity scores) on the training sample and return
estimates $\hat\theta_j$ on the evaluation sample, where candidate $0$ denotes
a fixed default. Let $\cG$ collect the training sample, the random draws of
all fitting procedures, and the evaluation covariates and treatments
$(X_i,A_i)_{i\in\cT}$. We seek a candidate estimator with low mean squared error for $\theta$ when
$\cG$ is held fixed and only the evaluation outcomes $(Y_i)_{i\in\cT}$ are
redrawn.

\begin{assumption}
\label{ass:noise}
Given $\cG$, $Y_i=\mu_{A_i}(X_i)+\varepsilon_i$ for $i\in\cT$, where the noise
terms $\varepsilon_i$ are independent with $\E[\varepsilon_i\mid\cG]=0$ and
$\Var(\varepsilon_i\mid\cG)=s_i$.
\end{assumption}

\begin{assumption}
\label{ass:affine}
Each candidate estimator can be written as
$\hat\theta_j=\alpha_j+\sum_{i\in\cT}w_{ji}Y_i$, where the intercept
$\alpha_j\in\R$ and the outcome weights $w_j=(w_{ji})_{i\in\cT}$ depend only on
$\cG$.
\end{assumption}

\Cref{ass:noise} follows from consistency, ignorability, and conditionally
independent outcome noise. \Cref{ass:affine} holds exactly for direct
regression ($w_j=0$), difference in means, Hájek weighting, AIPW, and
nearest-neighbor, kernel, and bias-corrected matching, which we call
\emph{exactly affine} candidates. Targeted maximum likelihood estimation (TMLE)
and residual balancing enter through their first-order linearization at the
observed data (\Cref{app:linearization,app:affine}).

Write $\mu_j=\E[\hat\theta_j\mid\cG]$ for the conditional expectation of
candidate $j$ and $b_j=\mu_j-\theta$ for its conditional bias.
Under \Cref{ass:noise,ass:affine},
$\mu_j=\alpha_j+\sum_{i\in\cT}w_{ji}\mu_{A_i}(X_i)$. Thus $\mu_j$ and $\theta$
are affine functions of the same vector of true conditional means
$m=(\mu_a(X_i))_{i\in\cT,a\in\{0,1\}}\in\R^{2n}$. Their difference is
$b_j=\alpha_j+c_j^\top m$, where $c_j\in\R^{2n}$ has entries
$c_{j,(i,a)}=w_{ji}\ind\{A_i=a\}-(2a-1)/n$.
Given $\cG$, the sampling covariance between $\hat\theta_j$ and $\hat\theta_k$
is $V_{jk}=\sum_{i\in\cT}w_{ji}w_{ki}s_i$.

\paragraph{Conditional risk and regret.}
\label{sec:risk}
The conditional risk of candidate $j$ is
$R_j=\E[(\hat\theta_j-\theta)^2\mid\cG]$, the mean squared error over redraws
of the evaluation outcomes given $\cG$ \citep[as for weighting estimators
in][]{kallus2020generalized}.
The \emph{regret} of a selection rule $\hat j$ is $R_{\hat j}-\min_j R_j$, the
excess conditional risk of the selected candidate over the best candidate in
the library, holding the selected index $\hat j$ fixed
on an independent outcome redraw (\Cref{prop:two-decisions}).
For example, an analyst choosing a procedure for repeated measurements
under the same design wants it to perform well across realizations of
outcome noise. A candidate may be close to $\theta$ on the current draw
by chance. The redraw defines the risk and requires no additional data
for selection.

Under \Cref{ass:noise,ass:affine}, $R_j=b_j^2+V_{jj}$ (\Cref{prop:decomp} in
\Cref{app:proofs}).
The risk
difference between any two candidates therefore factors as
\begin{equation}
\label{eq:factor}
  R_j-R_k=(b_j-b_k)(b_j+b_k)+V_{jj}-V_{kk}.
\end{equation}
If we replace $b_j$ and $b_k$ with estimates that share a common shift, the
shift cancels in their difference and enters their sum twice. This shift can
reverse the estimated risk ranking of candidates $j$ and $k$.
Given $\cG$, the intercepts $\alpha_j$, outcome weights $w_j$, and coefficient
vectors $c_j$ are known. The sampling covariance matrix $V$ can be estimated
from outcome residuals. However, each candidate's conditional bias still
depends on the unknown vector $m$ through $c_j^\top m$. We therefore examine
when we can estimate $c_j^\top m$ accurately without an accurate estimate of
$\theta$.

\section{Bias Estimation}
\label{sec:est-eval}
\label{sec:theory}

\subsection{Unified Bias-Estimation Form}
\label{sec:ref-selection}

We compare three ways of estimating $c_j^\top m$ using a reference ATE,
simulated data, or an outcome model applied directly to the observed data.
Under \Cref{ass:noise,ass:affine}, $b_j=\alpha_j+c_j^\top m$. Replacing $m$
with an approximation $m'\in\R^{2n}$ fixed given $\cG$ and allowing an
additional term $\tau_j$ gives
\begin{equation}
\label{eq:common}
\begin{aligned}
  b'_j&=\alpha_j+c_j^\top m'+\tau_j,\\
  b'_j-b_j&=c_j^\top d+\tau_j,\qquad d=m'-m.
\end{aligned}
\end{equation}
Suppose all candidates share a reference ATE $\theta_{\mathrm{B}}$ fixed given
$\cG$, with error $\Delta=\theta_{\mathrm{B}}-\theta$
(\Cref{app:proof-benchmark} treats references computed from the evaluation
sample). This approach estimates $b_j$ by $\hat\theta_j-\theta_{\mathrm{B}}$
and $R_j$ by the reference score $\tilde
R_j=\E[(\hat\theta_j-\theta_{\mathrm{B}})^2\mid\cG]$. The conditional
expectation of this bias estimate is $b'_j=b_j-\Delta$. In \eqref{eq:common},
this corresponds to $\tau_j=0$ and an $m'$ that agrees with $m$ on each unit's
observed treatment arm and has ATE $\theta_{\mathrm{B}}$.

For simulation methods that estimate bias, $m'$ contains the simulated conditional means at the
evaluation covariates. The refitting term $\tau_j$ accounts for the change in
bias when candidate $j$ is refitted on simulated data.
For \method{}, we fit one outcome model on the training sample and set
$m'=\bar m$ to its predictions for each evaluation unit under both treatments.
We do not refit the candidates, so $\tau_j=0$. This gives the \emph{initial
bias estimate}
\begin{equation}
\label{eq:bhat}
  \hat b_j=\alpha_j+c_j^\top\bar m,
\end{equation}
where we estimate $\mu_j$ by $\alpha_j+\sum_{i\in\cT}w_{ji}\bar m_{A_i}(X_i)$
and subtract the same outcome model's ATE $\thetaE=\frac1n\sum_{i\in\cT}(\bar
m_1-\bar m_0)(X_i)$. Write $\delta=\bar m-m$ for the outcome-model error.

\subsection{Error Decomposition}
\label{sec:evaluate}
\label{sec:initial}
\label{sec:evalerror}

In \eqref{eq:common}, $c_j^\top d$ is the difference between the errors in
approximating $\mu_j$ and $\theta$ with $m'$. Expanding $c_j$ gives
\begin{equation}
\label{eq:evalerror}
\begin{aligned}
  c_j^\top d&=\sum_{i\in\cT}w_{ji}\,d_{A_i}(X_i)-\bar d_\tau,\\
  \bar d_\tau&=\frac1n\sum_{i\in\cT}(d_1-d_0)(X_i),
\end{aligned}
\end{equation}
where $d_{A_i}(X_i)$ is the approximation error on unit $i$'s observed arm and
$\bar d_\tau$ is the ATE error of $m'$. For $d=\delta$, direct regression
($w_j=0$) gives $\hat b_j-b_j=-(\thetaE-\theta)$. The Hájek weights sum to $1$
over treated units and $-1$ over controls. If the outcome-model error is
constant within each arm, the two terms in \eqref{eq:evalerror} cancel, so
$\hat b_j=b_j$ even when $|\thetaE-\theta|$ is large. Conversely, if the
outcome-model error varies across units but is identical across arms,
$\thetaE=\theta$ and the initial bias estimate for the same Hájek estimator
can still be inaccurate (\Cref{thm:components,lem:eval}).

For general $d$, we isolate the candidate-specific term in
\eqref{eq:evalerror} by comparing $w_j$ with the oracle inverse probability
weights $w^\ast_i=\frac1n\bigl(A_i/e(X_i)-(1-A_i)/(1-e(X_i))\bigr)$, where $e$
is the true propensity score, bounded away from zero and one. Given the
evaluation covariates, $\sum_{i\in\cT}w^\ast_i\mu_{A_i}(X_i)$ has mean
$\theta$ over treatment assignment. Write
$\|u\|_n^2=\frac1n\sum_{i\in\cT}u_i^2$ and $d_A=(d_{A_i}(X_i))_{i\in\cT}$.

\begin{theorem}
\label{thm:ownweights}
Under \Cref{ass:noise,ass:affine}, for any approximation $m'$ fixed given $\cG$,
every candidate $j$ satisfies
\[
  \bigl|c_j^\top d-\xi(d)\bigr|\le\|n(w_j-w^\ast)\|_n\,\|d_A\|_n,
\]
where $\xi(d)=\sum_{i\in\cT}w^\ast_id_{A_i}(X_i)-\bar d_\tau$ is common to all
candidates. If $d_a(x)$ is a function of $(x,a)$ that does not depend on the evaluation
sample and has bounded second moments, and treatments
on $\cT$ are drawn independently with propensity $e(X_i)$ (\Cref{ass:assign}
in \Cref{app:evalerror}), then $\xi(d)=\Op(n^{-1/2})$.
\end{theorem}

\begin{table}[t]
  \caption{Bias estimates in \eqref{eq:common} and their error components under
  \Cref{thm:ownweights}. The rates in the last two rows hold under the
  additional conditions of that theorem.}
  \label{tab:errors}
  \centering
  \small
  \setlength{\tabcolsep}{1.8pt}
  \begin{tabular}{@{}llccc@{}}
    \toprule
        & Approximation $m'$ & Common & Product & $\tau_j$ \\
    \midrule
    Reference ATE & $m$ on observed arms & $-\Delta$ & $0$ & $0$ \\
    Simulation & simulated means & $\Op(n^{-1/2})$ & bounded & refit \\
    \method{} & outcome model $\bar m$ & $\Op(n^{-1/2})$ & bounded & $0$ \\
    \bottomrule
  \end{tabular}
\end{table}

\Cref{app:proof-components} gives the proof. \Cref{tab:errors} compares the
three approaches. For a shared reference ATE fixed given $\cG$, $d_A=0$ and
$b'_j-b_j=\xi(d)=-\Delta$ for all $j$. With the outcome model's ATE as
the reference, the common shift is $\theta-\thetaE$. It can reverse the
estimated risk ranking of candidates with similar risks
(\Cref{prop:benchmark-full}).

For simulation and \method{}, $\xi(d)=\Op(n^{-1/2})$ under the additional
conditions of \Cref{thm:ownweights}. Refitting in simulation adds a term
$\tau_j$ that cannot be verified from the observed data. For \method{},
$\tau_j=0$. When the candidate's outcome weights are close to the oracle
weights and the outcome-model error is bounded, the product bound is small.
Thus an outcome model can evaluate a candidate's bias accurately even when it
estimates the ATE poorly.

With known sampling variances, the score $\hat b_j^2+V_{jj}$ ranks two
candidates correctly if the absolute errors in estimating their squared biases sum to
less than the gap between their conditional risks (\Cref{thm:components}(c)).

\section{Method}
\label{sec:method}

\subsection{Posterior Bias Update}
\label{sec:fusion}
\label{sec:differences}

For each candidate, \method{} starts with the initial bias estimate $\hat
b_j=\alpha_j+c_j^\top\bar m$ in \eqref{eq:bhat}. For exactly affine
candidates, $\hat b_j-\hat b_k$ estimates $b_j-b_k$ with error
$(w_j-w_k)^\top\delta_A$, since the common term in \Cref{thm:ownweights}
cancels. To refine the initial bias estimates, \method{} uses the observed
pairwise difference $\hat\theta_j-\hat\theta_k$ as a second estimate of
$b_j-b_k$. Write $\hat\theta_j=\mu_j+\nu_j$, where
$\nu_j=\sum_{i\in\cT}w_{ji}\varepsilon_i$ is the sampling noise. Since
$\mu_j=\theta+b_j$, the unknown ATE cancels in $\hat\theta_j-\hat\theta_k$,
leaving $b_j-b_k$ plus $\nu_j-\nu_k$. Thus $\hat\theta_j-\hat\theta_k$ is an
unbiased estimate of $b_j-b_k$ given $\cG$, with conditional moments
\begin{equation}
\label{eq:diff}
\begin{aligned}
  \E[\hat\theta_j-\hat\theta_k\mid\cG]&=b_j-b_k,\\
  \Var(\hat\theta_j-\hat\theta_k\mid\cG)&=V_{jj}+V_{kk}-2V_{jk}.
\end{aligned}
\end{equation}
The difference in \eqref{eq:diff} estimates the first factor $b_j-b_k$ in \eqref{eq:factor}. However, a common shift in the biases changes the second factor $b_j+b_k$ while preserving every bias difference. The initial bias estimates provide information about the common level of bias. \method{} combines the two sources in a Gaussian working model given $\cG$,
\begin{equation}
\label{eq:model}
  \hat\theta=\theta\one+b+\nu,\qquad \nu\sim N(0,\bar V),\qquad
  b\sim N(\hat b,U),
\end{equation}
with a flat prior on $\theta$ and $b$ independent of $\nu$. For exactly affine
candidates, $\hat b-b=C\delta$, where $C$ has rows $c_j^\top$. Given $\cG$ and
the fitted outcome model, this initial error is fixed across outcome redraws,
so it is independent of the sampling noise $\nu$. We set the prior covariance
of $b$ to $U=C\Sigma_\delta C^\top$ and estimate $\Sigma_\delta$ from
bootstrap resamples and out-of-sample residuals on the training sample
(\Cref{app:protocol}). We use cross-fitted residual variances to estimate the
sampling covariance matrix $V$ by $\bar V$ (\Cref{alg:fusion}).

Let $r=\hat\theta-\hat b$, $\Omega=U+\bar V$, and
$\pi=\Omega^{-1}\one/(\one^\top\Omega^{-1}\one)$. If $\Omega$ is singular, we
require its null space to be orthogonal to $\one$ and use the Moore--Penrose
inverse. Under \eqref{eq:model}, the posterior of $(\theta,b)$ given
$\hat\theta$ is Gaussian (\Cref{prop:posterior} in \Cref{app:proofs}), with
posterior means and covariances
\begin{equation}
\label{eq:posterior}
\begin{gathered}
  \thetapost=\pi^\top r,\qquad
  \tau^2=\frac{1}{\one^\top\Omega^{-1}\one},\\
  \tilde b=\hat b+U\Omega^{-1}(r-\thetapost\one),\\
  P=U-U\Omega^{-1}U+\tau^2(U\Omega^{-1}\one)(U\Omega^{-1}\one)^\top.
\end{gathered}
\end{equation}
The update in \eqref{eq:posterior} compares the observed differences in \eqref{eq:diff} with the differences between the initial bias estimates. Since $\pi^\top\one=1$, $r_j-\thetapost=\sum_k\pi_k[(\hat\theta_j-\hat\theta_k)-(\hat b_j-\hat b_k)]$.

Rearranging \eqref{eq:posterior} gives
$\tilde b=\hat\theta-\thetapost\one-\bar V\Omega^{-1}(r-\thetapost\one)$. The
posterior ATE estimate $\thetapost$ pools the bias-corrected estimates
$r_j$, adjusting $\thetaE$ with weighted residuals
(\Cref{lem:fusion}). To evaluate candidate
$j$'s bias, \method{} subtracts the posterior mean of its sampling noise
$\nu_j$ from $\hat\theta_j-\thetapost$. To estimate $R_j=b_j^2+V_{jj}$,
\method{} adds the estimated sampling variance $\bar V_{jj}$ to the posterior
expected squared bias $\tilde b_j^2+P_{jj}$. Minimizing this score gives
\begin{equation}
\label{eq:score}
  \hat R_j=\tilde b_j^2+P_{jj}+\bar V_{jj},\qquad \hat j=\argmin_j\hat R_j,
\end{equation}
the Bayes action under \eqref{eq:model} for an independent outcome redraw.
\method{} returns $\hat j$ and its current estimate $\hat\theta_{\hat j}$. For
squared error on the current draw, the Bayes action among candidates would be
to select the estimate closest to $\thetapost$ (\Cref{prop:two-decisions}).

\subsection{Conservative Selection}
\label{sec:conservative}

Under \eqref{eq:score}, any positive estimated gain $\hat R_0-\hat R_{\hat j}$
suffices to select $\hat j$ over the fixed default candidate $0$. The
conservative variant \methodc{} uses the same posterior to assess uncertainty
in this gain. It selects $\hat j$ if the gain exceeds
$T=z\,\sd_{\mathrm{post}}(b_0^2-b_{\hat j}^2)$ and retains the default
otherwise. We compute this standard deviation from the bivariate normal
posterior of $(b_0,b_{\hat j})$ in closed form (\Cref{lem:riskvar}) and use
$z=1.645$ in the main comparisons. \Cref{alg:fusion} in \Cref{app:algorithm}
summarizes both procedures.

\subsection{Regret Bound}
\label{sec:regret}

When the two best candidates have similar risks, selecting either incurs
little regret. \Cref{thm:regret-main} traces the initial errors in
\Cref{thm:ownweights} and sampling noise through the update to bound
selection regret.
Let $\eta=C\delta$ collect the errors in \eqref{eq:evalerror} for $d=\delta$.
With $K=U\Omega^{-1}$, $\Pi=I-\one\pi^\top$, and $G=I-K\Pi$, the updated error
is $\tilde b-b=G\eta+K\Pi\nu$ (\Cref{lem:fusion} in \Cref{app:propagation}).
Write $\ell_j=\sqrt{R_j}$ and $j^\ast=\argmin_j R_j$. With $\psi_j=P_{jj}+\bar
V_{jj}-V_{jj}$, the score in \eqref{eq:score} is $\hat R_j=\tilde
b_j^2+V_{jj}+\psi_j$. Let $q_{sk}(u)=(\psi_k-\psi_s+u)_+$.

\begin{theorem}
\label{thm:regret-main}
Under \Cref{ass:noise}, if every candidate in the update satisfies
\Cref{ass:affine}, $U,\bar V$ are fixed given $\cG$ and $\Omega$ meets the
condition of \Cref{prop:posterior}, then for any
$\alpha\in(0,1)$, with conditional probability at least $1-\alpha$ given $\cG$, the candidate $\hat j$ selected by \method{} satisfies
\[
  \ell_{\hat j}-\ell_{j^\ast}\le2|\xi|+|(G\epsilon)_{\hat j}|+|(G\epsilon)_{j^\ast}|
  +\frac{S+\sigma_{j^\ast}}{\sqrt\alpha}+\sqrt{q_{\hat jj^\ast}(0)},
\]
where $\xi=\xi(\delta)$ is the common term of \Cref{thm:ownweights} for our
initial estimate, $\epsilon=\eta-\xi\one$ has entries bounded by
$\|n(w_j-w^\ast)\|_n\|\delta_A\|_n$,
$\sigma_j^2=(K\Pi V\Pi^\top K^\top)_{jj}$, and $S^2$ sums $\sigma_j^2$ over
the distinct rows of $K\Pi W$, with $W$ the matrix of rows $w_j^\top$.
\end{theorem}

Let $B$ denote the right-hand side. On the same event,
$R_{\hat j}-R_{j^\ast}\le 2\ell_{j^\ast}B+B^2$.
The proof (\Cref{app:proof-regret}) treats $b$ as fixed given $\cG$ and uses
only the conditional mean and covariance of the sampling noise $\nu$.

Since $G\one=\one$, the update preserves the common term $\xi$, which is
$\Op(n^{-1/2})$ under the additional conditions of \Cref{thm:ownweights}. Let
$v_j^\top$ be row $j$ of $GW$ and $\varepsilon$ the vector of evaluation
noise. Then $\tilde
b_j-b_j=\xi+(v_j-w^\ast)^\top\delta_A+(w_j-v_j)^\top\varepsilon$. When $v_j$ is
closer to $w^\ast$ than $w_j$ is, the weight error in the product bound
of \Cref{thm:ownweights} decreases. The update adds sampling noise with
conditional variance $\sigma_j^2=\sum_{i\in\cT}s_i(w_{ji}-v_{ji})^2$.
This noise can offset any reduction in the candidate-specific error. \Cref{thm:regret} in
\Cref{app:full-statements} also gives deterministic bounds for \methodc{} and
other bias-based rules (\Cref{app:numerics}).

\section{Experiments}
\label{sec:exp}

(Q1) Does \method{} select estimators with lower conditional risk than
existing methods do? (Q2) Do the results support our theoretical distinction
between evaluating candidate bias and estimating the ATE? (Q3) How robust are
the gains, and what does each module contribute?

\begin{table*}[t]
  \caption{Normalized regret with 70 candidates (200, 560 and 100 experiments;
  lower is better; best in bold, second best underlined).}
  \label{tab:main}
  \centering
  \small
  \setlength{\tabcolsep}{2.5pt}
  \begin{tabular}{@{}lccc@{\hspace{6pt}}ccc@{}}
    \toprule
    & \multicolumn{3}{c}{Normalized regret}
    & \multicolumn{3}{c}{\methodc{} $-$ comparator} \\
    \cmidrule(r{8pt}){2-4}\cmidrule{5-7}
    Method & Synthetic & ACIC & C-IHDP
           & Synthetic & ACIC & C-IHDP \\
    \midrule
    \methodc{} & 0.556 & \underline{0.677} & \textbf{0.625} & & & \\
    \method{} & \textbf{0.450} & \textbf{0.618} & \underline{0.668} & & & \\
    CausalPFN generator & \underline{0.507} & 0.826 & 0.887
      & $+0.049$\,{\scriptsize$[-0.054,0.160]$} & $-0.150$\,{\scriptsize$[-0.288,0.011]$} & $-0.261$\,{\scriptsize$[-0.398,-0.107]$} \\
    CausalPFN gen.-targeted & 0.578 & 0.822 & 0.885
      & $-0.022$\,{\scriptsize$[-0.158,0.106]$} & $-0.145$\,{\scriptsize$[-0.293,0.002]$} & $-0.260$\,{\scriptsize$[-0.406,-0.087]$} \\
    Random-forest generator & 0.727 & 0.993 & 0.985 & & & \\
    EMCS-structured & 0.682 & 10.31 & 39.8 & & & \\
    WGAN simulation & 0.685 & 8.353 & 6.06 & & & \\
    Berti & 0.885 & 1.672 & 45.0 & & & \\
    EMCS-placebo & 2.866 & 3.024 & 99.1 & & & \\
    Bootstrap selection & 3.194 & 13.87 & 65.6 & & & \\
    Benchmark selection & 1.394 & 4.928 & 3.676 & & & \\
    Rothenhäusler & 0.697 & 0.887 & 1.675
      & $-0.142$\,{\scriptsize$[-0.309,0.043]$} & $-0.210$\,{\scriptsize$[-0.345,-0.048]$} & $-1.049$\,{\scriptsize$[-1.979,-0.121]$} \\
    Always AIPW & 0.939 & 0.911 & 0.854
      & $-0.384$\,{\scriptsize$[-0.486,-0.254]$} & $-0.234$\,{\scriptsize$[-0.347,-0.088]$} & $-0.229$\,{\scriptsize$[-0.344,-0.092]$} \\
    \bottomrule
  \end{tabular}
\end{table*}

\begin{figure*}[t]
  \centering
  \includegraphics[width=\textwidth]{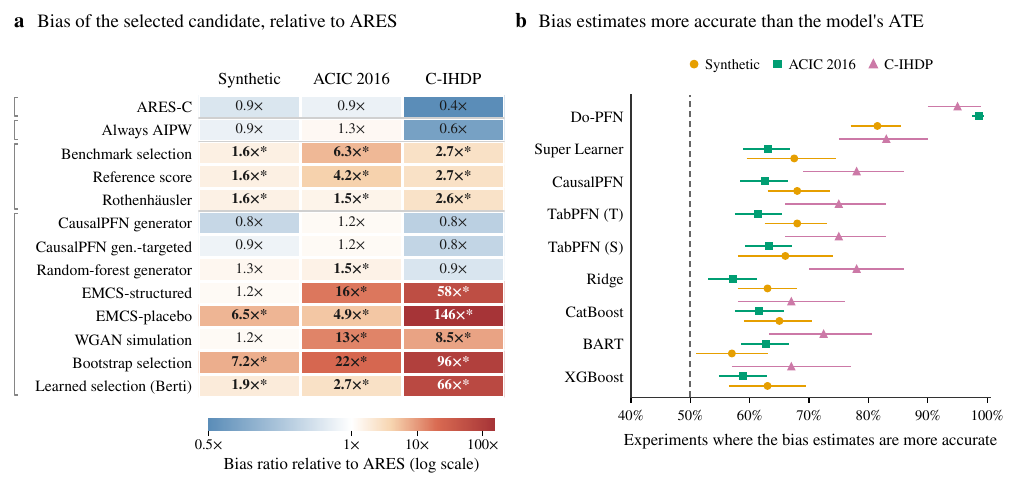}
  \caption{(a) Squared-bias component of normalized regret divided by that of
  \method{} (*: lower for \method{} by a paired 95\% interval on the difference).
  (b) Share of
  experiments in which the initial bias estimates beat the ATE of the outcome
  model (95\% intervals).}
  \label{fig:bias}
\end{figure*}

\subsection{Experimental Design}
\label{sec:exp-setup}

\paragraph{Candidates.} All methods in \Cref{tab:main} share 70 candidates.
Using linear, SVM, random-forest, XGBoost, and MLP nuisance learners, we fit
10 direct regression, 5 Hájek, 25 AIPW, and 25 TMLE estimators. We also
include the difference in means, three matching estimators, and residual
balancing \citep{athey2018approximate}. Sixty candidates minimize conditional
risk at least once in 1{,}160 experiments with known conditional means. The
default is AIPW with an XGBoost outcome model and a logistic propensity model,
both fitted on the training sample.

\paragraph{Baselines.} CausalPFN \citep{balazadeh2025causalpfn} serves as the
outcome model for \method{} and also appears in both classes of baselines from
the introduction. On observed data, \emph{benchmark selection} picks the
candidate estimate closest to CausalPFN's ATE. The noise-corrected reference
score uses the same ATE (\Cref{sec:ref-selection,app:proof-benchmark}),
whereas \citet{rothenhausler2024} uses AIPW as the reference
(\Cref{app:proofs}). The seven simulation methods in \Cref{tab:main} refit
each candidate on 80 simulated datasets (\Cref{app:protocol}). The two
\emph{CausalPFN generators} use CausalPFN's posterior mean or 8 targeted
bootstrap posteriors. We adapt learned selection from
\citet{berti2026estimating}. The primary comparators for \methodc{} are always
using AIPW, both CausalPFN generators, and \citet{rothenhausler2024}
(\Cref{app:protocol}).

\paragraph{Datasets.} The first of three \emph{held-out test suites} uses new
synthetic data-generating processes (200 experiments with 5 covariates and
2{,}000 units). ACIC 2016 contributes 560 experiments (replications 31--100 in
each of 8 settings) \citep{dorie2019automated}. For C-IHDP, we generate 100
experiments with the original IHDP code and new seeds
\citep{hill2011bayesian}. We also evaluate conditional risk on two
\emph{external} benchmarks with known conditional means, the simulations of
\citet{hahn2020bayesian} (200) and an ATE benchmark adapted from
\citet{kang2007demystifying} (100, \citealt{robins2020doublerobust}). We fix
all \method{} settings using separate development data (\Cref{tab:app-GT}).

\paragraph{Evaluation metric.} We split each dataset equally between training
and evaluation. Given the true conditional means, we compute conditional risk
directly for exactly affine candidates (\Cref{prop:decomp}) and by redrawing
outcomes for TMLE and residual balancing (\Cref{app:protocol}). Within each
setting, we divide the sum of regrets by the sum of the default candidate's
risks. We average these ratios across settings to obtain \emph{normalized
regret}. Unless noted, paired differences A $-$ B (negative favors A) carry
95\% intervals from 2{,}000 setting-stratified bootstrap resamples
(\Cref{tab:app-G1}). Intervals entirely below zero, entirely above zero, or
containing zero indicate \emph{better}, \emph{worse}, or \emph{no detected
difference}, respectively.

\subsection{Main Results}
\label{sec:exp-main}

\paragraph{Held-out suites.} In \Cref{tab:main}, \method{} achieves the lowest
normalized regret on synthetic data and ACIC, and \methodc{} on C-IHDP. On every suite, using CausalPFN
to evaluate candidate bias in \method{} yields lower normalized regret than
using it to supply a reference ATE or generate simulated data
(\Cref{tab:main,tab:app-T13}).

A simpler alternative is always to use AIPW. \methodc{} improves on this
default on every suite. We detect gains over both CausalPFN generators only on
C-IHDP and over \citet{rothenhausler2024} on C-IHDP and ACIC
(\Cref{tab:main}). Even within a common grid of 25 AIPW candidates, both
variants outperform the single-split mixed-minimax rule of
\citet{cui2024selective} on all three suites (\Cref{app:extra-metrics}).

On the external benchmarks, \methodc{} outperforms all primary comparators in
the simulations of \citet{hahn2020bayesian}, whereas on Kang--Schafer only the
CausalPFN posterior mean generator outperforms \methodc{}
(\Cref{tab:app-T9,app:external}).

\paragraph{Bias of the selected candidates.} Conditional bias accounts for
83\%--99\% of disagreement among the 70 candidates (suite medians,
\Cref{app:biasvar}). Both variants lower the squared-bias component of
normalized regret relative to reference-based methods (\Cref{fig:bias}a). Against
\citet{rothenhausler2024}, \method{}'s reduction in squared bias
outweighs a small increase in variance on each suite. Against always
using AIPW, \method{} gains mainly
from lower variance on synthetic data and C-IHDP, and \methodc{} from lower
squared bias on ACIC (\Cref{tab:app-biasvar-split}).

\begin{figure}[t]
  \centering
  \includegraphics[width=\columnwidth]{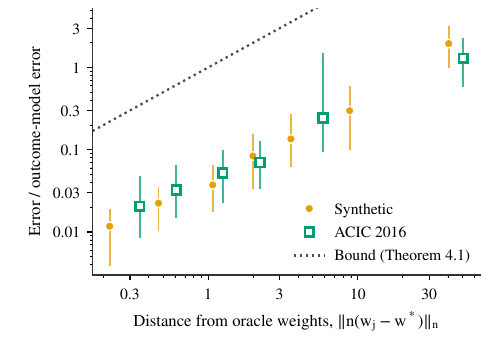}
  \caption{Relative bias-estimation error against distance from the oracle
  weights (medians and interquartile ranges; 44 candidates).}
  \label{fig:product}
\end{figure}

\subsection{Bias Estimates}
\label{sec:exp-mech}

\paragraph{Accuracy.} The first module estimates each candidate's bias by
subtracting the outcome model's ATE from its estimate of the candidate's
conditional expectation. How accurately can the model estimate this
difference? In each experiment, we compare the median absolute error of the
initial bias estimates across candidates with the model's absolute ATE error
(\Cref{fig:bias}b). Across the 27 combinations of nine outcome models and three
suites, the median error is smaller in 57\%--99\% of experiments. All 95\%
intervals for these proportions exceed 50\% (\Cref{tab:app-biasvar-accuracy}).

\paragraph{Outcome weights.} Even with the same model, the extent of error
cancellation can vary across candidates. After removing the common term $\xi$
in \Cref{thm:ownweights}, we compare $|\hat b_j-b_j-\xi|/\|\delta_A\|_n$ with
its upper bound, the distance $\|n(w_j-w^\ast)\|_n$ from the oracle weights.
Among the 44 exactly affine candidates, those closer to the oracle weights
tend to have smaller relative errors on both synthetic data and ACIC
(\Cref{fig:product}).

\paragraph{Controlled errors.} Shifting treated predictions up and control
predictions down favors \method{} over the reference score, but adding the
same propensity-dependent error to both arms reverses the ordering despite
zero ATE error (\Cref{fig:reversal} in \Cref{app:controlled}).

\subsection{Robustness}
\label{sec:exp-cross}
\label{sec:exp-ablation}

\paragraph{Outcome models.} To check whether the gains depend on CausalPFN, we
repeat the comparison across nine models, including TabPFN
\citep{hollmann2025accurate} and Do-PFN \citep{robertson2025dopfn}. On every
suite, \method{} achieves lower normalized regret than both rules using each
model's ATE $\thetaE$ as a reference (\Cref{fig:cross}). After Holm correction
within suites, the advantage remains significant against the reference score
throughout and against benchmark selection in all but two comparisons
(\Cref{tab:cross-pairs}).

\paragraph{Posterior bias update.} The first module already gives us an
initial score $\hat b_j^2+\bar V_{jj}$. With CausalPFN and 44 exactly affine
candidates, the second module uses pairwise differences to update the bias
estimates and lowers normalized regret on every suite
(\Cref{tab:app-own-shared}). Using the same prior covariance $U$ in both
scores narrows the gap. For CausalPFN, the gain over the prior score $\hat
b_j^2+U_{jj}+\bar V_{jj}$ remains significant only on ACIC after Holm
correction (\Cref{tab:x4}).

\paragraph{Selection versus reporting.} The update also yields a posterior ATE
estimate $\thetapost$. Why not choose the estimate closest to it? Sampling
noise can bring an estimate close to $\thetapost$ by chance. \method{}
corrects for this noise when evaluating bias and includes sampling variance in
its risk score. Both rules use the same $\thetapost$ to reselect among the 44
candidates on each of 200 redraws per design. Normalized by the default AIPW
risk, mean conditional risk under \method{} is less than a third of that under
the nearest rule on every suite. On the selection draw, however, the nearest
rule yields lower mean squared error than \method{}, and reporting
$\thetapost$ directly gives the lowest error (\Cref{tab:targets-b2},
consistent with \Cref{prop:two-decisions}).

Accounting for noise brings the reference rules closer to \method{}. With the
same $\thetapost$, one rule corrects squared distances for noise ($Q_\pi$).
Another retains the penalties of \method{} and omits only its
candidate-specific noise correction ($S_\pi$). Across nine models, neither
rule differs detectably from \method{} after Holm correction on the observed
outcomes. Over repeated draws with reselection, gains that remain significant
after correction occur mainly on C-IHDP (\Cref{tab:add-shared}).

\paragraph{Library and protocol.} \methodc{} still improves on always using
AIPW with only the 44 candidates satisfying the affine assumption of
\Cref{thm:regret-main} (\Cref{app:sensitivity}). This holds without
bias-corrected matching and with AIPW and TMLE alone. With two-fold
cross-fitting for the full-sample ATE, \methodc{} yields lower single-draw
squared error than always using AIPW in the ACIC settings tested, but we
detect no difference in the synthetic settings (\Cref{tab:app-F2}).
After fitting candidates, median
times on synthetic data and ACIC are under ten seconds on CPU and under one
second on GPU for \method{}, compared with minutes for simulation methods
(\Cref{tab:app-D1}).

\section{Conclusion}
\label{sec:conclusion}

An outcome model can estimate the ATE poorly yet evaluate a candidate's bias accurately. Much of the outcome-model error can cancel when the candidate's outcome weights are close to the oracle weights. \method{} updates the initial bias estimates using pairwise differences between candidate estimates. For exactly affine libraries, we bound selection regret using propagated initial bias-estimation errors, added sampling noise, and any excess penalty on the best candidate relative to the selected one. On all three held-out suites, using CausalPFN in \method{} yields lower normalized regret than using it to supply a reference ATE or simulate data.

\paragraph{Limitations.} Low selection regret does not guarantee low squared error on the selection draw. Open problems include post-selection inference, diagnosing outcome-model errors correlated with propensity scores, and extending the theory to cross-fitting and nonlinear candidates.

\section*{Impact Statement}

This paper presents a method for choosing among estimators of an average
treatment effect in observational studies. It does not relax the identifying
assumptions: under unmeasured confounding or poor overlap all candidates can be
biased, and selection cannot correct this. The method can also select a candidate
worse than the default (\Cref{tab:main,tab:app-T16}), so applied work should report the selected and
the default estimate together, with domain knowledge and sensitivity analysis.

\bibliography{refs}
\bibliographystyle{icml2027}

\newpage
\appendix
\counterwithin{table}{section}   
\counterwithin{figure}{section}
\onecolumn
\section*{Appendix Overview}
\pdfbookmark[0]{Appendix overview}{appendix-guide}

\begin{center}
\small
\renewcommand{\arraystretch}{1.12}
\begin{tabular*}{\linewidth}{@{\extracolsep{\fill}}lllr@{}}
\toprule
Appendix & Topic & Main text & Page \\
\midrule
\ref{app:proofs} & Notation, full statements and proofs & \S\S\ref{sec:setup}--\ref{sec:method} & \pageref{app:proofs}\\
\ref{app:discussion} & Candidate representations and selection algorithm & \S\S\ref{sec:setup}--\ref{sec:method} & \pageref{app:discussion}\\
\ref{app:linearization} & Linearization of TMLE and residual balancing & \S\ref{sec:setup} & \pageref{app:linearization}\\
\ref{app:protocol} & Candidate library, data, metrics, comparators and resampling & \S\ref{sec:exp-setup} & \pageref{app:protocol}\\
\ref{app:timing} & Computation time & \S\ref{sec:exp-setup} & \pageref{app:timing}\\
\midrule
\ref{app:extra-metrics}--\ref{app:external} & Main comparisons, alternative metrics and external simulations & \S\ref{sec:exp-main} & \pageref{app:extra-metrics}\\
\ref{app:biasvar}--\ref{app:controlled} & Bias and variance, controlled errors and construction of \Cref{fig:gap} & \S\ref{sec:exp-mech} & \pageref{app:biasvar}\\
\ref{app:components}--\ref{app:targets} & Component comparisons, decision targets and shared references & \S\ref{sec:exp-cross} & \pageref{app:components}\\
\ref{app:sensitivity}--\ref{app:cf} & Sensitivity, numerical checks and cross-fitting & \S\ref{sec:exp-cross} & \pageref{app:sensitivity}\\
\ref{app:crossfull} & Comparisons across nine outcome models & \S\ref{sec:exp-cross} & \pageref{app:crossfull}\\
\bottomrule
\end{tabular*}
\end{center}

\FloatBarrier

\section{Notation and Proofs}
\label{app:proofs}
\pdfbookmark[0]{A. Notation and proofs}{guide-proofs}

\FloatBarrier
\subsection{Notation}
\pdfbookmark[1]{A.1  Notation}{guide-a-1}

\begin{center}
\small
\begin{tabular}{@{}ll@{}}
\toprule
Symbol & Meaning \\
\midrule
$\cT$, $n$, $n_a$ & evaluation sample, its size, number of units with $A_i=a$ \\
$\cG$ & training sample together with $(X_i,A_i)_{i\in\cT}$ \\
$\mu_a$, $m$ & conditional mean of $Y(a)$; stacked means $(\mu_a(X_i))_{i,a}\in\R^{2n}$ \\
$\theta$ & $\frac1n\sum_{i\in\cT}(\mu_1-\mu_0)(X_i)$, the target \\
$\alpha_j$, $w_j$, $c_j$ & affine form of candidate $j$; $c_{j,(i,a)}=w_{ji}\ind\{A_i=a\}-(2a-1)/n$ \\
$\mu_j$, $b_j$, $V$ & conditional mean and bias of candidate $j$; noise covariance $V_{jk}=\sum_iw_{ji}w_{ki}s_i$ \\
$R_j$ & conditional risk $b_j^2+V_{jj}$ \\
$\nu_j$, $W$, $S$ & noise $\sum_iw_{ji}\varepsilon_i$; matrix with rows $w_j^\top$; $\mathrm{diag}(s_i)$ \\
$\bar m$, $\thetaE$, $\delta$ & outcome model predictions, its ATE, its error $\bar m-m$ \\
$\hat b_j$, $\eta$ & initial bias estimate $\alpha_j+c_j^\top\bar m$; evaluation errors $\eta=C\delta$ \\
$U$, $\bar V$, $\Omega$ & prior covariance of $b$, estimated noise covariance, $U+\bar V$ \\
$\thetapost$, $\tilde b$, $P$ & posterior means of $\theta$ and $b$, posterior covariance of $b$ \\
$\pi$, $K$, $\Pi$, $G$ & $\Omega^{-1}\one/(\one^\top\Omega^{-1}\one)$, $U\Omega^{-1}$, $I-\one\pi^\top$, $I-K\Pi$ \\
$\hat R_j$ & \method{} score $\tilde b_j^2+P_{jj}+\bar V_{jj}$ \\
\bottomrule
\end{tabular}
\end{center}

\FloatBarrier
\subsection{Full Statements of the Main Results}
\label{app:full-statements}
\pdfbookmark[1]{A.2  Main results}{guide-full-statements}

This subsection states the results of \Cref{sec:theory} in full.
\Cref{thm:ownweights} extends \Cref{thm:components}(b) from the outcome
model's error $\delta$ to the error $d=m'-m$ of any substitute fixed given $\cG$.
Its proof is that of \Cref{thm:components}(a) and (b) with $\delta$ replaced by
$d$, which uses only that $d$ is fixed given $\cG$, and the order of $\xi(d)$ uses
that $d$ does not depend on the evaluation sample, has bounded second moments,
and that treatments are assigned as in \Cref{ass:assign}. The first route is the
case $d_A=0$ and $\bar d_\tau=\Delta$, so that $\xi(d)=-\Delta$, and
\Cref{prop:benchmark-full}(a) and (b) give its consequences for the ranking. The other parts are
used in the proofs, in \Cref{sec:exp-mech} and in \Cref{app:controlled}.

\paragraph{Augmented form of the initial bias estimate.} The initial bias
estimate \eqref{eq:bhat} can be written as
\begin{equation}
\label{eq:bhat-aug}
  \hat b_j=\hat\theta_j-\tilde\theta_j,\qquad
  \tilde\theta_j=\thetaE+\textstyle\sum_{i\in\cT}w_{ji}\bigl(Y_i-\bar m_{A_i}(X_i)\bigr),
\end{equation}
where $\tilde\theta_j$ is candidate $j$ augmented by the outcome model: the
outcome model's ATE plus its residuals, weighted by the candidate's own weights. For
nearest-neighbour matching it is bias-corrected matching
\citep{abadie2011bias}. Up to sign, the error \eqref{eq:evalerror} is the
conditional bias of the augmented candidate (\Cref{lem:eval}), as for augmented
matching \citep[Cor.~2]{kallus2020generalized}.

\paragraph{Selection by a benchmark.}
Ranking the candidates by \eqref{eq:factor} requires their biases, which depend
on the unknown $m$. We consider two types of comparison. Some methods
compare the study's estimate $\hat\theta_j$ with
a benchmark ATE $\theta_{\mathrm{B}}$, estimated from the study or a trial, so
$\hat\theta_j-\theta_{\mathrm{B}}$ stands in for $b_j$. Other methods compare candidates on synthetic data with a known ATE or use
these data to train a selector. We consider here methods that estimate
candidate bias. Let $b'_j$ denote the simulated or predicted bias of
candidate $j$. The selector adapted from \citet{berti2026estimating} predicts
absolute error and is outside this case. Let
$\Delta=\theta_{\mathrm{B}}-\theta$, let $m_{\mathrm s}$ be the outcome means
of the synthetic data at the study's units, stacked as $m$, and let
$\tau_j=b'_j-(\alpha_j+c_j^\top m_{\mathrm s})$. The remainder $\tau_j$
can include the effects of refitting candidates on other units, Monte Carlo
noise and prediction error.

\begin{proposition}
\label{prop:benchmark-full}
Let $\theta_{\mathrm{B}}$, $m_{\mathrm s}$ and $b'_j$ be fixed given $\cG$.
\begin{enumerate}[label=(\alph*),leftmargin=*,itemsep=1pt,topsep=2pt]
  \item \emph{Benchmark ATE.}
  $\tilde R_j:=\E[(\hat\theta_j-\theta_{\mathrm{B}})^2\mid\cG]=R_j+\Delta^2-2\Delta b_j$.
  \item \emph{Ranking by a benchmark ATE.} $\tilde R_j-\tilde R_k=(b_j-b_k)(b_j+b_k-2\Delta)+V_{jj}-V_{kk}$. If
  $b_j=b_k$ the two rankings agree. Otherwise they agree whenever
  $|\Delta|<|R_j-R_k|/(2|b_j-b_k|)$, a sufficient condition.
  \item \emph{Synthetic data.} $b'_j-b_j=c_j^\top(m_{\mathrm s}-m)+\tau_j$.
\end{enumerate}
\end{proposition}

By (a) and (b), a benchmark ATE ranks the candidates in expectation by
$(b_j-\Delta)^2+V_{jj}$, measuring their biases from $\Delta$ instead of from
zero. It favours candidates biased in the direction of its error, so its
accuracy in the ATE does not determine how well it compares the candidates. By
(c), synthetic data err through the error of their outcome means, weighted by
$c_j$, and through $\tau_j$, which depends on data the study does not contain
and so cannot be checked. With $\tau_j=0$ they would return
$\alpha_j+c_j^\top m_{\mathrm s}$, the bias each candidate would have on the
study's own units under these means, and computing this quantity requires no
other data.

\paragraph{Common and own weights.}
\Cref{prop:benchmark-full} and \eqref{eq:evalerror} give the errors of a benchmark ATE and of
an evaluation separately. Here we compare them on one scale, taking the
benchmark ATE from the outcome model itself so that both use the same model. Both are instances of one construction: for
weights $v\in\R^n$ fixed given $\cG$, augment the outcome model's ATE with weights
$v$ and score candidate $j$ against the result,
\[
  \tilde\theta_v=\thetaE+\textstyle\sum_{i\in\cT}v_i\bigl(Y_i-\bar m_{A_i}(X_i)\bigr),
  \qquad D_j(v)=\hat\theta_j-\tilde\theta_v .
\]
In this family, a common benchmark uses the same $v$ for all candidates.
Setting $v=0$ gives the outcome model's own ATE $\thetaE$, and using AIPW
weights gives the AIPW estimate based on that model. The
initial bias estimate instead takes $v=w_j$, the candidate's own weights, so each
candidate is compared with its own augmented version, $\hat b_j=D_j(w_j)$ by
\eqref{eq:bhat-aug}; synthetic data with $\tau_j=0$ and outcome means $\bar m$
return the same quantity. We measure every choice against the
oracle inverse probability weights
$w^\ast_i=\frac1n\bigl(A_i/e(X_i)-(1-A_i)/(1-e(X_i))\bigr)$, with $e$ the
propensity score, for which $\sum_iw^\ast_iY_i$ has mean $\theta$ over treatment
assignment given the evaluation covariates. Write
$\|u\|_n^2=\frac1n\sum_{i\in\cT}u_i^2$, $\delta_A=(\delta_{A_i}(X_i))_{i\in\cT}$,
$\delta_c=\frac12(\delta_1+\delta_0)$, $\delta_\tau=\delta_1-\delta_0$ and
$\bar\delta_\tau=\frac1n\sum_{i\in\cT}\delta_\tau(X_i)=\thetaE-\theta$.

\begin{theorem}
\label{thm:components}
Under \Cref{ass:noise,ass:affine}, let
$\xi=\sum_{i\in\cT}w^\ast_i\delta_{A_i}(X_i)-\bar\delta_\tau$.
\begin{enumerate}[label=(\alph*),leftmargin=*,itemsep=1pt,topsep=2pt]
  \item \emph{Error and noise of any weights.} For all weights $v$, $\E[D_j(v)\mid\cG]=b_j+\eta(v)$ and
  $\Var(D_j(v)\mid\cG)=\sum_{i\in\cT}(w_{ji}-v_i)^2s_i$, where
  \[
  \begin{aligned}
    \eta(v)&=\textstyle\sum_{i\in\cT}(v_i-w^\ast_i)\,\delta_{A_i}(X_i)+\xi,\\
    |\eta(v)-\xi|&\le\|n(v-w^\ast)\|_n\|\delta_A\|_n .
  \end{aligned}
  \]
  The term $\xi$ involves neither $v$ nor $j$, and under \Cref{ass:assign} it
  is $\Op(n^{-1/2})$ (\Cref{app:proofs}).
  \item \emph{Common versus own weights.} Weights common to all candidates shift every candidate by the same
  $\eta(v)$ and leave noise unless $v_i=w_{ji}$ wherever $s_i>0$. The candidate's own weights leave no
  noise, and
  $|\hat b_j-b_j-\xi|\le\|n(w_j-w^\ast)\|_n\|\delta_A\|_n$.
  \item \emph{How the errors enter the ranking.} If $|\hat b_j-b_j|\le\varepsilon_j$ and $|\hat b_k-b_k|\le\varepsilon_k$,
  ranking $j$ and $k$ by $\hat b^2+V$ agrees with ranking them by risk whenever
  $\varepsilon_j(2|b_j|+\varepsilon_j)+\varepsilon_k(2|b_k|+\varepsilon_k)<|R_j-R_k|$.
  \item \emph{Wrong ATE, exact evaluation.} If $\delta_1$ and $\delta_0$ are constant and $w_j$ sums to one over the
  treated and to minus one over the controls, then $\hat b_j=b_j$, whatever the
  value of $\thetaE-\theta$.
  \item \emph{Exact ATE, inexact evaluation.} If $\delta_\tau=0$, then $\thetaE=\theta$, while
  $\hat b_j-b_j=\sum_{i\in\cT}w_{ji}\delta_c(X_i)$.
\end{enumerate}
\end{theorem}

In words, the theorem says the following. (a) Whatever weights are used to
compare a candidate with the outcome model, the comparison inherits the outcome model's
error in proportion to how far these weights are from the oracle weights. (b) A
benchmark ATE uses the same weights for every candidate, so it adds the same
error to all of them and favours the candidates biased in its direction
(\Cref{prop:benchmark-full}); a more accurate benchmark shrinks this error but does
not remove it. Each candidate's own weights instead remove its noise and leave
an error proportional to how far the candidate itself is from the oracle
weights, so candidates close to the oracle weights are evaluated accurately. (c) In the ranking, each
error is multiplied again by the candidate's bias, so low-bias candidates are
also ranked accurately, whereas a benchmark must be more accurate than the small
differences between them. (d), (e) An outcome model whose ATE is wrong can still
evaluate candidates exactly, for instance when it overpredicts all treated
outcomes by the same amount, and one whose ATE is exact can still evaluate them
wrongly (\Cref{sec:initial}). Evaluating each candidate through its own
weights therefore suits selection, but its error does not vanish and can still
change the ranking.

\paragraph{Regret.} With the notation of \Cref{sec:regret}, the full statement is the following; \Cref{thm:regret-main} follows from part (b).

\begin{theorem}
\label{thm:regret}
\begin{enumerate}[label=(\alph*),leftmargin=*,itemsep=1pt,topsep=2pt]
  \item Suppose a score has the form $\hat R_j=(b_j+\zeta_j)^2+V_{jj}+\psi_j$,
  with an error $\zeta_j$ and a penalty $\psi_j$.
  Whenever $\hat R_s\le\hat R_k+u$, for every realization
  $\ell_s-\ell_k\le|\zeta_s|+|\zeta_k|+\sqrt{q_{sk}(u)}$. The minimizer
  $\hat j$ of the score takes $(s,k,u)=(\hat j,j^\ast,0)$.
  \item \method{} has this form with $\zeta=\tilde b-b=G\eta+K\Pi\nu$ and
  $\psi_j=P_{jj}+\Delta V_j$. If every candidate in the update satisfies \Cref{ass:affine} and $U,\bar V$
  are fixed given $\cG$, then for any $\alpha\in(0,1)$, with conditional
  probability at least $1-\alpha$ given $\cG$,
  \[
    \ell_{\hat j}-\ell_{j^\ast}\le|(G\eta)_{\hat j}|+|(G\eta)_{j^\ast}|
    +\frac{S+\sigma_{j^\ast}}{\sqrt\alpha}+\sqrt{q_{\hat jj^\ast}(0)},
  \]
  where $\sigma_j^2=(K\Pi V\Pi^\top K^\top)_{jj}$ and $S^2$ sums $\sigma_j^2$
  over the distinct rows of $K\Pi W$, with $W$ the matrix of rows $w_j^\top$ (a sub-Gaussian version is in \Cref{app:proofs}).
  \item For \methodc{}'s choice $\hat j_c$, (a) holds against the
  default with $(k,u)=(0,0)$ and against the best candidate with
  $(k,u)=(j^\ast,L)$, $L=\hat R_{\hat j_c}-\hat R_{\hat j}$, which is zero when
  \methodc{} leaves the default and at most the threshold $T$ otherwise.
\end{enumerate}
\end{theorem}

\subsection{Decomposition of the Conditional Risk}
\pdfbookmark[1]{A.3  Conditional risk}{guide-a-3}

\begin{proposition}
\label{prop:decomp}
Under \Cref{ass:noise,ass:affine},
$\mu_j=\alpha_j+\sum_{i\in\cT}w_{ji}\mu_{A_i}(X_i)$, $b_j=\alpha_j+c_j^\top m$,
$\Cov(\hat\theta_j,\hat\theta_k\mid\cG)=V_{jk}$ and $R_j=b_j^2+V_{jj}$.
\end{proposition}

\emph{Proof.} 
By \Cref{ass:affine,ass:noise}, $\hat\theta_j=\alpha_j+\sum_iw_{ji}(\mu_{A_i}(X_i)+\varepsilon_i)$.
Since $\alpha_j$, $w_j$ and $\mu_{A_i}(X_i)$ depend only on $\cG$ and
$\E[\varepsilon_i\mid\cG]=0$, $\mu_j=\alpha_j+\sum_iw_{ji}\mu_{A_i}(X_i)$. By the
definition of $c_j$,
$c_j^\top m=\sum_iw_{ji}\mu_{A_i}(X_i)-\frac1n\sum_i(\mu_1-\mu_0)(X_i)=\mu_j-\alpha_j-\theta$,
so $b_j=\alpha_j+c_j^\top m$. Independence of the $\varepsilon_i$ gives
$\Cov(\hat\theta_j,\hat\theta_k\mid\cG)=\sum_iw_{ji}w_{ki}s_i=V_{jk}$, and
$R_j=\E[(b_j+\nu_j)^2\mid\cG]=b_j^2+V_{jj}$ because $\E[\nu_j\mid\cG]=0$. \qed

\FloatBarrier
\subsection{Proof of \Cref{prop:benchmark-full} and the Noise-Corrected Benchmark Score}
\pdfbookmark[1]{A.4  Benchmark score}{guide-a-4}
\label{app:proof-benchmark}

\emph{Proof of \Cref{prop:benchmark-full}(a).} With $e_j=\hat\theta_j-\theta$,
$\hat\theta_j-\theta_{\mathrm{B}}=e_j-\Delta$, so
$(\hat\theta_j-\theta_{\mathrm{B}})^2=e_j^2+\Delta^2-2\Delta e_j$.
Since $\Delta$ is fixed given $\cG$, $\E[e_j\mid\cG]=b_j$ and
$\E[e_j^2\mid\cG]=R_j$ give the second, and completing the square gives
$\tilde R_j=(b_j-\Delta)^2+V_{jj}$.

\emph{Proof of \Cref{prop:benchmark-full}(b).} Subtracting the expressions in (a) gives $(R_j-R_k)-2\Delta(b_j-b_k)$, which equals the stated form by \eqref{eq:factor}. If $b_j=b_k$ the cross term
vanishes; otherwise the stated condition gives $|2\Delta(b_j-b_k)|<|R_j-R_k|$,
which cannot change the sign of $R_j-R_k$.

\emph{Proof of \Cref{prop:benchmark-full}(c).} Adding and subtracting
$\alpha_j+c_j^\top m_{\mathrm s}$ and using $b_j=\alpha_j+c_j^\top m$
(\Cref{prop:decomp}) gives
$b'_j-b_j=\tau_j+c_j^\top m_{\mathrm s}-c_j^\top m$.

\paragraph{The noise-corrected benchmark score.} The benchmark score of
\Cref{sec:exp}, which corrects the squared distance to a benchmark for noise and truncates it, uses $D_j=(\hat\theta_j-\theta_{\mathrm{B}})^2$, the noise variance
$N_j$ of $\hat\theta_j-\theta_{\mathrm{B}}$, and scores
$(D_j-N_j)_++V_{jj}=D_j-N_j+V_{jj}+(N_j-D_j)_+$. With a fixed benchmark,
$N_j=V_{jj}$ and the first three terms have expectation $\tilde R_j$; when $N_j$
also contains a training-bootstrap term $u_B$, as below, their expectation is
$\tilde R_j-u_B$, a shift common to all candidates. In the
experiments $V$ is replaced by $\bar V$: $N_j$ is $\bar V_{jj}$ plus the
training-bootstrap variance of the reference ATE when the reference is the ATE
of an outcome model, and $\bar V_{jj}+\bar V_{00}-2\bar V_{j0}$ when it is the
default AIPW estimate. The full score adds a candidate-dependent truncation term
$\E[(N_j-D_j)_+\mid\cG]$. With AIPW as benchmark \citep{rothenhausler2024}, the
benchmark $\hat\theta_0$ depends on the evaluation outcomes, but after
subtracting the variance of the difference and adding $V_{jj}$, the untruncated
part has expectation $(b_j-b_0)^2+V_{jj}$, which is \Cref{prop:benchmark-full}(a) and (b) with $\Delta=b_0$. The same argument applies to each comparison with another affine candidate $k$ as benchmark, with $\Delta=b_k$. Such pairwise comparisons are the building blocks of \citet{cui2024selective}, whose mixed-minimax rule adds the largest such squared difference within a row of the learner grid to the largest within a column, and is not covered by this analysis.
Direct regressions have zero conditional variance, so their scores are often tied at zero. Following the original rule, ties are broken by the smallest
squared distance to the benchmark. Breaking ties by candidate order instead
gives regret $0.716$, $0.951$ and $1.790$ on the synthetic, ACIC and C-IHDP
suites, with the same verdicts.

\FloatBarrier
\subsection{Posterior and Singular $\Omega$}
\pdfbookmark[1]{A.5  Posterior with a singular covariance matrix}{guide-a-5}

\begin{proposition}
\label{prop:posterior}
Suppose $\Omega$ is invertible, or its null space is orthogonal to $\one$ and
$\Omega^{-1}$ denotes the Moore--Penrose inverse. Under \eqref{eq:model}, the
posterior of $(\theta,b)$ given $\hat\theta$ is Gaussian with
\begin{gather*}
  \thetapost=\frac{\one^\top\Omega^{-1}r}{\one^\top\Omega^{-1}\one},\qquad
  \tau^2=\frac{1}{\one^\top\Omega^{-1}\one},\\
  \tilde b=\hat b+U\Omega^{-1}(r-\thetapost\one),\\
  P=U-U\Omega^{-1}U+\tau^2(U\Omega^{-1}\one)(U\Omega^{-1}\one)^\top
\end{gather*}
as the posterior means and covariances of $\theta$ and $b$.
\end{proposition}

Candidates that share weights, such as all direct regressions, make $\Omega$
singular. When the null space of $\Omega$ is orthogonal to $\one$, the
Moore--Penrose inverse is equivalent in exact arithmetic to removing redundant
rows (below).

\emph{Posterior.} Take a $N(0,\sigma_0^2)$ prior on $\theta$ and let
$\sigma_0\to\infty$. With $\xi=b-\hat b\sim N(0,U)$ independent of $\nu$,
$r=\theta\one+\xi+\nu$ with $\xi+\nu\sim N(0,\Omega)$, a Gaussian linear model in
$\theta$; its posterior mean and variance tend to $\thetapost$ and $\tau^2$. Given
$\theta$, $(\xi,\xi+\nu)$ is jointly normal with $\Cov(\xi,\xi+\nu)=U$, so
$\E[\xi\mid r,\theta]=U\Omega^{-1}(r-\theta\one)$ and
$\Var(\xi\mid r,\theta)=U-U\Omega^{-1}U$. Averaging over the posterior of
$\theta$ by the laws of total expectation and variance gives $\tilde b$ and $P$.
Since $\hat b$ depends only on $\cG$, conditioning on $r$ equals conditioning on
$\hat\theta$.

\emph{Singular $\Omega$.} Let $\mathcal N=\{x:W^\top x=0,\ \one^\top x=0\}$ and
$d\in\R^{2n}$ with $d_{(i,a)}=(2a-1)/n$, so $c_j=\tilde w_j-d$ where $\tilde w_j$
places $w_{ji}$ at $(i,A_i)$. If $\bar s_i>0$ and the outcome model's ATE has
positive variance under $\Sigma_\delta$ ($d^\top\Sigma_\delta d>0$), the null
space of $\Omega$ is exactly $\mathcal N$: $\Omega x=0$ iff $x^\top Ux=0$ and
$x^\top\bar Vx=0$, i.e., $W^\top x=0$ and $\Sigma_\delta^{1/2}C^\top x=0$, and
when $W^\top x=0$, $C^\top x=-(\one^\top x)d$. Duplicate direct-regression rows
and AIPW rows with a common propensity model are of this kind. For
$x\in\mathcal N$, $C^\top x=0$, so $Ux=0$, $x^\top(b-\hat b)=0$, $x^\top\nu=0$
and $x^\top r=0$: prior and data carry no uncertainty and state the same
identity. Hence $\one$, $r$, $\xi$ and $\xi+\nu$ lie in $\mathcal
N^\perp=\mathrm{range}(\Omega)$, where the model is nondegenerate and the inverse
of $\Omega$ is $\Omega^+$. Repeating the derivation on $\mathcal N^\perp$ gives
all results with $\Omega^+$, identical to removing redundant rows; $\bar
V+\one\one^\top$ is positive definite on $\mathcal N^\perp$, so the $U\to0$
argument also carries over. If the null space were not orthogonal to $\one$, the
working model would determine $\theta$ exactly in some direction, and the
pseudo-inverse would discard that information. We use a relative cutoff of $10^{-12}$.

In all 1{,}160 held-out and external experiments with known conditional means, the numerical rank of $\Omega$
is about $16$ and its numerical null space lies in $\mathcal N$. The remaining spectral condition number is large (median $10^8$--$10^{10}$). Selecting a set of
linearly independent rows and inverting instead changes the selection of
\method{} or \methodc{} in $18/560$ ACIC and $1/200$ synthetic experiments and none on external data, with
negligible changes in regret of both signs.

\FloatBarrier
\subsection{Variance of a Risk Difference}
\pdfbookmark[1]{A.6  Variance of a risk difference}{guide-a-6}

\begin{lemma}
\label{lem:riskvar}
If $(x,y)$ is bivariate normal with means $(a_1,a_2)$, variances
$p_{11},p_{22}$ and covariance $p_{12}$, then
$\Var(x^2-y^2)=4(a_1^2p_{11}+a_2^2p_{22}-2a_1a_2p_{12})
+2(p_{11}^2+p_{22}^2-2p_{12}^2)$.
\end{lemma}

\emph{Proof.} Write $x=a_1+u$, $y=a_2+v$ with $(u,v)$ zero-mean normal. Then
$x^2-y^2=a_1^2-a_2^2+2a_1u-2a_2v+u^2-v^2$. The linear part has variance
$4(a_1^2p_{11}+a_2^2p_{22}-2a_1a_2p_{12})$; since $\Var(u^2)=2p_{11}^2$,
$\Var(v^2)=2p_{22}^2$ and $\Cov(u^2,v^2)=2p_{12}^2$, the quadratic part has
variance $2(p_{11}^2+p_{22}^2-2p_{12}^2)$; the two parts are uncorrelated
because odd moments of zero-mean normals vanish. \qed

\FloatBarrier
\subsection{Evaluation Error: Full Statement and Proof of \Cref{lem:eval}}
\label{app:evalerror}
\pdfbookmark[1]{A.7  Evaluation error}{guide-evalerror}

\begin{assumption}
\label{ass:assign}
Given the training sample and $(X_k)_{k\in\cT}$, the $A_i$, $i\in\cT$, are
independent with $P(A_i=1\mid\cdot)=e(X_i)$, where $e$ is the population
propensity score, bounded away from zero and one.
\end{assumption}

\Cref{ass:assign} is a superpopulation assumption on the assignment of the evaluation units. It holds when units are i.i.d.\ and split at random. We use it only
for the rates below and the AIPW bound in the proof of \Cref{thm:regret}. The fixed-design identities of the main text do not need it. For C-IHDP, the sample split is random
and the treatment vector is fixed. The fixed-design identities apply, and the
assignment-rate results require the separate superpopulation assumption.

We omit the argument $X_i$. The main text states (a) and the orders. The full statement is as follows. The product form is not a pointwise dominance: if
$e=\hat e_j=1/2$ and $\delta_1=\delta_0=1$, the outcome model's ATE is exact while
the AIPW evaluation error is $4(n_1/n-1/2)$.

\begin{lemma}
\label{lem:eval-full}
\label{lem:eval}
\begin{enumerate}[label=(\alph*),leftmargin=*,itemsep=1pt]
  \item $\hat b_j-b_j=c_j^\top\delta=\sum_iw_{ji}\delta_{A_i}-\frac1n\sum_i(\delta_1-\delta_0)$, and the augmented candidate $\tilde\theta_j$ of \eqref{eq:bhat-aug} has $\E[\tilde\theta_j\mid\cG]-\theta=-c_j^\top\delta$.
  \item \emph{Decomposition.} With
  $w^\ast_i=\frac1n(A_i/e-(1-A_i)/(1-e))$ and under \Cref{ass:assign},
  $\hat b_j-b_j=\sum_i(w_{ji}-w^\ast_i)\delta_{A_i}
  +\bigl[\sum_iw^\ast_i\delta_{A_i}-\frac1n\sum_i(\delta_1-\delta_0)\bigr]$. The
  first term is at most $\|n(w_j-w^\ast)\|_n\|\delta_A\|_n$ in absolute value; the
  second has mean zero and variance
  $\frac1{n^2}\sum_i[\delta_1^2(1-e)/e+\delta_0^2e/(1-e)+2\delta_1\delta_0]$.
  \item \emph{AIPW.} If $w_{ji}=\frac1n(A_i/\hat e_j-(1-A_i)/(1-\hat e_j))$,
  then $\hat b_j-b_j=\frac1n\sum_i(A_i-\hat e_j)h_j$ with
  $h_j=\delta_1/\hat e_j+\delta_0/(1-\hat e_j)$, independent of the candidate's
  outcome model. With $\hat e_j\in[\underline e,1-\underline e]$,
  $|\hat b_j-b_j|\le\|e-\hat e_j\|_n\|h_j\|_n+\Op(n^{-1/2}\|h_j\|_n)$ and
  $\|h_j\|_n\le(\|\delta_1\|_n+\|\delta_0\|_n)/\underline e$.
  \item \emph{Hájek weighting and difference in means.} With
  $\bar\delta_a=\frac1n\sum_i\delta_a$, $u_1=\frac1n\sum_i(A_i-\hat e_j)/\hat e_j$
  and $u_0=\frac1n\sum_i(\hat e_j-A_i)/(1-\hat e_j)$,
  \[
  \hat b_j-b_j=\frac{1}{1+u_1}\frac1n\sum_i\frac{(A_i-\hat e_j)(\delta_1-\bar\delta_1)}{\hat e_j}
  +\frac{1}{1+u_0}\frac1n\sum_i\frac{(A_i-\hat e_j)(\delta_0-\bar\delta_0)}{1-\hat e_j},
  \]
  and $|\hat b_j-b_j|\le\underline e^{-1}(\|e-\hat e_j\|_n+\Op(n^{-1/2}))
  (\frac{n}{n_1}\|\delta_1-\bar\delta_1\|_n+\frac{n}{n_0}\|\delta_0-\bar\delta_0\|_n)$:
  the same order as AIPW, but a common over- or underestimate of one arm does not
  matter. The difference in means is the case $\hat e_j\equiv n_1/n$, for which
  \[
  \hat b_j-b_j=\frac1n\sum_i\bigl[(e-\bar e)+(A_i-e)\bigr]
  \Bigl(\tfrac{n}{n_1}(\delta_1-\bar\delta_1)+\tfrac{n}{n_0}(\delta_0-\bar\delta_0)\Bigr),
  \]
  with $\bar e=\frac1n\sum_ie$: first order in the outcome model's error with
  coefficient $\|e-\bar e\|_n$ in observational data, $\Op(n^{-1/2})$ in a
  randomized trial.
  \item \emph{Direct regression.} If $w_j=0$, $\hat b_j-b_j=-(\thetaE-\theta)$,
  shared by all direct regressions.
  \item \emph{Nearest-neighbour matching.} For nearest-neighbour matching with
  replacement and a single match $\mathrm m(i)$ (with ties, average over the tied matches),
  $\hat b_j-b_j=\frac1n\sum_{A_i=0}[\delta_1(X_{\mathrm m(i)})-\delta_1(X_i)]
  -\frac1n\sum_{A_i=1}[\delta_0(X_{\mathrm m(i)})-\delta_0(X_i)]$, bounded by $L$
  times the mean matching distance if $\delta_a$ is $L$-Lipschitz; under the
  conditions of \citet{abadie2006large} this is $\Op(Ln^{-1/k})$.
  \item \emph{TMLE (linearized).} With $E^{\mathrm{AIPW}}_j$ the error in (c) for
  the same propensity model and $S$, $D$ as in \Cref{app:tmle},
  $\hat b_j-b^{\mathrm{lin}}_j=\frac SDE^{\mathrm{AIPW}}_j+(\frac SD-1)(\thetaE-\theta)$.
  Treating the updated fits $q_{ak}$ as fixed, $|S/D-1|=\Op(\|e-\hat
  e_j\|_n+n^{-1/2})$, so the error has the AIPW order. This order is heuristic,
  because $q_{ak}$ depends on the evaluation treatments and outcomes through the
  fluctuation parameter.
\end{enumerate}
\end{lemma}

\begin{proof}
\emph{(a)} $\hat b_j=\alpha_j+c_j^\top\bar m$ and $b_j=\alpha_j+c_j^\top m$. Since $\hat b_j$ is fixed given $\cG$, $\E[\tilde\theta_j\mid\cG]-\theta=\E[\hat\theta_j\mid\cG]-\hat b_j-\theta=b_j-\hat b_j$.

\emph{(b)} Add and subtract $\sum_iw^\ast_i\delta_{A_i}$; bound the first term by
Cauchy--Schwarz. Since $\delta_{A_i}=A_i\delta_1+(1-A_i)\delta_0$,
$nw^\ast_i\delta_{A_i}-(\delta_1-\delta_0)=(A_i-e)(\delta_1/e+\delta_0/(1-e))$,
and under \Cref{ass:assign} the $A_i-e(X_i)$ are independent with mean zero and
variance $e(1-e)$.

\emph{(c)} Substituting the AIPW weights,
$A_i\delta_1/\hat e_j-\delta_1=(A_i-\hat e_j)\delta_1/\hat e_j$ and
$-(1-A_i)\delta_0/(1-\hat e_j)+\delta_0=(A_i-\hat e_j)\delta_0/(1-\hat e_j)$;
summing gives the identity, in which the outcome model, entering only through
$\alpha_j$, cancels. Writing $A_i-\hat e_j=(e-\hat e_j)+(A_i-e)$, the first part
is bounded by Cauchy--Schwarz and the second has mean zero and variance at most
$\|h_j\|_n^2/(4n)$, hence is $\Op(n^{-1/2}\|h_j\|_n)$ by Chebyshev.

\emph{(d)} With $S_1=\sum_kA_k/\hat e_j=n(1+u_1)$, the treated part equals
$\frac{1}{1+u_1}[\frac1n\sum_iA_i\delta_1/\hat e_j-(1+u_1)\bar\delta_1]$, which
gives the first sum; the control part is analogous with
$(1-A_i)/(1-\hat e_j)-1=(\hat e_j-A_i)/(1-\hat e_j)$. For the order, $1+u_1\ge
n_1/n$ and $1+u_0\ge n_0/n$, and each sum is handled as in (c). For $\hat
e_j\equiv n_1/n$, $u_1=u_0=0$; since $\sum_i(\delta_a-\bar\delta_a)=0$, any
constant may be subtracted from $A_i$, and taking $\bar e$ gives the second
form.

\emph{(e)} With $w_j=0$ only the second term of (a) remains, and
$\frac1n\sum_i(\delta_1-\delta_0)=\thetaE-\theta$.

\emph{(f)} The matching estimator is linear in $Y$, so $\sum_iw_{ji}\delta_{A_i}$
is the estimator applied to $\delta_{A_k}(X_k)$ in place of $Y_k$; subtracting
$\frac1n\sum_i(\delta_1-\delta_0)$ leaves the stated differences. By Lemma 2 of
\citet{abadie2006large}, the moments of $n^{1/k}\|X_{\mathrm m(i)}-X_i\|$ are
uniformly bounded, so the mean matching distance is $\Op(n^{-1/k})$ by Markov's
inequality.

\emph{(g)} By \Cref{app:tmle}, $w_j=(S/D)w^{\mathrm A}$ with $w^{\mathrm A}$ the
AIPW weights. With $\Theta=\thetaE-\theta$, (c) gives
$\sum_iw^{\mathrm A}_i\delta_{A_i}=E^{\mathrm{AIPW}}_j+\Theta$, so
$\hat b_j-b^{\mathrm{lin}}_j=\frac SD(E^{\mathrm{AIPW}}_j+\Theta)-\Theta$. For the
order, $D-S=\sum_k(A_k-\hat e_j)g_k$ with
$g_k=q_{1k}(1-q_{1k})/\hat e_j^2-q_{0k}(1-q_{0k})/(1-\hat e_j)^2$ and
$|g_k|\le1/(4\underline e^2)$; with $q_{ak}$ fixed, the argument of (c) gives
$|D-S|/n=\Op(\|e-\hat e_j\|_n+n^{-1/2})$. The heuristic rate for $S/D-1$
also assumes $D\ge cn$ for a constant $c>0$, as holds when the updated
fits $q_{ak}$ stay uniformly away from zero and one.
\end{proof}

A corollary of (c): AIPW candidates with the same propensity model but different
outcome models share $w_j$, $c_j$, $V_{jj}$ and the evaluation error $\eta$, so
their bias differences $\hat b_j-\hat b_k=b_j-b_k=\alpha_j-\alpha_k$ are exact.
Their ranking still depends on the common level, since
$(b_j+\eta)^2-(b_k+\eta)^2=(b_j-b_k)(b_j+b_k+2\eta)$ reverses only when $\eta$
crosses $-(b_j+b_k)/2$: rarely when the two biases share a sign, easily when they
have opposite signs and similar size, as in \Cref{prop:benchmark-full}(b).

\FloatBarrier
\subsection{Proof of \Cref{thm:components}}
\label{app:proof-components}
\pdfbookmark[1]{A.8  Proof of the error decomposition}{guide-proof-components}

\emph{(a)} Given $\cG$, $\thetaE$ and $\bar m$ are fixed and
$\E[Y_i\mid\cG]=\mu_{A_i}(X_i)$, so
$\E[\tilde\theta_v\mid\cG]=\thetaE-\sum_iv_i\delta_{A_i}$. With
$\E[\hat\theta_j\mid\cG]=\theta+b_j$ and $\thetaE-\theta=\bar\delta_\tau$,
\[
  \E[D_j(v)\mid\cG]=b_j-\bar\delta_\tau+\textstyle\sum_iv_i\delta_{A_i}
  =b_j+\sum_i(v_i-w^\ast_i)\delta_{A_i}+\xi .
\]
The noise of $D_j(v)$ is $\sum_i(w_{ji}-v_i)\varepsilon_i$, with conditional
variance $\sum_i(w_{ji}-v_i)^2s_i$ by \Cref{ass:noise}. Writing
$\sum_i(v_i-w^\ast_i)\delta_{A_i}=\frac1n\sum_in(v_i-w^\ast_i)\delta_{A_i}$, the
Cauchy--Schwarz inequality gives the bound. The term $\xi$ is the second term of
\Cref{lem:eval-full}(b): it has mean zero and variance
$\frac1{n^2}\sum_i[\delta_1^2(1-e)/e+\delta_0^2e/(1-e)+2\delta_1\delta_0]
\le\frac1{n^2\underline e}\sum_i(|\delta_1|+|\delta_0|)^2
\le(\|\delta_1\|_n+\|\delta_0\|_n)^2/(n\underline e)$, by Minkowski's inequality.
It involves neither $v$ nor $j$.

\emph{(b)} By (a), a common $v$ gives every candidate the same $\eta(v)$, and
the variance is zero only if $v_i=w_{ji}$ wherever $s_i>0$. For $v=w_j$,
$D_j(w_j)=\hat b_j$ by \eqref{eq:bhat-aug}, which is fixed given $\cG$, so
$\hat b_j-b_j=\eta(w_j)$ and (a) gives the bound.

\emph{(c)} $(\hat b_j^2+V_{jj})-(\hat b_k^2+V_{kk})=R_j-R_k+(\hat b_j^2-b_j^2)
-(\hat b_k^2-b_k^2)$, and $|\hat b_j^2-b_j^2|=|\hat b_j-b_j||\hat b_j+b_j|
\le\varepsilon_j(2|b_j|+\varepsilon_j)$; the same holds for $k$.

\emph{(d), (e)} At the observed arm,
$\delta_{A_i}=\delta_c+(A_i-\frac12)\delta_\tau$, so by \Cref{lem:eval-full}(a)
\[
  \hat b_j-b_j=\textstyle\sum_iw_{ji}\delta_c(X_i)
  +\bigl[\sum_iw_{ji}(A_i-\frac12)\delta_\tau(X_i)-\bar\delta_\tau\bigr].
\]
For constants $\delta_a\equiv d_a$, write $t_1=\sum_{A_i=1}w_{ji}$ and
$t_0=-\sum_{A_i=0}w_{ji}$. The display becomes $(t_1-1)d_1-(t_0-1)d_0$, which
is zero when $t_1=t_0=1$, proving (d). If $\delta_\tau=0$ only the first sum
remains and $\thetaE-\theta=\bar\delta_\tau=0$, proving (e). \qed

\paragraph{Further consequences.} Two consequences of \Cref{thm:components} are
used in the discussion and the experiments.

\begin{corollary}
\label{cor:components}
Under \Cref{ass:noise,ass:affine},
\begin{enumerate}[label=(\alph*),leftmargin=*,itemsep=1pt,topsep=2pt]
  \item for every $f\in\R^{2n}$, stacked as $m$, with $c_j^\top f=0$ and every
  $1/p+1/q=1$, $|\hat b_j-b_j|\le\|c_j\|_q\|\delta-f\|_p$;
  \item under \Cref{ass:assign}, for an AIPW candidate with propensity estimate
  $\hat e_j\in[\underline e,1-\underline e]$,
  $|\hat b_j-b_j|\le\underline e^{-1}\bigl(\|e-\hat e_j\|_n+\Op(n^{-1/2})\bigr)
  \bigl(\|\delta_1\|_n+\|\delta_0\|_n\bigr)$, and for Hájek weighting the same
  holds with each $\delta_a$ replaced by $\frac{n}{n_a}(\delta_a-\bar\delta_a)$.
\end{enumerate}
\end{corollary}

\emph{Proof.} For (a), $c_j^\top f=0$ gives $c_j^\top\delta=c_j^\top(\delta-f)$,
and H\"older's inequality gives the bound. Weights that sum to one over the
treated and to minus one over the controls make every pair of arm-wise constants
such a direction, which is \Cref{thm:components}(d) again. The same algebra
applied to $m$ in $b_j=\alpha_j+c_j^\top m$ gives, with
$\mu_c=\frac12(\mu_1+\mu_0)$ and $\mu_\tau=\mu_1-\mu_0$,
\[
  b_j=\alpha_j+\textstyle\sum_iw_{ji}\mu_c(X_i)
  +\bigl[\sum_iw_{ji}(A_i-\frac12)\mu_\tau(X_i)-\theta\bigr],
\]
so a direction of the outcome means that cannot bias a candidate is also a
direction of the outcome model's error that cannot affect its evaluation. The
intercept $\alpha_j$ has no counterpart in the error. The identities need no sign
condition on the weights. Reading the two terms as differences of weighted means
requires $t_1=t_0=1$. Dual norms of the imbalance also underlie the bounds for
augmented estimators in \citet[Sec.~3.3]{kallus2020generalized}. Part (b) is
\Cref{lem:eval-full}(c), with $\|h_j\|_n\le(\|\delta_1\|_n+\|\delta_0\|_n)/\underline e$
absorbing the $\Op(n^{-1/2}\|h_j\|_n)$ term, and \Cref{lem:eval-full}(d) for
Hájek weighting. It is the case of \Cref{thm:components}(b) in which the
distance of the candidate's weights from $w^\ast$ is governed by the propensity
error, the mixed-bias form of AIPW
\citep{chernozhukov2018double,rotnitzky2021characterization}; $w^\ast$ are the
weights of the Riesz representer of the ATE. \qed

\subsection{Error Propagation: Statement and Proof of \Cref{lem:fusion}}
\label{app:propagation}
\pdfbookmark[1]{A.9  Error propagation}{guide-propagation}

With $K$, $\Pi$, $G$ and $\eta$ as in \Cref{sec:regret}, let
$w_\pi=\sum_j\pi_jw_j$.

\begin{lemma}
\label{lem:fusion}
Let $\Omega$ depend only on $\cG$ and satisfy the condition of
\Cref{prop:posterior}. Then
\begin{enumerate}[label=(\alph*),leftmargin=*,itemsep=1pt,topsep=2pt]
  \item $\thetapost=\thetaE+\sum_{i\in\cT}w_{\pi i}(Y_i-\bar m_{A_i}(X_i))$ and
  $\thetapost-\theta=\sum_{i\in\cT}w_{\pi i}\varepsilon_i-\pi^\top\eta$;
  \item $\tilde b-b=G\eta+K\Pi\nu$. As $U\to0$, if $\bar V+\one\one^\top$ is
  invertible (after removing redundant rows), $\tilde b-b\to\eta$; as
  $U=tU_0$ with $U_0$ invertible and $t\to\infty$,
  $\tilde b-b\to\one\,\pi_\infty^\top\eta+\Pi_\infty\nu$, where
  $\pi_\infty$ and $\Pi_\infty$ are the limits of $\pi$ and $\Pi$.
\end{enumerate}
\end{lemma}

\emph{Proof.} \emph{(a)} By \Cref{prop:decomp} and \Cref{lem:eval},
$r_j=\hat\theta_j-\hat b_j=\theta+\nu_j-c_j^\top\delta$; merging duplicate
direct-regression rows does not change this form. With $\pi^\top\one=1$ and
$\thetapost=\pi^\top r$,
$\thetapost-\theta=\pi^\top\nu-\pi^\top C\delta=\sum_iw_{\pi i}\varepsilon_i-c_\pi^\top\delta$.
Since $r_j=\tilde\theta_j$ by \eqref{eq:bhat-aug}, the $\pi$-weighted sum gives the
first representation. Given $\cG$, $\Var(\thetapost)=\pi^\top V\pi$. Writing
$\pi_{\mathrm{DR}}$ for the weight on the merged direct-regression row,
$c_\pi^\top\delta=\sum_{j\notin\mathrm{DR}}\pi_jc_j^\top\delta-\pi_{\mathrm{DR}}(\thetaE-\theta)$:
weight on direct regression carries the outcome model's ATE error as is, and weight
on AIPW rows carries the product terms of \Cref{lem:eval-full}(c).

\emph{(b)} By \Cref{prop:posterior}, $\tilde b=\hat b+K(r-\thetapost\one)=\hat
b+K\Pi r$, and $\Pi\one=0$ gives $\Pi r=\Pi(\nu-C\delta)$. Hence $\tilde
b-b=C\delta+K\Pi(\nu-C\delta)=GC\delta+K\Pi\nu$. The limit $U\to0$ follows from
$K\Pi\to0$; for $U=tU_0$, $K\to I$,
$\pi\to U_0^{-1}\one/(\one^\top U_0^{-1}\one)$ and $G\to\one\pi^\top$. Merged
direct-regression candidates share all components. The proof uses only
$\pi^\top\one=1$, $\thetapost=\pi^\top r$ and the form of $\tilde b$, so it holds
with $\Omega^+$. \qed

\emph{Linearized rows.} For TMLE and residual balancing, let $\alpha_j(Y)$,
$w_j(Y)$ be the coefficients at the observed outcomes,
$b^{\mathrm{lin}}_j=\alpha_j+w_j^\top m_A-\theta$ with
$m_A=(\mu_{A_i}(X_i))_i$, and $\nu^{\mathrm{lin}}_j=w_j^\top(Y-m_A)$. Because the
linearization reproduces $\hat\theta_j$ at the observed data,
$\hat\theta_j=\theta+b^{\mathrm{lin}}_j+\nu^{\mathrm{lin}}_j$ and $\hat
b_j=b^{\mathrm{lin}}_j+c_j^\top\delta$ hold for every realization, and
$\tilde b-b=GC\delta+K\Pi\nu^{\mathrm{lin}}+(b^{\mathrm{lin}}-b)$ with respect to
the true bias. The two biases differ in general: for $\hat\theta=Y^2$ with
$Y\sim N(0,1)$ and $\theta=0$, $b^{\mathrm{lin}}=-Y^2$ while $b=1$. Moreover $C$,
$\bar V$, $\Omega$, $\pi$ and $K$ then vary with the evaluation outcomes and
$\nu^{\mathrm{lin}}$ need not have mean zero, so the conditional moments of
\Cref{lem:fusion} and the probability bound of \Cref{thm:regret}(b) do not apply
directly whenever such rows enter the update, even if a linear candidate is selected.

\FloatBarrier
\subsection{Proof of \Cref{thm:regret}}
\label{app:proof-regret}
\pdfbookmark[1]{A.10  Proof of the regret bound}{guide-proof-regret}

\emph{Proof of \Cref{thm:regret-main}.} By \Cref{thm:regret}(b),
$\ell_{\hat j}-\ell_{j^\ast}\le|(G\eta)_{\hat j}|+|(G\eta)_{j^\ast}|
+(S+\sigma_{j^\ast})/\sqrt\alpha+\sqrt{q_{\hat jj^\ast}(0)}$. Since $\pi^\top\one=1$,
$\Pi\one=0$ and hence $G\one=\one$, so $G\eta=\xi\one+G\epsilon$ with
$\epsilon=\eta-\xi\one$. The triangle inequality gives the stated bound, and
\Cref{thm:ownweights} bounds each entry of $\epsilon$ by
$\|n(w_k-w^\ast)\|_n\|\delta_A\|_n$, since $\eta_k=\hat b_k-b_k$. \qed

Part (a) is a pairwise comparison of scores. Parts (b) and (c) apply it to the
\method{} noise and to the conservative rule. Write $\bar\psi=\max_j\psi_j-\min_j\psi_j$;
since $q_{\hat jj^\ast}(0)\le\bar\psi$, the bounds with zero slack also hold with
$\sqrt{\bar\psi}$ in place of the penalty term; with slack $L$, as for the
conservative rule in (c), $\sqrt{\bar\psi+L}\le\sqrt{\bar\psi+T}$ takes its place. For a library $\cA$ of AIPW
candidates and the score that trusts the initial estimates ($U=0$), the AIPW case below
with (a) gives, with $h_k=\delta_1/\hat e_k+\delta_0/(1-\hat e_k)$ and
probability at least $1-\alpha$ under \Cref{ass:assign},
$\ell_{\hat j}-\ell_{j^\ast}\le\sqrt{\bar\psi}+2\max_{k\in\cA}\|h_k\|_n
(\|e-\hat e_k\|_n+\sqrt{\log(2|\cA|/\alpha)/(2n)})$. The condition for relative regret to vanish is given under Scope below.

\paragraph{Pairwise comparison (a).} Let $p_j=\sqrt{(b_j+\zeta_j)^2+V_{jj}}$,
the length of $(b_j+\zeta_j,\sqrt{V_{jj}})$; since $\ell_j$ is the length of
$(b_j,\sqrt{V_{jj}})$, the triangle inequality gives $|p_j-\ell_j|\le|\zeta_j|$.
If $\hat R_s\le\hat R_k+u$, set $d=\psi_k-\psi_s+u$; then $0\le p_s^2\le p_k^2+d$
and
\[
  \ell_s\le|\zeta_s|+\sqrt{p_k^2+d}
  \le|\zeta_s|+\sqrt{(\ell_k+|\zeta_k|)^2+d}
  \le\ell_k+|\zeta_k|+|\zeta_s|+\sqrt{d_+}.
\]
This proves (a), ties included. The middle bound keeps the sign of $d$. For $d>0$ and $a=\ell_k+|\zeta_k|$ its penalty cost is $d/(\sqrt{a^2+d}+a)$. Both
remaining constants are sharp. With two zero-variance candidates, $\zeta=0$,
$b_k=a\ge0$, $\psi_k=d>0$, $\psi_s=0$ and $b_s\uparrow\sqrt{a^2+d}$, the rule
selects $s$ and $\ell_s-\ell_k\to\sqrt{a^2+d}-a$, which is $\sqrt d$ for $a=0$.
With $\psi=0$, $b_k=y$, $b_s=x$, $0<y<x<y+2z$, $\zeta_k=z$ and $\zeta_s=-z$, the
rule selects $s$ and $\ell_s-\ell_k=x-y$ can be arbitrarily close to $2z$.

\paragraph{Finite-variance bound, part (b).} Condition on $\cG$, which we take to
include the random draws used to fit the outcome model and to estimate $U$; all rows in the
update are exactly affine and the working matrices are fixed, as in
\Cref{lem:fusion}. Write $\chi=K\Pi\nu$, so that $\zeta=G\eta+\chi$ and
$|\zeta_j|\le|(G\eta)_j|+|\chi_j|$, also for merged rows; $\chi_j$ has mean zero
and variance $\sigma_j^2$. Let $\mathcal{I}$ contain one representative of each
distinct row of $K\Pi W$, where $\nu=W\varepsilon$, and let $M=\max_j|\chi_j|$,
so that $M^2\le\sum_{j\in\mathcal{I}}\chi_j^2$ and $\E[M^2\mid\cG]\le S^2$. The index
$j^\ast$ is fixed given $\cG$, but $\hat j$ is not, so $|\chi_{\hat j}|\le M$.
By Minkowski's inequality, $\E[(M+|\chi_{j^\ast}|)^2\mid\cG]^{1/2}\le
S+\sigma_{j^\ast}$, and Markov's inequality applied to the square gives
$M+|\chi_{j^\ast}|\le(S+\sigma_{j^\ast})/\sqrt\alpha$ with conditional
probability at least $1-\alpha$. Inserting this into (a) gives (b). Since
$S\le\sqrt{J'}\max_j\sigma_j$ with $J'=|\mathcal{I}|$ and $|(G\eta)_j|\le\|G\|_\infty
\max_k|c_k^\top\delta|$, the bound implies the cruder
$2\|G\|_\infty\max_k|c_k^\top\delta|+(\sqrt{J'}+1)\max_j\sigma_j/\sqrt\alpha
+\sqrt{\bar\psi}$. Under sub-Gaussian noise with variance proxies $\tilde s_i$,
$\chi_j=\sum_ia_{ji}\varepsilon_i$ with $a_j$ fixed given $\cG$ is
sub-Gaussian with proxy
$\tilde\sigma_j^2=(K\Pi W\tilde SW^\top\Pi^\top K^\top)_{jj}$
\citep[Sec.~2.1.2 and Prop.~2.5]{wainwright2019high}, and a union bound over
$\mathcal{I}$ gives $M\le\sqrt{2\log(2J'/\alpha)}\max_j\tilde\sigma_j$ with conditional
probability at least $1-\alpha$. Using $2M$ in (a) gives the sub-Gaussian version.

\paragraph{AIPW evaluation error, a special case.} For AIPW candidates $k\in\cA$ with
propensity truncated to $[\underline e,1-\underline e]$, under
\Cref{ass:assign}, with probability at least $1-\alpha$,
$\max_{k\in\cA}|c_k^\top\delta|\le\max_{k\in\cA}\|h_k\|_n(\|e-\hat
e_k\|_n+\sqrt{\log(2|\cA|/\alpha)/(2n)})$. By \Cref{lem:eval-full}(c),
$c_k^\top\delta=\frac1n\sum_i(e-\hat e_k)h_k+\frac1n\sum_i(A_i-e)h_k$. The first
term is bounded by Cauchy--Schwarz. Given the training sample and $X$, the
summands of the second are independent with mean zero and range $|h_k(X_i)|$,
so Hoeffding's inequality \citep[Thm.~2]{hoeffding1963probability} gives
$P(|\frac1n\sum_i(A_i-e)h_k|\ge t)\le2\exp(-2nt^2/\|h_k\|_n^2)$; take
$t=\|h_k\|_n\sqrt{\log(2|\cA|/\alpha)/(2n)}$ and a union bound over $\cA$. The
score $\hat b_j^2+\bar V_{jj}$ has the form of (a) with $\zeta=C\delta$ and
$\psi_j=\Delta V_j$ for every realization, and is the $U\to0$ limit of \method{}.

\paragraph{Conservative selection, part (c).} Put $s=\hat j_c$, $h=\hat j$
and $L=\hat R_s-\hat R_h$. If the rule departs, $s=h$, $L=0$ and $\hat R_s\le\hat
R_0$. Otherwise $s=0$ and $0\le L=\hat R_0-\hat R_h\le T$ by the threshold rule.
In both cases $\hat R_s\le\hat R_0$ and $\hat R_s=\hat R_h+L\le\hat
R_{j^\ast}+L$, so (a) applies with the two triples of (c). On retention the
excess risk over the default is zero. Since $L\le T$,
$q_{sj^\ast}(L)\le\bar\psi+T$. Finally $\hat j_c\in\{\hat j,0\}$, so
$R_{\hat j_c}-R_{j^\ast}\le\max(R_{\hat j}-R_{j^\ast},R_0-R_{j^\ast})$.

\paragraph{A common error and the ranking.} For any scalar $\gamma$ write
$\zeta_j=\gamma+\xi_j$. Expanding the scores, $\hat R_s\le\hat R_k+u$ is
equivalent to $R_s-R_k\le H_{sk}$ with
\[
  H_{sk}=2\gamma\{(b_k+\xi_k)-(b_s+\xi_s)\}+2(b_k\xi_k-b_s\xi_s)
  +\xi_k^2-\xi_s^2+\psi_k-\psi_s+u,
\]
in which $\gamma^2$ cancels. For a pure shift ($\xi=0$) the bias error enters
only through $2\gamma(b_k-b_s)$. With $\gamma=-\Delta$, this is the
perturbation of \Cref{prop:benchmark-full}(b). In the large-$U$ limit of
\Cref{lem:fusion}(b) one may take $\gamma=\pi_\infty^\top\eta$, and
$\Pi_\infty\nu$ remains in $\xi$. The root-risk form
$\ell_s-\ell_k\le\sqrt{R_k+H_{sk}}-\ell_k$ is never larger than the signed
bound in (a), but it requires the true biases. \qed

\paragraph{The threshold has no exact probability interpretation.} The working
posterior is normal for the bias vector, but the threshold concerns a
difference of squared biases, which is skewed. Only under an additional normal
approximation to the risk difference is the posterior probability that
departing increases risk at most $1-\Phi(z)$. For example, if the posterior of
the risk difference is $3.4-Z^2$ with $Z\sim N(0,1)$, the ratio of mean to
standard deviation is about $1.70>1.645$, so the rule departs, yet the
posterior probability that the difference is negative is about $6.5\%$.

\paragraph{Scope.} (a) and (c) hold for every realization, (a) for any
selector minimizing a score of the stated form. (b) requires every row in the update to satisfy \Cref{ass:affine}. The AIPW case involves only the AIPW candidates. The statement about the score
$\hat b_j^2+\bar V_{jj}$ does not pass through the update. (b) covers the sub-library of
exactly affine candidates. With linearized TMLE and residual-balancing rows, the remainder $b^{\mathrm{lin}}-b$ is not controlled, so (b) gives no guarantee
for selection over the full library (\Cref{app:proofs}, linearized rows). Relative regret: if $B_n$ denotes the whole bound on
$\max_{k\in\cA}|c_k^\top\delta|$ in the AIPW case, including $\max_k\|h_k\|_n$, and $R_{j^\ast}>0$, the
bound implies
$(\sqrt{R_{\hat j}}-\sqrt{R_{j^\ast}})/\sqrt{R_{j^\ast}}\to0$ when
$B_n=\op(\sqrt{R_{j^\ast}})$ and $\bar\psi=\op(R_{j^\ast})$. This is demanding:
even with correct propensity models, the random part of $B_n$ is
$\Op(n^{-1/2})$ unless $\|h_k\|_n\to0$, the same order as $\sqrt{R_{j^\ast}}$ for
an unbiased weighting candidate. Pointwise consistency of the outcome model is not
necessary either: with $e=\hat e_k=1/2$, $\delta_1=1$ and $\delta_0=-1$,
$h_k=0$ and every AIPW evaluation is exact. Regarding library size, the noise
term of (b) is at most $(\sqrt{J'}+1)\max_j\sigma_j/\sqrt\alpha$ under
finite variance, and grows as $\sqrt{\log J'}$ under sub-Gaussian noise. It is $\Op(n^{-1/2})$ when $J'$ is fixed, $\|K\Pi\|$ is
bounded and every row in the update has $V_{jj}=\Op(n^{-1})$, which holds for truncated
weighting estimators and, by Lemma 3(i) of \citet{abadie2006large}, for
nearest-neighbour matching with replacement.

\FloatBarrier
\FloatBarrier
\section{Candidate Representations and Selection Algorithm}
\label{app:discussion}
\pdfbookmark[0]{B. Candidate representations and selection algorithm}{guide-discussion}

\subsection{Candidates and Their Affine Representations}
\label{app:affine}
\pdfbookmark[1]{B.1  Affine representations}{guide-affine}

\Cref{ass:noise} holds in all our semi-synthetic benchmarks. For AIPW with
fitted propensity $\hat e_j$,
$w_{ji}=\frac1n\bigl(A_i/\hat e_j(X_i)-(1-A_i)/(1-\hat e_j(X_i))\bigr)$. In our
library, 44 of the 70 candidates are exactly affine. The nearest-neighbour
matching candidate matches both arms with replacement on an inverse-variance
weighted Euclidean distance, with one match and tied matches averaged. Its
weights, those of kernel matching (Epanechnikov kernel, weights normalized for
every unit with a neighbour) and those of the difference in means and the Hájek
estimators sum to one over the treated and to minus one over the controls to
floating-point precision in all cached experiments. The bias correction of
bias-corrected matching is a regression fitted on the evaluation sample, which
is linear in the outcomes. In some ACIC settings its design matrix is rank
deficient, and the stored affine representation reproduces the estimates to
within $4.4\times10^{-3}$ rather than to floating-point precision.

The regret $R_{\hat j}-\min_jR_j$ concerns the selected candidate. It is neither
the mean squared error of the whole select-then-report procedure nor a statement
about coverage after selection. In our benchmarks, always picking the
lowest-risk candidate would leave $4\%$--$15\%$ of the summed risk of always
using AIPW.

\subsection{Algorithm}
\label{app:algorithm}
\pdfbookmark[1]{B.2  Algorithm}{guide-algorithm}

\Cref{alg:fusion} gives \method{} and \methodc{} step by step, with the settings
used in all experiments.

\begin{algorithm}[!htbp]
  \caption{\method{} and \methodc{}}
  \label{alg:fusion}
  \begin{algorithmic}[1]
    \REQUIRE training and evaluation samples; candidates with estimates
    $\hat\theta_j$ and affine forms $(\alpha_j,w_j)$; outcome model $E$; default
    candidate $0$ (AIPW); $\lambda=8$, $z=1.645$, $B=8$
    \STATE Fit $E$ on the training sample; predict $\bar m$ for all evaluation
    units under both treatments
    \STATE $\hat b_j\gets\alpha_j+c_j^\top\bar m$ for every $j$
    \STATE $\Sboot\gets$ covariance of $\bar m$ over $B$ bootstrap resamples of
    the training sample; $\hat d,\hat\rho\gets$ half-split residuals;
    $U\gets C(\Sboot+\lambda\hat d\hat d^\top+\hat\rho)C^\top$; $\bar V$ from
    cross-fitted residual variances
    \STATE Compute $\thetapost,\tilde b,P$ by \eqref{eq:posterior} with
    $\Omega=U+\bar V$, $r=\hat\theta-\hat b$
    \STATE $\hat R_j\gets\tilde b_j^2+P_{jj}+\bar V_{jj}$;
    $\hat j\gets\argmin_j\hat R_j$; \method{} returns $(\hat j,\hat\theta_{\hat j})$
    \IF{$\hat R_0-\hat R_{\hat j}>z\,\sd_{\mathrm{post}}(b_0^2-b_{\hat j}^2)$
    (\Cref{lem:riskvar})}
      \STATE \textbf{return} $(\hat j,\hat\theta_{\hat j})$ \hfill (\methodc{})
    \ELSE
      \STATE \textbf{return} $(0,\hat\theta_0)$
    \ENDIF
  \end{algorithmic}
\end{algorithm}

For the linearized TMLE and residual-balancing rows, $C$ and $\bar V$ depend on
the evaluation outcomes, and the working model is a first-order approximation.
\methodc{}'s threshold is a fixed multiple of a working posterior standard
deviation, not an error-rate guarantee, since $\hat j$ is a minimum over many
candidates.

\FloatBarrier

\section{Linearization of Nonlinear Candidates}
\label{app:linearization}
\pdfbookmark[0]{C. Linearization of nonlinear candidates}{guide-linearization}

TMLE and residual balancing use the evaluation outcomes in their final step. We
expand them to first order at the observed $Y$:
$\hat\theta_j(Y')\approx\hat\theta_j(Y)+\sum_iw_{ji}(Y'_i-Y_i)$ with
$w_{ji}=\partial\hat\theta_j/\partial Y_i|_Y$ and
$\alpha_j=\hat\theta_j(Y)-\sum_iw_{ji}Y_i$, which reproduce $\hat\theta_j$ at the
observed data but depend on the evaluation outcomes through the expansion point. Compared
with 2{,}000 Monte Carlo redraws of the noise, the linearized conditional risk is
within $\pm5\%$ (TMLE) and $\pm7\%$ (residual balancing) in 90\% of evaluation
experiments.

\FloatBarrier
\subsection{TMLE}
\pdfbookmark[1]{C.1  TMLE}{guide-c-1}
\label{app:tmle}

For logistic TMLE \citep{vanderlaan2006targeted,gruber2010targeted},
scale outcomes to $Y^*_i=(Y_i-\ell)/(u-\ell)$ using the observed range
$[\ell,u]$ across both halves, fixed for derivatives and redraws.
With scaled initial fits $\bar Q^0_a$,
$H_{1i}=1/\hat e(X_i)$, $H_{0i}=-1/(1-\hat e(X_i))$ and
$H_i=A_iH_{1i}+(1-A_i)H_{0i}$, the fluctuation $\hat\epsilon$ solves
$F(\epsilon,Y^*)=\sum_iH_i(Y^*_i-p_i(\epsilon))=0$ with
$p_i(\epsilon)=\mathrm{expit}(\mathrm{logit}\,\bar Q^0_{A_i}(X_i)+\epsilon H_i)$,
and $\hat\theta=\frac{u-\ell}{n}\sum_i(q_{1i}-q_{0i})$ with
$q_{ai}=\mathrm{expit}(\mathrm{logit}\,\bar Q^0_a(X_i)+\hat\epsilon H_{ai})$.
Holding the range and initial fits fixed, only $\hat\epsilon$ varies with $Y$.
Let $D=\sum_kH_k^2p_k(1-p_k)$ and
$S=\sum_k[q_{1k}(1-q_{1k})/\hat e(X_k)+q_{0k}(1-q_{0k})/(1-\hat e(X_k))]$.
Clipping $\bar Q^0_a$ to $[0.005,0.995]$ gives $D>0$ at every finite iterate,
so $F$ decreases strictly. A finite root may fail to exist (e.g., all
treated outcomes at $u$ and controls at $\ell$). We flag nonconvergence at
the Newton iteration limit. At a finite root, implicit differentiation gives $\partial\hat\epsilon/\partial Y_i=H_i/((u-\ell)D)$; with
$\partial\hat\theta/\partial\epsilon=(u-\ell)S/n$,
\[
  w_i=\frac{S}{D}\cdot\frac1n\Bigl(\frac{A_i}{\hat e(X_i)}-\frac{1-A_i}{1-\hat e(X_i)}\Bigr),
\]
the AIPW weights scaled by $S/D$. Under \Cref{ass:assign}, treating $q_{ak}$ as fixed
gives $\E[D\mid X]=S$ for $\hat e=e$, suggesting similar weights. The second-order remainder is
$\frac{u-\ell}{2n}(S_2-SD_2/D)\Delta_1^2+O(|\Delta_1|^3)$ with
$\Delta_1=\sum_iH_i(Y'_i-Y_i)/((u-\ell)D)=\Op(n^{-1/2})$ for redrawn noise,
$D_2=\sum_kH_k^3p_k(1-p_k)(1-2p_k)$ and $S_2$ defined analogously; with
truncated propensities and fits bounded away from $0$ and $1$, the relative
linearization error is $\Op(n^{-1/2})$. All 25 fits converged on the observed data in all $1{,}160$ experiments with known means.

\FloatBarrier
\subsection{Residual Balancing}
\pdfbookmark[1]{C.2  Residual balancing}{guide-c-2}

For arm $a$ with units $\cT_a$, approximate balancing weights $\gamma_a$
\citep{athey2018approximate}, which depend only on $\cG$, and target covariate
mean $\bar x$, the estimator is $\hat\theta=\hat\mu_1-\hat\mu_0$ with
$\hat\mu_a=\sum_{i\in\cT_a}\gamma_{ai}Y_i+(\bar x-\sum_{i\in\cT_a}\gamma_{ai}X_i)^\top\hat\beta_a$,
where $\hat\beta_a$ is an elastic-net fit on $\cT_a$ with penalty
$\lambda_a[\rho\|\beta\|_1+\frac{1-\rho}{2}\|\beta\|_2^2]$. On the active set
$\mathcal S$ with signs $z$, the KKT conditions give
$\hat\beta_{a,\mathcal S}=M^{-1}(\frac{1}{n_a}X_{a,\mathcal S}^\top Y_a-\lambda_a\rho z)$
with $M=\frac{1}{n_a}X_{a,\mathcal S}^\top X_{a,\mathcal S}+\lambda_a(1-\rho)I$,
affine in $Y_a$ for fixed $(\mathcal S,z,\lambda_a)$. With residual imbalance
$\chi_a=(\bar x-\sum_{i\in\cT_a}\gamma_{ai}X_i)_{\mathcal S}$,
\[
  w_i=(2A_i-1)\Bigl(\gamma_{A_ii}+\frac{1}{n_{A_i}}\chi_{A_i}^\top M^{-1}X_{i,\mathcal S}\Bigr):
\]
the balancing weight plus a regression term that shrinks as balance improves.
The representation is exact locally when the KKT inequalities are strict off the active set. It is approximate when the active set changes under redrawn noise or
when $\lambda_a$ is reselected by cross-validation. We check KKT residuals in
every experiment (\Cref{app:numerics}).

\FloatBarrier
\section{Experimental Details}
\label{app:protocol}
\pdfbookmark[0]{D. Experimental details}{guide-protocol}

\subsection{Candidate Library}
\pdfbookmark[1]{D.1  Candidate library}{guide-d-1}

Outcome and propensity models each use five learners: ridge or logistic
regression, SVM, random forest, XGBoost and MLP, with hyperparameters set as in
the public code of \citet{huang2024robustness}. The library contains 10 direct
regressions (separate and single models, five each), 5 Hájek weighting, 25 AIPW
and 25 TMLE estimators ($5\times5$), and five others: difference in means,
nearest-neighbour matching, bias-corrected matching, kernel matching and
residual balancing. The default is AIPW with an XGBoost outcome model and a
logistic propensity model. BART and causal forests are too slow per experiment
to serve as candidates and are not among the 70. BART is also one of the nine outcome models of \Cref{sec:exp-cross}. Among the 1{,}160
experiments with known means, 60 of 70 candidates have the lowest risk at least
once and the most frequent winner does so in 15.3\% of experiments. By single-draw absolute error over the same 1{,}160 experiments, every candidate
is best at least once and the most frequent winner accounts for 6.7\%.

\FloatBarrier
\subsection{Data Tiers}
\pdfbookmark[1]{D.2  Data tiers}{guide-d-2}

\begin{table}[!htbp]
  \caption{Data tiers. ``Seen'': whether results of the method on these data were seen during design; ``Used'': whether they informed the settings.}
  \label{tab:app-GT}
  \centering
  \footnotesize
  \setlength{\tabcolsep}{5pt}
  \begin{tabular}{@{}>{\raggedright}p{0.24\textwidth}>{\raggedright}p{0.12\textwidth}p{0.06\textwidth}>{\raggedright}p{0.22\textwidth}>{\raggedright}p{0.09\textwidth}>{\raggedright\arraybackslash}p{0.13\textwidth}@{}}
    \toprule
    Source & Tier & Size & Use & Seen & Used \\
    \midrule
    Tasks drawn from CausalPFN's training prior (known truth) & Development & any & All hyperparameters ($\lambda=8$, $z=1.645$) & yes & hyperparameters only \\
    Further synthetic data-generating processes & Development & --- & Checks outside the prior & yes & design iterations, not hyperparameters \\
    ACIC 2016, the 69 settings not used for testing & Development & --- & As above & yes & as above \\
    Synthetic, early experiments of the 4 test settings & Development (early evaluation) & 400 & Comparison with all baselines & yes & no \\
    ACIC 2016, replications 1--30 of the 8 test settings & Development (early evaluation) & 240 & As above & yes & no \\
    IHDP, standard 100 replications & Development (early evaluation) & 100 & As above & yes & no \\
    Synthetic, new data-generating processes of the 4 settings (5 each, 10 replications) & Held-out & 200 & Evaluated once with settings from development & no & no \\
    ACIC 2016, replications 31--100 of the 8 settings & Held-out & 560 & As above & no & no \\
    C-IHDP, new seeds (iterations 1001--1100) & Held-out (new) & 100 & As above, same rules as \Cref{tab:main} & no & no \\
    \citet{hahn2020bayesian} (4 settings, 50 each) & External & 200 & Chosen after held-out testing and evaluated once per source & no & no \\
    \citet{kang2007demystifying} & External & 100 & As above & no & no \\
    \bottomrule
  \end{tabular}
\end{table}

\paragraph{Kang--Schafer ATE adaptation.}
Our generator follows the ATE adaptation of \citet[Section~5]{robins2020doublerobust}:
$Z\sim N(0,I_4)$, only
$X=(e^{Z_1/2},\,10+Z_2/(1+e^{Z_1}),\,(Z_1Z_3/25+0.6)^3,\,(Z_2+Z_4+20)^2)$
is observed, and the original response-indicator mechanism is used for treatment,
$A\mid Z\sim\operatorname{Bernoulli}\{\operatorname{expit}(-Z_1+0.5Z_2-0.25Z_3-0.1Z_4)\}$.
We use their $\gamma\equiv0$ case: both arms have conditional mean
$\mu_0=\mu_1=210+27.4Z_1+13.7(Z_2+Z_3+Z_4)$, and the observed outcome is
$Y=\mu_A+\varepsilon$ with independent standard-normal noise. The code generates this observed outcome directly rather than sampling two potential-outcome vectors.
There are 100 independent replications of 1{,}000 units, each split in halves. The evaluation-sample truth is $\theta=n^{-1}\sum_{i\in\cT}(\mu_{1i}-\mu_{0i})=0$,
with known noiseless means and unit noise variance.

We evaluated earlier versions on the development samples in \Cref{tab:app-GT}. These comparisons did not change the final settings. The equivariance check
uses 20 development tasks, and the cross-fitting check uses 310 held-out
experiments. Each experiment splits the data in halves at random. The synthetic settings
are S03, S05, S07 and S08, and the ACIC settings are $1,11,\ldots,71$. C-IHDP uses
the original NPCI code (setting A) with new seeds (iterations 1001--1100). Before generating them, we checked that the code with the original seed reproduces the
first published IHDP-100 replication exactly. The NPCI code keeps the real IHDP
covariates and treatment vector and simulates outcomes. The third-party WGAN implementation divides
by zero for $n\le528$, so WGAN is not computable on the Hahn et al.\ data.

\FloatBarrier
\subsection{Metrics}
\pdfbookmark[1]{D.3  Metrics}{guide-d-3}

The primary metric is setting-normalized relative regret (\Cref{sec:exp-setup}).
We also report three further metrics: the summed regret over all experiments divided by summed default risk, the per-experiment ratio averaged over experiments, and the ratio of summed single-draw squared errors to the default's. Rankings are evaluated
against three targets: conditional risk $R_j$; single-draw absolute error
$|\hat\theta_j-\theta|$; and the setting-average squared error over all
experiments of the setting, the target of simulation-based selection. These
targets differ, and each family of methods does best on the target closest to
its construction (\Cref{app:extra-metrics}). Conditional risk follows
\citet{kallus2020generalized}, who uses it to construct optimal weights for a
sample average effect on the treated, not to rank existing estimators.

\FloatBarrier
\subsection{\method{} Implementation}
\pdfbookmark[1]{D.4  ARES implementation}{guide-d-4}

We estimate $\Sboot$ from 8 bootstrap resamples of training data alone
(rank at most 7). Let $u_i$ be the residual from predicting each training
half with the model fitted on the other. Within arm $a$, XGBoost regresses
$u_i$ on $X_i$ to predict $\hat d_a$ at evaluation units. Separately,
the five-fold mean squared prediction error $\bar s_a$ of XGBoost in that arm
serves as a noise proxy and can include model error. We use $\bar s_i=\bar s_{A_i}$
and $\hat\rho_a=[\operatorname{mean}_a(u_i^2)-\bar s_a]_+$, entering as
$\sum_a\hat\rho_a C_a C_a^\top$. The
pseudo-inverse uses relative cutoff $10^{-12}$. Settings: $\lambda=8$,
$z=1.645$, $B=8$. CausalPFN is run with the official package
(\texttt{causalpfn} 0.1.5) and weights. The four metrics reported in its paper
on IHDP and ACIC reproduce to two decimals. We differ from the default usage in
two respects that affect only ACIC (one-hot rather than integer coding of
categorical variables; the full training sample as context rather than at most 1{,}024 rows per arm). On 40 ACIC experiments, the official usage does not help
(\method{}'s regret $0.803\to0.952$, interval containing zero).

\FloatBarrier
\subsection{Comparators}
\pdfbookmark[1]{D.5  Comparators}{guide-d-5}

All simulation and resampling methods use all 70 candidates and 80 simulated
data sets (the original papers mostly use 1{,}000 or 2{,}000), reuse the
hyperparameters tuned on the real training sample, and target the ATE.

\begin{table}[!htbp]
  \caption{Comparator implementations.}
  \label{tab:app-G2}
  \centering
  \footnotesize
  \setlength{\tabcolsep}{5pt}
  \begin{tabular}{@{}>{\raggedright}p{0.17\textwidth}>{\raggedright}p{0.3\textwidth}>{\raggedright\arraybackslash}p{0.45\textwidth}@{}}
    \toprule
    Method & Source & Main differences from the original \\
    \midrule
    Random-forest generator & Own implementation following Synth-Validation & Random-forest outcome functions (cross-fitted), one outcome function; covariates resampled with replacement, treatment from the estimated propensity, noise from local normal residuals of nearest neighbours \\
    CausalPFN generators & Own design; CausalPFN from package \texttt{causalpfn} 0.1.5 with official weights & Outcome function is CausalPFN's posterior mean; the targeted version draws 8 context bootstraps, applies one targeting step to each, and generates 10 data sets per draw \\
    EMCS-placebo & Own implementation \citep{huber2013performance,advani2019mostly} & Sample size $N$ (original: number of controls); sampled separately from disjoint control halves for training and evaluation \\
    EMCS-structured & Own implementation \citep[App.~C]{advani2019mostly} & Multinomial logit for ACIC's categorical variables; no NSW-specific steps \\
    WGAN simulation & Authors' code \texttt{gsbDBI/ds-wgan} (commit ee7fa67), unmodified & Two conditional WGANs (batch size 512); truth is the ATE of a generated population of $10^6$; division by zero for $n\le528$ \\
    Bootstrap selection & Own implementation \citep{advani2019mostly} & Training and evaluation samples resampled separately with replacement \\
    Berti & Reimplemented from the author's code (\texttt{foundation-causality0}, commit 3e80b62), features copied & Inputs: task metadata, 70 estimates, 70 standard errors, 70 masks and summaries; trained leave-one-setting-out on the other synthetic and ACIC settings (original: within one simulator, 6 candidates) \\
    Cui--Tchetgen Tchetgen & Own implementation of the mixed-minimax criterion & $5\times5$ grids of AIPW and of TMLE candidates using existing estimates (two-fold version in \Cref{app:extra-metrics}); same learners and tuning as the candidates; ties broken by propensity learner, then outcome learner, in the order linear, SVM, random forest, XGBoost, MLP \\
    TMLE / AIPW with Super Learner & Own implementation (Python) & 10-fold cross-validation, NNLS meta-learner; base-learner hyperparameters from the candidates' tuning on the full training sample \\
    \bottomrule
  \end{tabular}
\end{table}

\FloatBarrier
\subsection{Resampling}
\pdfbookmark[1]{D.6  Resampling}{guide-d-6}

All intervals are paired bootstrap intervals. For the comparisons
within 25 AIPW candidates, the 44-candidate comparisons with generators,
full residuals and shared references, and the redraw and simulation-budget
checks, we use 10{,}000 paired percentile resamples. Within each setting we
resample generating processes for the synthetic suite and designs elsewhere.
We average the 200 redraws within each design before resampling.
For sensitivity to multiplicity, we use 20{,}000 resamples and twice the
smaller bootstrap tail frequency at zero (adding one to each tail count
and to the denominator, capping the result at one). We apply Holm's
procedure at 5\% across the three suites, or all 27 model--suite pairs,
separately for each contrast, metric and evaluation protocol. The intervals
themselves are unadjusted. These analyses reuse the same 860 designs.
Two unavailable BART fits leave 98 paired C-IHDP designs for that model.

\begin{table}[!htbp]
  \caption{Resampling used for intervals.}
  \label{tab:app-G1}
  \centering
  \small
  \setlength{\tabcolsep}{5pt}
  \begin{tabular}{@{}>{\raggedright}p{0.55\textwidth}l>{\raggedright\arraybackslash}p{0.25\textwidth}@{}}
    \toprule
    Tables & Resamples & Strata or clusters \\
    \midrule
    \Cref{tab:main} (except Rothenhäusler), \Cref{tab:app-T6,tab:app-T8}, external comparisons (except Rothenhäusler), marks in \Cref{tab:app-T13,tab:app-T13b}, \Cref{tab:app-T5b}, \Cref{app:extra-metrics,app:cf} (except as noted above) & 2{,}000 & setting-stratified; synthetic not clustered \\
    Rothenhäusler rows; sensitivity analyses & 20{,}000 & setting-stratified \\
    \Cref{tab:app-T14,tab:app-T15,tab:app-T15b} (comparisons across outcome models), \Cref{tab:x4}, \Cref{tab:app-own-shared} and \Cref{tab:shared-ref} & 10{,}000 & multinomial; synthetic clustered by data-generating process; C-IHDP resamples experiments; other sources resample experiments within settings \\
    \Cref{tab:app-T7b} & 2{,}000 & setting-stratified; one random-number stream for all comparisons \\
    \Cref{tab:cross-pairs}, \Cref{fig:cross} and the 70-candidate comparisons in \Cref{sec:exp-cross} & 2{,}000 & setting-stratified \\
    \bottomrule
  \end{tabular}
\end{table}

\FloatBarrier
\section{Computation Time}
\label{app:timing}
\pdfbookmark[0]{E. Computation time}{guide-timing}

\begin{table}[!htbp]
  \caption{Computation time per experiment in seconds: median (range) over 10 held-out experiments per suite.}
  \label{tab:app-D1}
  \centering
  \small
  \setlength{\tabcolsep}{3pt}
  \begin{tabular}{@{}llcc@{}}
    \toprule
    Component & Type & Synthetic: median (range) & ACIC: median (range) \\
    \midrule
    Fitting the 70 candidates (shared) & CPU & 177 (87--350) & 157 (94--265) \\
    \method{}: affine forms & CPU & 0.615 (0.529--0.643) & 7.26 (6.56--7.94) \\
    \method{}: $\bar s$ & CPU & 0.604 (0.127--2.16) & 0.725 (0.219--2.64) \\
    \method{}: scoring (both variants) & CPU & 0.124 (0.116--0.188) & 0.265 (0.200--0.283) \\
    \method{}: total CPU beyond candidate fitting & CPU & 1.35 (0.909--2.93) & 8.32 (7.25--11) \\
    \method{}: outcome model predictions (mean, 8 bootstraps, half-splits) & GPU & 0.490 (0.471--0.547) & 0.919 (0.873--1.01) \\
    CausalPFN generator & CPU & 516 (395--735) & 1306 (909--3812) \\
    CausalPFN gen.-targeted & CPU & 517 (397--737) & 1304 (914--3813) \\
    Random-forest generator & CPU & 512 (393--722) & 1322 (948--3778) \\
    Bootstrap selection & CPU & 539 (432--732) & 1245 (951--3556) \\
    EMCS-placebo & CPU & 609 (505--775) & 1321 (1038--3587) \\
    EMCS-structured & CPU & 483 (378--717) & 1596 (948--6040) \\
    WGAN simulation (incl. GPU training) & CPU+GPU & 623 (504--845) & 1983 (1274--6907) \\
    Berti (excl. forest) & CPU & 4.04 (1.58--7.43) & 8.74 (4.92--11) \\
    Berti (incl. fitting its forest) & CPU & 508 (505--511) & 447 (444--450) \\
    Cui--Tchetgen Tchetgen ($S=1$) & CPU & 0.0003 (0.0003--0.0003) & 0.0003 (0.0003--0.0003) \\
    Cui--Tchetgen Tchetgen ($S=2$, App.~\ref{app:extra-metrics}) & CPU & 4.32 (3.42--5.92) & 6.02 (4.18--11) \\
    TMLE and AIPW with Super Learner (shared nuisance) & CPU & 37 (35--44) & 47 (37--97) \\
    \bottomrule
  \end{tabular}
\end{table}

Measurements were taken on one GPU instance (three RTX 4090, 48 CPU cores) on
2026-11-25 with frozen code, on 10 held-out experiments per suite drawn without
replacement. Each process is single-threaded (OMP, MKL, OpenBLAS and torch set
to one thread) and runs all methods of an experiment in sequence. Six such processes ran concurrently, two per GPU. Values are wall-clock seconds of
single-threaded processes. CPU-to-wall ratios have median $0.998$, and a strictly
sequential check agrees within $0.96$--$1.01$. The \method{} CPU rows were remeasured
after building the affine forms of matching candidates from a single matching
call, which left every selection unchanged. ACIC experiment 2:1:0:53 is included. On it, the simulation methods take 3{,}556--6{,}907 seconds because
refitting the candidates is itself slower. Excluding the shared fitting, \method{}
costs $0.3\%$--$0.8\%$ of the simulation methods; including it, $23\%$--$27\%$
(synthetic) and $7.5\%$--$11.5\%$ (ACIC).

\FloatBarrier
\section{Supplementary Analyses}
\label{app:crossfit}
\pdfbookmark[0]{F. Supplementary analyses}{guide-crossfit}

\FloatBarrier
\subsection{Further Metrics on the Held-Out Suites}
\label{app:extra-metrics}
\pdfbookmark[1]{F.1  Held-out suites}{guide-extra-metrics}

In these tables, bold marks the best value in each column (oracle and
benchmark rows excluded) and the values of \method{} and \methodc{}.

\begin{table}[!htbp]
  \caption{Four aggregations on the held-out suites. Each cell: setting-normalized regret / summed regret / per-experiment regret / ratio of summed single-draw squared errors to the default's; lower is better.}
  \label{tab:app-T2}
  \centering
  \small
  \setlength{\tabcolsep}{5pt}
  \begin{tabular}{@{}lcc@{}}
    \toprule
    Method & Synthetic & ACIC \\
    \midrule
    \methodc{} & \textbf{0.556} / \textbf{0.534} / \textbf{0.709} / \textbf{0.629} & \textbf{0.677} / \textbf{0.335} / \textbf{0.870} / \textbf{0.385} \\
    \method{} & \textbf{0.450} / \textbf{0.446} / \textbf{0.667} / \textbf{0.566} & \textbf{0.618} / \textbf{0.302} / 1.062 / \textbf{0.351} \\
    CausalPFN generator & 0.507 / 0.478 / 0.725 / 0.612 & 0.826 / 0.852 / 0.994 / 0.870 \\
    CausalPFN gen.-targeted & 0.578 / 0.550 / 0.867 / 0.637 & 0.822 / 0.780 / 1.024 / 0.809 \\
    Benchmark selection (CausalPFN) & 1.394 / 1.490 / 2.511 / 0.741 & 4.928 / 1.274 / 12.41 / 0.826 \\
    Always AIPW & 0.939 / 0.947 / 0.912 / 1 & 0.911 / 0.957 / \textbf{0.852} / 1 \\
    \bottomrule
  \end{tabular}
\end{table}

Under the per-experiment metric on ACIC, \method{} is worse than always using AIPW
($+0.209$, $[0.026,0.407]$) and \methodc{} shows no detected difference
($+0.017$, $[-0.098,0.164]$): in the few experiments where the default is already
very accurate, they sometimes select a candidate with several times its risk.
\methodc{} selects a candidate riskier than AIPW in 30 of 560 ACIC
experiments and a less risky one in 134. Without its five worst experiments, its per-experiment value falls from $0.870$ to $0.754$, against $0.855$ for AIPW. On early
development data (ACIC settings 61 and 71) such errors averaged about $0.02$
outcome standard deviations, at worst about $0.13$. \methodc{} departs
from AIPW in $29.3\%$ of ACIC and $56.5\%$ of synthetic experiments. The worst
5\% of experiments account for $0.25$ and $0.26$ of \methodc{}'s summed
regret on the synthetic and ACIC suites, against $0.26$--$0.35$ and $0.31$ for
the CausalPFN generators.

\begin{table}[!htbp]
  \caption{Benchmark rows on the held-out suites. They report an estimate directly and are not candidates in the library; this table uses single-draw squared error (for CausalPFN, the conditional risk of the reported value, its squared distance to $\theta$, is compared in \Cref{tab:x8-acic} for ACIC). Paired differences are \methodc{} $-$ benchmark (negative favours \methodc{}), computed with one random-number stream.}
  \label{tab:app-T7b}
  \centering
  \footnotesize
  \setlength{\tabcolsep}{3pt}
  \begin{tabular}{@{}lcccccc@{}}
    \toprule
    Method & Synth.: ratio & Synth.: norm. & Synth.: diff. & ACIC: ratio & ACIC: norm. & ACIC: diff. \\
    \midrule
    \methodc{} & \textbf{0.629} & \textbf{0.648} & --- & \textbf{0.385} & \textbf{0.766} & --- \\
    \method{} & \textbf{0.566} & \textbf{0.570} & --- & \textbf{0.351} & \textbf{0.715} & --- \\
    Always BART & 0.669 & 0.689 & \begin{tabular}[c]{@{}c@{}}−0.041\\{\scriptsize [−0.207, 0.091]}\end{tabular} & 0.452 & 0.879 & \begin{tabular}[c]{@{}c@{}}−0.113\\{\scriptsize [−0.502, 0.114]}\end{tabular} \\
    Always causal forest & 0.866 & 0.887 & \begin{tabular}[c]{@{}c@{}}−0.239\\{\scriptsize [−0.483, −0.055]}\end{tabular} & 1.713 & 4.186 & \begin{tabular}[c]{@{}c@{}}−3.420\\{\scriptsize [−4.721, −2.785]}\end{tabular} \\
    Reporting CausalPFN's ATE & 0.738 & 0.739 & \begin{tabular}[c]{@{}c@{}}−0.090\\{\scriptsize [−0.256, 0.042]}\end{tabular} & 0.837 & 2.806 & \begin{tabular}[c]{@{}c@{}}−2.040\\{\scriptsize [−3.000, −1.475]}\end{tabular} \\
    \bottomrule
  \end{tabular}
\end{table}

The three benchmark rows report an estimate directly and are not candidates in the library. This table scores them by single-draw squared error. On the held-out suites \methodc{} shows no detected difference from always
using BART and is better than always using a causal forest. It is far better than reporting CausalPFN's ATE on ACIC. On early development data BART was
better on ACIC, but this did not recur on held-out data.

\begin{table}[!htbp]
  \caption{Two further comparators on the held-out suites: ratio of summed single-draw squared errors to the default's; paired differences \methodc{} $-$ row on setting-normalized single-draw squared error (negative favours \methodc{}).}
  \label{tab:app-T8}
  \centering
  \small
  \setlength{\tabcolsep}{5pt}
  \begin{tabular}{@{}lccc@{}}
    \toprule
    Method & Synthetic & ACIC & Paired diff.\ (synthetic / ACIC) \\
    \midrule
    \methodc{} & \textbf{0.629} & \textbf{0.385} & --- \\
    \method{} & \textbf{0.566} & \textbf{0.351} & --- \\
    Cui--Tchetgen Tchetgen, AIPW grid & 1.079 & 1.423 & −0.408 [−0.717, −0.171] / −1.371 [−1.919, −0.936] \\
    Cui--Tchetgen Tchetgen, TMLE grid & 0.885 & 1.084 & −0.221 [−0.378, −0.059] / −0.280 [−0.454, −0.099] \\
    TMLE with Super Learner & 1.183 & 1.015 & −0.512 [−0.804, −0.291] / −0.375 [−0.826, −0.030] \\
    AIPW with Super Learner & 0.786 & 0.969 & −0.147 [−0.315, 0.075] / −0.095 [−0.211, 0.052] \\
    Always AIPW & 1 & 1 & --- \\
    \bottomrule
  \end{tabular}
\end{table}

We implement the mixed-minimax criterion of \citet{cui2024selective} on the
$5\times5$ grid of AIPW (or TMLE) candidates. For the candidate with propensity
learner $k$ and outcome learner $l$, it adds the largest squared difference
between two estimates that share the propensity learner $k$ to the largest
squared difference between two estimates that share the outcome learner $l$,
and it selects the candidate with the smallest sum. It uses the existing estimates in a single split. With the original two-fold
criterion (swap training and validation, average each squared difference over
the two splits, then take the two maxima and add them), the target is the full-sample ATE and
the denominator is the two-fold default; ratios of summed squared errors are
$0.955$ / $1.043$ / $0.999$ for the AIPW grid and $0.858$ / $1.033$ / $1.017$
for the TMLE grid (synthetic / ACIC / IHDP). Super Learner uses the five base learners, 10-fold cross-validation
and a nonnegative least-squares meta-learner \citep{vanderlaan2007super}.

\paragraph{A fixed estimator chosen on development data.}
We fixed one of 70 candidates per suite by minimizing
normalized risk on the early evaluations (\Cref{tab:app-GT}). All three
were TMLE procedures. Their held-out normalized regrets were $0.551$,
$0.774$ and $1.452$ on synthetic data, ACIC and C-IHDP, respectively,
all above those of \method{} (\Cref{tab:main}). For both \method{} and
\methodc{}, only the C-IHDP gain was significant after Holm adjustment
across suites (20{,}000 paired resamples, clustering synthetic designs by
generating process).

\paragraph{Selection on the same AIPW grid.}
We recompute the update using only the $5\times5$ AIPW grid and use the
best of those 25 candidates to define regret. The comparator is the
single-split mixed-minimax rule of \citet{cui2024selective}.
The first five rows give normalized regret and the last two give paired differences with 95\% intervals.
\begin{center}\small
\setlength{\tabcolsep}{4pt}
\begin{tabular}{@{}lccc@{}}
\toprule
Rule & Synthetic & ACIC & C-IHDP \\
\midrule
\method{} & $0.265$ & $0.382$ & $0.165$ \\
\methodc{} & $0.369$ & $0.420$ & $0.356$ \\
Mixed minimax & $0.656$ & $1.572$ & $0.712$ \\
Always AIPW & $0.600$ & $0.546$ & $0.418$ \\
Initial $\hat b_j^2+\bar V_{jj}$ & $0.181$ & $1.014$ & $0.087$ \\
\midrule
\method{} $-$ mixed minimax & $-0.391\;[-0.450,-0.308]$ & $-1.190\;[-1.713,-0.820]$ & $-0.547\;[-0.819,-0.277]$ \\
\methodc{} $-$ mixed minimax & $-0.287\;[-0.376,-0.169]$ & $-1.152\;[-1.688,-0.782]$ & $-0.356\;[-0.626,-0.150]$ \\
\bottomrule
\end{tabular}
\end{center}
Both variants improve on mixed minimax on all three suites after adjustment.
The initial score alone has lower regret than \method{} on the synthetic
and C-IHDP suites but higher regret on ACIC. Thus the comparison with
mixed minimax does not by itself isolate the benefit of the update.

Within the 25 AIPW candidates, mean Spearman correlations with conditional
risk are $0.814$, $0.904$, $0.901$ for the 25-candidate update and
$0.509$, $0.656$, $0.673$ for mixed minimax (synthetic, ACIC, C-IHDP).
Updating on all 70 candidates before restricting the scores to the grid
gives $0.838$, $0.908$, $0.933$. We average ranks for ties and compute correlations within
each experiment before averaging over experiments.

Clustering the synthetic bootstrap by data-generating process (10{,}000
resamples) leaves every verdict of \Cref{tab:main} unchanged. The borderline
comparison \method{} $-$ targeted generator ($-0.127$) has interval
$[-0.261,-0.003]$ unclustered with 2{,}000 resamples, $[-0.259,0.004]$ with
10{,}000, and $[-0.209,-0.027]$ clustered. Its verdict depends on the interval construction. On C-IHDP, \methodc{} $-$ \method{} is $-0.043$
$[-0.292,0.170]$. Among the other C-IHDP results, the Cui--Tchetgen Tchetgen grids reach $1.148$ and $1.016$. In single-draw squared error relative to AIPW, AIPW and
TMLE with Super Learner reach $1.013$ and $1.251$, reporting CausalPFN's ATE
$1.130$, always BART $24.7$, always causal forest $46.7$, \methodc{} $0.856$ and \method{} $0.911$. The \method{} score has Spearman correlation $0.877$ with $R_j$, against $0.665$ and
$0.660$ for the two CausalPFN generators.

\FloatBarrier
\subsection{External Simulations}
\label{app:external}
\pdfbookmark[1]{F.2  External simulations}{guide-external}

\begin{table}[!htbp]
  \caption{Differences in setting-normalized conditional regret on the external simulations (\methodc{} $-$ comparator). The 95\% intervals use a setting-stratified bootstrap with 2{,}000 resamples (20{,}000 for Rothenhäusler).}
  \label{tab:app-T9}
  \centering
  \small
  \setlength{\tabcolsep}{5pt}
  \begin{tabular}{@{}lcccc@{}}
    \toprule
    Data & vs.\ always AIPW & vs.\ CausalPFN gen. & vs.\ gen.-targeted & vs.\ Rothenhäusler \\
    \midrule
    Hahn et al. (200) & \begin{tabular}[c]{@{}c@{}}\textbf{better}: $-0.834$\\{\scriptsize $[-0.865,-0.783]$}\end{tabular} & \begin{tabular}[c]{@{}c@{}}\textbf{better}: $-0.345$\\{\scriptsize $[-0.456,-0.281]$}\end{tabular} & \begin{tabular}[c]{@{}c@{}}\textbf{better}: $-0.405$\\{\scriptsize $[-0.561,-0.328]$}\end{tabular} & \begin{tabular}[c]{@{}c@{}}\textbf{better}: $-0.740$\\{\scriptsize $[-0.816,-0.628]$}\end{tabular} \\
    Kang--Schafer (100) & \begin{tabular}[c]{@{}c@{}}\textbf{better}: $-0.961$\\{\scriptsize $[-0.974,-0.942]$}\end{tabular} & \begin{tabular}[c]{@{}c@{}}worse: $+0.020$\\{\scriptsize $[0.008,0.035]$}\end{tabular} & \begin{tabular}[c]{@{}c@{}}\textbf{better}: $-0.074$\\{\scriptsize $[-0.143,-0.021]$}\end{tabular} & \begin{tabular}[c]{@{}c@{}}\textbf{better}: $-0.953$\\{\scriptsize $[-1.009,-0.888]$}\end{tabular} \\
    \bottomrule
  \end{tabular}
\end{table}
\begin{table}[!htbp]
  \caption{Single-draw squared errors on the external simulations, relative to always using AIPW. For Hahn et al.\ we report the ratio of sums and the setting-normalized value, in that order. Kang--Schafer has one setting.}
  \label{tab:app-T10}
  \centering
  \small
  \setlength{\tabcolsep}{8pt}
  \begin{tabular}{@{}lcc@{}}
    \toprule
    Method & Hahn et al. & Kang--Schafer \\
    \midrule
    \methodc{} & \textbf{0.076 / 0.150} & \textbf{0.039} \\
    \method{} & \textbf{0.045 / 0.099} & \textbf{0.038} \\
    CausalPFN generator & 0.296 / 0.485 & \textbf{0.019} \\
    CausalPFN gen.-targeted & 0.399 / 0.549 & 0.112 \\
    Benchmark selection (CausalPFN) & 0.067 / 0.171 & 0.048 \\
    Random-forest generator & 0.379 / 0.566 & 1.091 \\
    Bootstrap selection & 0.399 / 0.567 & \textbf{0.019} \\
    EMCS-placebo & 0.152 / 0.275 & 0.022 \\
    EMCS-structured & 0.631 / 0.648 & 2.171 \\
    Berti & 0.258 / 0.743 & 3.514 \\
    WGAN simulation & n/a & 1.532 \\
    Cui--Tchetgen Tchetgen, AIPW grid & 0.205 / 0.395 & 0.694 \\
    Cui--Tchetgen Tchetgen, TMLE grid & 0.138 / 0.293 & 0.616 \\
    AIPW with Super Learner & 0.262 / 0.361 & 0.498 \\
    TMLE with Super Learner & 0.155 / 0.282 & 0.518 \\
    Random selection & 7.029 / 9.747 & 54.12 \\
    Always AIPW & 1 & 1 \\
    \emph{Always BART} & 0.049 / 0.119 & 0.154 \\
    \emph{Always causal forest} & 0.175 / 0.326 & 0.761 \\
    \emph{Reporting CausalPFN's ATE} & 0.064 / 0.170 & 0.049 \\
    \bottomrule
  \end{tabular}
\end{table}
\begin{table}[!htbp]
  \caption{Conditional regret on the two external sources with known means: setting-normalized / summed / per-experiment, relative to the default's risk.}
  \label{tab:app-T11}
  \centering
  \small
  \setlength{\tabcolsep}{5pt}
  \begin{tabular}{@{}lcc@{}}
    \toprule
    Method & Hahn et al. & Kang--Schafer \\
    \midrule
    \methodc{} & \textbf{0.144 / 0.079 / 0.383} & \textbf{0.033 / 0.033 / 0.404} \\
    \method{} & \textbf{0.081 / 0.037 / 0.203} & \textbf{0.032 / 0.032 / 0.380} \\
    CausalPFN generator & 0.489 / 0.332 / 1.608 & \textbf{0.013 / 0.013} / 0.360 \\
    CausalPFN gen.-targeted & 0.549 / 0.441 / 1.999 & 0.107 / 0.107 / 1.127 \\
    Benchmark selection (CausalPFN) & 0.386 / 0.269 / 1.420 & 0.042 / 0.042 / 0.566 \\
    Random-forest generator & 0.577 / 0.428 / 1.759 & 1.093 / 1.093 / 24.59 \\
    Bootstrap selection & 0.605 / 0.465 / 2.253 & \textbf{0.013 / 0.013 / 0.186} \\
    EMCS-placebo & 0.268 / 0.158 / 0.745 & 0.016 / 0.016 / 0.206 \\
    EMCS-structured & 0.678 / 0.723 / 2.525 & 2.171 / 2.171 / 50.62 \\
    Berti & 0.768 / 0.284 / 1.846 & 3.522 / 3.522 / 183.0 \\
    WGAN simulation & n/a & 1.533 / 1.533 / 13.85 \\
    Cui--Tchetgen Tchetgen, AIPW grid & 0.361 / 0.210 / 1.320 & 0.685 / 0.685 / 11.76 \\
    Cui--Tchetgen Tchetgen, TMLE grid & 0.272 / 0.152 / 0.679 & 0.614 / 0.614 / 15.06 \\
    Always AIPW & 0.979 / 0.984 / 0.928 & 0.994 / 0.994 / 0.953 \\
    \bottomrule
  \end{tabular}
\end{table}
\begin{table}[!htbp]
  \caption{Error of three location estimates on external data: summed squared error over summed default risk.}
  \label{tab:app-T12}
  \centering
  \small
  \setlength{\tabcolsep}{5pt}
  \begin{tabular}{@{}lccc@{}}
    \toprule
    Data & $\theta_{\mathrm{post}}$ & CausalPFN's ATE & Always AIPW \\
    \midrule
    Hahn et al. (all 4 settings) & \textbf{0.041} & 0.073 & 1.138 \\
    Hahn et al., settings 1--4 & \textbf{0.123 / 0.171 / 0.031 / 0.028} & 0.299 / 0.307 / 0.047 / 0.049 & 1.042 / 0.992 / 1.131 / 1.167 \\
    Kang--Schafer & \textbf{0.037} & 0.049 & 1.005 \\
    \bottomrule
  \end{tabular}
\end{table}

\paragraph{Hahn et al.} All four verdicts are ``better'', with the largest
margins of any data source: normalized regret $0.081$ for \method{} and $0.144$ for
\methodc{} against at least $0.268$ for every other selector. The \method{}
score has Spearman correlation $0.933$ with $R_j$.

\paragraph{Kang--Schafer.} \methodc{} is better than always using AIPW
and the targeted generator but worse than the CausalPFN generator, by a small
absolute margin ($3.3\%$ against $1.3\%$ of the default's risk). Three methods that refit candidates on simulated data (the CausalPFN generator, bootstrap selection
and EMCS-placebo) do well here ($0.013$--$0.016$), while the random-forest
generator, EMCS-structured and WGAN do not ($1.09$--$2.17$). The gap
does not come from locating $\theta$: $\thetapost$ is more accurate than
CausalPFN's ATE on Kang--Schafer and on each Hahn et al.\ setting
(\Cref{tab:app-T12}). It comes from choosing among direct regressions. Both
methods mostly select the single-model direct regression (\methodc{} $84\%$, the generator $100\%$). The generator almost always uses the random forest ($92\%$),
whereas \methodc{} spreads over random forest ($41\%$), MLP ($29\%$) and XGBoost
($27\%$). In the 60 experiments where they differ, \methodc{}'s summed regret is
$32.6$ against $9.7$, concentrated in 10 experiments ($80\%$), 7 of them \methodc{}
choosing the MLP model. Direct regressions have $w_j=0$, so their biases share
the random part $-\theta$, their $\tilde b_j$ differ only by $\hat\theta_j$, and
their $P_{jj}$ coincide. Among them, \method{} ranks by $|\hat\theta_j-\thetapost|$
(over 100 experiments the common location differs from $\thetapost$ by at most
$3.3\times10^{-7}$, and all 93 such selections are the candidate nearest to
$\thetapost$). The generator targets the setting-average error and learns from
many simulated data sets that the random forest is usually best. The
risk-optimal direct regression varies across data sets (random forest $40\%$,
MLP $33\%$, XGBoost $18\%$), so a per-data-set choice is required, and it fails
when the residual error of $\thetapost$ ($3.7\%$ of the default's risk) is as large
as the gaps between direct regressions. With the true $\theta$, the summed regret
of the 93 selections would fall from $35.6$ to $5.0$, below the generator's
$11.6$ (default risk sum $1{,}054$). For this special case of a shared reference, see
\Cref{prop:benchmark-full}(b) and \Cref{lem:eval}.

\paragraph{Ranking correlations.} The \method{} score's Spearman correlations with
single-draw absolute error are $0.883$ and $0.964$ on Hahn et al.\ and
Kang--Schafer, respectively, above every simulation method (at most $0.483$ and
$0.559$). Benchmark selection reaches $0.821$ and $0.988$. Against the
setting-average error, \method{} is highest on Hahn et al.\ ($0.658$) and level
with the CausalPFN generators on Kang--Schafer ($0.755$ against $0.757$ and $0.755$).

\FloatBarrier
\subsection{Where Selection Errs: Bias and Variance}
\label{app:biasvar}
\pdfbookmark[1]{F.3  Bias and variance}{guide-biasvar}

For every held-out experiment, the conditional risk of each candidate splits as
$R_j=b_j^2+V_{jj}$ (\Cref{prop:decomp}). For the 44 exactly affine candidates
both terms follow from the formula; for the 25 TMLE candidates and residual
balancing they are obtained by redrawing the evaluation noise 2{,}000 times with
the original seeds and taking the mean and variance of the estimates. The
regret of a rule then splits into a bias part
$b_{\hat j}^2-b_{j^\ast}^2$ and a variance part $V_{\hat j\hat j}-V_{j^\ast j^\ast}$,
each summed over the experiments of a setting, divided by the summed risk of the
default and averaged over settings, as for the normalized regret. Intervals are
from the setting-stratified bootstrap of \Cref{sec:exp-setup}.

\begin{table}[!htbp]
\centering\small
\setlength{\tabcolsep}{2pt}
\caption{Normalized regret and its squared-bias and variance components. \Cref{fig:bias}a plots the bias component relative to \method{}.}\label{tab:app-biasvar-split}
\begin{tabular}{@{}lccccccccc@{}}
\toprule
 & \multicolumn{3}{c}{Synthetic} & \multicolumn{3}{c}{ACIC} & \multicolumn{3}{c}{C-IHDP} \\
Rule & Regret & Bias part & \shortstack{Variance\\part} & Regret & Bias part & \shortstack{Variance\\part} & Regret & Bias part & \shortstack{Variance\\part} \\
\midrule
ARES-C & 0.556 & 0.379 & 0.177 & 0.677 & 0.574 & 0.103 & 0.625 & 0.277 & 0.349 \\
ARES & 0.450 & 0.443 & 0.007 & 0.618 & 0.624 & -0.006 & 0.668 & 0.678 & -0.010 \\
CausalPFN generator & 0.507 & 0.349 & 0.158 & 0.826 & 0.756 & 0.070 & 0.887 & 0.511 & 0.376 \\
CausalPFN gen.-targeted & 0.578 & 0.413 & 0.165 & 0.822 & 0.755 & 0.067 & 0.885 & 0.524 & 0.361 \\
Random-forest generator & 0.727 & 0.564 & 0.163 & 0.993 & 0.928$^\dagger$ & 0.065 & 0.985 & 0.579 & 0.406 \\
EMCS-structured & 0.682 & 0.530 & 0.151 & 10.311 & 10.270$^\dagger$ & 0.041 & 39.754 & 39.417$^\dagger$ & 0.337 \\
WGAN simulation & 0.685 & 0.531 & 0.154 & 8.353 & 8.311$^\dagger$ & 0.042 & 6.060 & 5.764$^\dagger$ & 0.296 \\
Berti & 0.885 & 0.856$^\dagger$ & 0.029 & 1.672 & 1.698$^\dagger$ & -0.025 & 44.994 & 45.076$^\dagger$ & -0.082 \\
EMCS-placebo & 2.866 & 2.865$^\dagger$ & 0.002 & 3.024 & 3.052$^\dagger$ & -0.028 & 99.067 & 99.149$^\dagger$ & -0.082 \\
Bootstrap selection & 3.194 & 3.204$^\dagger$ & -0.010 & 13.867 & 13.866$^\dagger$ & 0.001 & 65.576 & 65.447$^\dagger$ & 0.129 \\
Benchmark selection & 1.394 & 0.713$^\dagger$ & 0.681 & 4.928 & 3.914$^\dagger$ & 1.014 & 3.676 & 1.816$^\dagger$ & 1.860 \\
Rothenhäusler & 0.697 & 0.699$^\dagger$ & -0.001 & 0.887 & 0.907$^\dagger$ & -0.020 & 1.675 & 1.748$^\dagger$ & -0.074 \\
Always AIPW & 0.939 & 0.408 & 0.532 & 0.911 & 0.782 & 0.129 & 0.854 & 0.384 & 0.471 \\
\bottomrule
\end{tabular}
\par\smallskip
\parbox{\linewidth}{\small All three quantities use the default risk for normalization.
For the reference score, the bias components are 0.717$^\dagger$, 2.629$^\dagger$, and 1.860$^\dagger$ on synthetic data, ACIC and C-IHDP, respectively.
A dagger marks a lower bias component for \method{} (95\% interval for the paired difference below zero).}
\end{table}

\begin{table}[!htbp]
\centering\small
\setlength{\tabcolsep}{2pt}
\caption{Paired differences in the bias part}\label{tab:app-biasvar-paired}
\begin{tabular}{@{}lcccccc@{}}
\toprule
 & \multicolumn{2}{c}{Synthetic} & \multicolumn{2}{c}{ACIC} & \multicolumn{2}{c}{C-IHDP} \\
Rule & ARES & ARES-C & ARES & ARES-C & ARES & ARES-C \\
\midrule
CausalPFN generator & \shortstack{$0.094$\\$[-0.001,$\\$0.247]$} & \shortstack{$0.030$\\$[-0.046,$\\$0.127]$} & \shortstack{$-0.132$\\$[-0.280,$\\$0.048]$} & \shortstack{$-0.183$\\$[-0.324,$\\$-0.029]$} & \shortstack{$0.167$\\$[-0.131,$\\$0.534]$} & \shortstack{$-0.234$\\$[-0.376,$\\$-0.062]$} \\
CausalPFN gen.-targeted & \shortstack{$0.030$\\$[-0.062,$\\$0.165]$} & \shortstack{$-0.034$\\$[-0.112,$\\$0.055]$} & \shortstack{$-0.131$\\$[-0.281,$\\$0.034]$} & \shortstack{$-0.182$\\$[-0.327,$\\$-0.044]$} & \shortstack{$0.155$\\$[-0.145,$\\$0.523]$} & \shortstack{$-0.247$\\$[-0.401,$\\$-0.063]$} \\
Random-forest generator & \shortstack{$-0.121$\\$[-0.230,$\\$0.006]$} & \shortstack{$-0.185$\\$[-0.300,$\\$-0.066]$} & \shortstack{$-0.304$\\$[-0.466,$\\$-0.124]$} & \shortstack{$-0.355$\\$[-0.517,$\\$-0.186]$} & \shortstack{$0.100$\\$[-0.249,$\\$0.478]$} & \shortstack{$-0.302$\\$[-0.540,$\\$-0.069]$} \\
EMCS-structured & \shortstack{$-0.087$\\$[-0.232,$\\$0.141]$} & \shortstack{$-0.151$\\$[-0.275,$\\$0.044]$} & \shortstack{$-9.646$\\$[-13.767,$\\$-7.272]$} & \shortstack{$-9.697$\\$[-13.845,$\\$-7.317]$} & \shortstack{$-38.738$\\$[-95.885,$\\$-0.490]$} & \shortstack{$-39.140$\\$[-96.195,$\\$-0.916]$} \\
WGAN simulation & \shortstack{$-0.088$\\$[-0.250,$\\$0.180]$} & \shortstack{$-0.152$\\$[-0.302,$\\$0.085]$} & \shortstack{$-7.687$\\$[-10.544,$\\$-5.931]$} & \shortstack{$-7.737$\\$[-10.640,$\\$-6.001]$} & \shortstack{$-5.085$\\$[-10.498,$\\$-1.706]$} & \shortstack{$-5.487$\\$[-10.823,$\\$-2.114]$} \\
Berti & \shortstack{$-0.413$\\$[-0.562,$\\$-0.215]$} & \shortstack{$-0.477$\\$[-0.627,$\\$-0.287]$} & \shortstack{$-1.074$\\$[-1.832,$\\$-0.659]$} & \shortstack{$-1.124$\\$[-1.876,$\\$-0.709]$} & \shortstack{$-44.397$\\$[-85.660,$\\$-10.197]$} & \shortstack{$-44.799$\\$[-85.998,$\\$-10.597]$} \\
EMCS-placebo & \shortstack{$-2.422$\\$[-3.276,$\\$-1.571]$} & \shortstack{$-2.485$\\$[-3.326,$\\$-1.663]$} & \shortstack{$-2.428$\\$[-3.812,$\\$-1.761]$} & \shortstack{$-2.479$\\$[-3.893,$\\$-1.830]$} & \shortstack{$-98.470$\\$[-179.885,$\\$-28.912]$} & \shortstack{$-98.872$\\$[-180.176,$\\$-29.365]$} \\
Bootstrap selection & \shortstack{$-2.761$\\$[-3.614,$\\$-1.853]$} & \shortstack{$-2.824$\\$[-3.674,$\\$-1.928]$} & \shortstack{$-13.242$\\$[-22.079,$\\$-7.245]$} & \shortstack{$-13.293$\\$[-22.128,$\\$-7.329]$} & \shortstack{$-64.769$\\$[-123.950,$\\$-8.253]$} & \shortstack{$-65.170$\\$[-124.335,$\\$-8.781]$} \\
benchmark selection & \shortstack{$-0.270$\\$[-0.400,$\\$-0.126]$} & \shortstack{$-0.334$\\$[-0.465,$\\$-0.207]$} & \shortstack{$-3.290$\\$[-5.658,$\\$-1.891]$} & \shortstack{$-3.340$\\$[-5.699,$\\$-1.920]$} & \shortstack{$-1.138$\\$[-2.862,$\\$-0.244]$} & \shortstack{$-1.539$\\$[-3.361,$\\$-0.610]$} \\
Rothenhäusler & \shortstack{$-0.256$\\$[-0.404,$\\$-0.017]$} & \shortstack{$-0.320$\\$[-0.441,$\\$-0.138]$} & \shortstack{$-0.283$\\$[-0.433,$\\$-0.090]$} & \shortstack{$-0.333$\\$[-0.466,$\\$-0.174]$} & \shortstack{$-1.070$\\$[-2.010,$\\$-0.140]$} & \shortstack{$-1.471$\\$[-2.319,$\\$-0.620]$} \\
Always AIPW & \shortstack{$0.035$\\$[-0.108,$\\$0.285]$} & \shortstack{$-0.028$\\$[-0.135,$\\$0.169]$} & \shortstack{$-0.157$\\$[-0.295,$\\$0.031]$} & \shortstack{$-0.208$\\$[-0.320,$\\$-0.055]$} & \shortstack{$0.295$\\$[-0.024,$\\$0.682]$} & \shortstack{$-0.107$\\$[-0.257,$\\$0.053]$} \\
\midrule
Gain over AIPW & Bias share & Var. share & Bias share & Var. share & Bias share & Var. share \\
ARES gain & -0.072 & 1.072 & 0.539 & 0.461 & -1.586 & 2.586 \\
ARES-C gain & 0.074 & 0.926 & 0.890 & 0.110 & 0.467 & 0.533 \\
\bottomrule
\end{tabular}
\par\smallskip
\parbox{\linewidth}{\small Entries are paired differences with 95\% intervals. The last two rows give the bias and variance shares of each method's gain over Always AIPW.}
\end{table}

\begin{table}[!htbp]
\centering\small
\setlength{\tabcolsep}{2pt}
\caption{Share of candidate disagreement due to bias}\label{tab:app-biasvar-share}
\begin{tabular}{@{}lcc@{}}
\toprule
Suite & Median [Q1, Q3] & Top quarter of disagreement \\
\midrule
Synthetic & 0.828 [0.697, 0.921] & 0.943 \\
ACIC & 0.987 [0.972, 0.993] & 0.996 \\
C-IHDP & 0.972 [0.941, 0.990] & 0.996 \\
\bottomrule
\end{tabular}
\par\smallskip
\parbox{\linewidth}{\small Within each experiment, disagreement is the expected variance across candidate estimates over outcome noise, $D=\operatorname{Var}_j(b_j)+J_c^{-1}\sum_j V_{jj}-J_c^{-2}\sum_{j,k}V_{jk}$ for $J_c$ candidates, and the bias share is $\operatorname{Var}_j(b_j)/D$. The last column gives the median for experiments in the top quarter of the candidates' disagreement $D$ within each suite.}
\end{table}

\begin{table}[!htbp]
\centering\small
\setlength{\tabcolsep}{2pt}
\caption{Accuracy of the initial bias estimates}\label{tab:app-biasvar-accuracy}
\begin{tabular}{@{}lccccc@{}}
\toprule
Suite & Outcome model & Experiments & Proportion [95\% CI] & Log ratio, all & Log ratio, low 80\% \\
\midrule
Synthetic & BART & 200 & 0.570 [0.510, 0.630] & -0.134 & -0.254 \\
Synthetic & CatBoost & 200 & 0.650 [0.590, 0.705] & -0.302 & -0.364 \\
Synthetic & CausalPFN & 200 & 0.680 [0.630, 0.735] & -0.409 & -0.496 \\
Synthetic & Do-PFN & 200 & 0.815 [0.770, 0.855] & -0.827 & -0.974 \\
Synthetic & Ridge & 200 & 0.630 [0.580, 0.680] & -0.123 & -0.295 \\
Synthetic & Super Learner & 200 & 0.675 [0.595, 0.745] & -0.560 & -0.639 \\
Synthetic & TabPFN (S) & 200 & 0.660 [0.580, 0.740] & -0.298 & -0.394 \\
Synthetic & TabPFN (T) & 200 & 0.680 [0.625, 0.730] & -0.332 & -0.416 \\
Synthetic & XGBoost & 200 & 0.630 [0.565, 0.695] & -0.297 & -0.452 \\
ACIC & BART & 560 & 0.627 [0.586, 0.666] & -0.184 & -0.201 \\
ACIC & CatBoost & 560 & 0.616 [0.575, 0.657] & -0.166 & -0.215 \\
ACIC & CausalPFN & 560 & 0.625 [0.584, 0.664] & -0.233 & -0.280 \\
ACIC & Do-PFN & 560 & 0.986 [0.975, 0.995] & -1.537 & -1.683 \\
ACIC & Ridge & 560 & 0.571 [0.530, 0.613] & -0.030 & -0.090 \\
ACIC & Super Learner & 560 & 0.630 [0.589, 0.668] & -0.165 & -0.187 \\
ACIC & TabPFN (S) & 560 & 0.632 [0.593, 0.671] & -0.328 & -0.356 \\
ACIC & TabPFN (T) & 560 & 0.614 [0.575, 0.654] & -0.184 & -0.199 \\
ACIC & XGBoost & 560 & 0.589 [0.548, 0.629] & -0.124 & -0.161 \\
C-IHDP & BART & 98 & 0.724 [0.633, 0.806] & -0.742 & -0.854 \\
C-IHDP & CatBoost & 100 & 0.670 [0.580, 0.760] & -0.487 & -0.558 \\
C-IHDP & CausalPFN & 100 & 0.780 [0.690, 0.860] & -0.841 & -0.968 \\
C-IHDP & Do-PFN & 100 & 0.950 [0.900, 0.990] & -1.519 & -1.680 \\
C-IHDP & Ridge & 100 & 0.780 [0.700, 0.860] & -0.652 & -0.767 \\
C-IHDP & Super Learner & 100 & 0.830 [0.750, 0.900] & -0.854 & -0.944 \\
C-IHDP & TabPFN (S) & 100 & 0.750 [0.660, 0.830] & -0.874 & -1.071 \\
C-IHDP & TabPFN (T) & 100 & 0.750 [0.660, 0.830] & -0.726 & -0.884 \\
C-IHDP & XGBoost & 100 & 0.670 [0.570, 0.770] & -0.653 & -0.723 \\
\bottomrule
\end{tabular}
\par\smallskip
\parbox{\linewidth}{\small The proportion counts experiments in which the median absolute bias-estimate error is smaller than the outcome model's absolute ATE error. Log ratios are medians across experiments, using all candidates or the lowest-risk 80\% within each experiment.}
\end{table}

\begin{table}[!htbp]
\centering\small
\caption{Pairwise ranking accuracy among all 44 affine candidates and among
the ten or five with the lowest conditional risk in each design.}
\label{tab:near-optimum}
\begin{tabular}{@{}lrccccc@{}}\toprule
Suite & Candidates & Bias share & \method{} & Prior only & Shared $S_\pi$ & $\bar V_{jj}$ only \\
\midrule
Synthetic & $44$ & $0.824$ & $0.842$ & $0.774$ & $0.814$ & $0.678$ \\
 & $10$ & $0.501$ & $0.649$ & $0.451$ & $0.660$ & $0.745$ \\
 & $5$ & $0.565$ & $0.594$ & $0.453$ & $0.613$ & $0.677$ \\
\addlinespace[2pt]
ACIC & $44$ & $0.988$ & $0.915$ & $0.841$ & $0.908$ & $0.603$ \\
 & $10$ & $0.773$ & $0.624$ & $0.485$ & $0.636$ & $0.617$ \\
 & $5$ & $0.590$ & $0.590$ & $0.421$ & $0.618$ & $0.680$ \\
\addlinespace[2pt]
C-IHDP & $44$ & $0.973$ & $0.902$ & $0.820$ & $0.852$ & $0.650$ \\
 & $10$ & $0.441$ & $0.705$ & $0.510$ & $0.672$ & $0.741$ \\
 & $5$ & $0.481$ & $0.646$ & $0.493$ & $0.663$ & $0.682$ \\
\bottomrule\end{tabular}
\par\smallskip
\parbox{\linewidth}{\small Scores are computed using all 44 candidates.
True risk determines only the subset for evaluation. We report the median
bias share (\Cref{tab:app-biasvar-share}) and the mean within-design fraction
of correctly ordered pairs. Risk ties are excluded and score ties receive
half credit. The prior score is $\hat b_j^2+U_{jj}+\bar V_{jj}$.
The shared rule $S_\pi$ retains the penalties of \method{} (\Cref{tab:add-shared}).
In all three suites, \method{} orders more pairs correctly than estimated
variance alone across all 44 candidates, but fewer among the best five.}
\end{table}
\FloatBarrier

\subsection{Reference ATEs and Controlled Errors}
\label{app:controlled}
\pdfbookmark[1]{F.4  Reference ATEs and controlled errors}{guide-controlled}

\paragraph{Reference accuracy.} With the true $\theta$ as reference,
noise-corrected selection (Oracle-ref) has normalized regret $0.015$ on
synthetic data and $0.034$ on ACIC (\Cref{tab:app-T6}).
\Cref{tab:app-T4} varies the error in this reference and reports the ratio of
summed regret to summed default risk, which differs from the main metric.
On ACIC the error of $\thetapost$ (\Cref{tab:app-T5}) corresponds to
$\kappa\approx0.6$, for which the curve gives about $0.33$.
The corresponding ratio for \method{} is $0.30$.

\begin{table}[!htbp]
  \caption{Regret under an artificial benchmark error: the benchmark is $\theta+\kappa\sqrt{R_0}\,\xi$, $\xi\sim N(0,1)$, with 20 draws per experiment; summed regret over summed $R_0$; ties broken by distance to the drawn benchmark.}
  \label{tab:app-T4}
  \centering
  \small
  \setlength{\tabcolsep}{5pt}
  \begin{tabular}{@{}lccccc@{}}
    \toprule
    $\kappa$ & 0.1 & 0.2 & 0.5 & 1 & 2 \\
    \midrule
    Synthetic & 0.029 & 0.053 & 0.243 & 0.766 & 2.281 \\
    ACIC & 0.023 & 0.051 & 0.247 & 0.669 & 2.296 \\
    \bottomrule
  \end{tabular}
\end{table}

\begin{table}[!htbp]
  \caption{Location errors on the held-out suites: summed squared error over summed $R_0$ (lower is better); the corresponding $\kappa$ in parentheses.}
  \label{tab:app-T5}
  \centering
  \small
  \setlength{\tabcolsep}{5pt}
  \begin{tabular}{@{}lcc@{}}
    \toprule
    Location estimate & Synthetic & ACIC \\
    \midrule
    $\thetapost$ (\method{}) & \textbf{0.520} (0.72) & \textbf{0.362} (0.60) \\
    Always BART & 0.619 (0.79) & 0.441 (0.66) \\
    CausalPFN corrected with AIPW weights ($\hat\theta_0-\hat b_0$) & 0.724 (0.85) & 0.658 (0.81) \\
    Reporting CausalPFN's ATE & 0.682 (0.83) & 0.817 (0.90) \\
    One-step CausalPFN & 1.196 (1.09) & 0.835 (0.91) \\
    Always causal forest & 0.801 (0.90) & 1.672 (1.29) \\
    Always AIPW & 0.925 (0.96) & 0.976 (0.99) \\
    \bottomrule
  \end{tabular}
\end{table}

\paragraph{Construction of \Cref{fig:gap}.} Panel (a) uses the artificial-benchmark
design of \Cref{tab:app-T4}, with the same selection and tie rules, on a finer
grid of $\kappa$. It divides summed regret by that of always using AIPW in the
same aggregation (\Cref{tab:app-T2}) and shows the geometric mean of the
synthetic and ACIC suites, with their range as a band. Panel (b) counts, in each
held-out suite, the eight methods that rank candidates on simulated data whose
normalized regret in \Cref{tab:main} is above or below that of always using AIPW.

\FloatBarrier
\paragraph{Controlled outcome-model errors.} We set $\bar m=m+\delta$ on
the training and evaluation samples, with error size $s$ in outcome standard
deviations. A shift error adds $s$ to treated predictions and subtracts $s$
from control predictions ($\delta_c=0$, $\delta_\tau=2s$).
A propensity-correlated error adds the same multiple of $e(X)-\bar e$ to
both arms ($\delta_\tau=0$). \Cref{tab:app-T16} also includes random errors
independent across units and arms. Here $\Var_{\mathrm{boot}}=0$ and
$N_j=\bar V_{jj}$.

\paragraph{Bias evaluation.} At $s=0.2$ the shift cancels for the difference
in means, the five Hájek estimators, nearest-neighbour matching and kernel
matching. Across 1,060 experiments (synthetic, ACIC, Hahn and Kang--Schafer),
the largest absolute evaluation error is $1.2\times10^{-14}$, as predicted
by \Cref{thm:components}(d). The propensity-correlated error leaves the ATE
unchanged. In all 560 ACIC experiments at $s=0.2$, the selected candidate's
evaluation error equals $\sum_i w_{\hat j i}\delta_c(X_i)$ up to
$1.3\times10^{-15}$, using linearized weights for TMLE and residual
balancing (\Cref{thm:components}(e)).

\begin{figure}[!htbp]
  \centering
  \includegraphics[width=\linewidth]{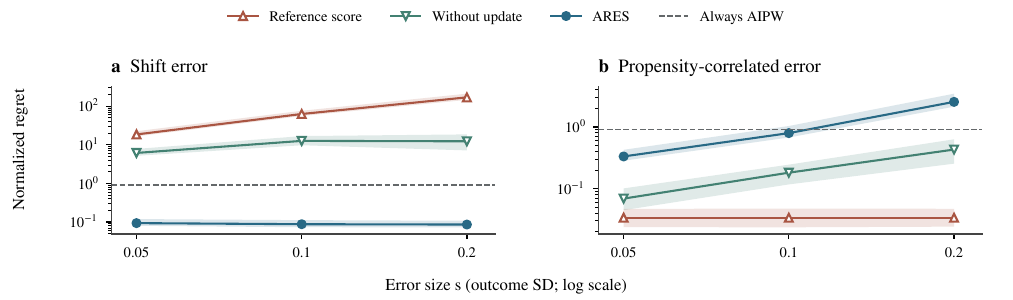}
  \caption{ACIC 2016 (560 experiments). Normalized regret under (a) a shift
  error that biases the ATE and (b) a propensity-correlated error that leaves
  the ATE unchanged. Bands show 95\% bootstrap intervals.}
  \label{fig:reversal}
  \par\medskip
  \includegraphics[width=\linewidth]{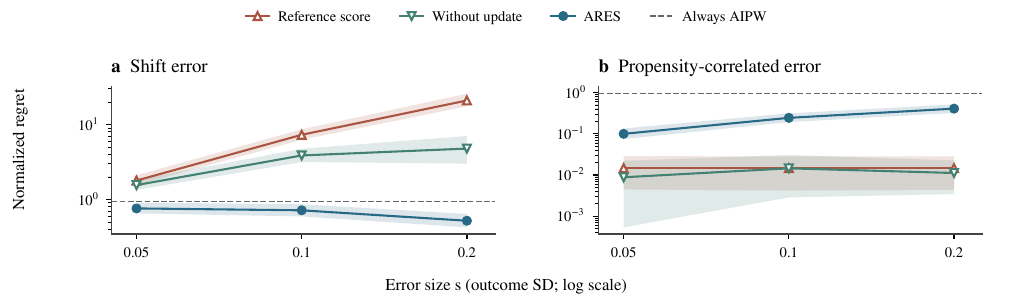}
  \caption{Synthetic suite (200 experiments). Panels, methods and intervals
  follow \Cref{fig:reversal}. The vertical scales vary across panels.}
  \label{fig:app-reversal-synth}
\end{figure}

\paragraph{Selection.} The ordering of \method{} and the reference score reverses on both suites
(\Cref{fig:reversal,fig:app-reversal-synth}). On ACIC at $s=0.2$, \method{} has lower normalized regret
under a shift ($0.086$ vs.\ $169.9$) and higher regret under a
propensity-correlated error ($2.543$ vs.\ $0.034$).

\begin{table}[!htbp]
  \caption{Controlled outcome model errors: normalized regret at $s=0.05$ / $0.1$ / $0.2$ outcome standard deviations. Benchmark: benchmark score with the perturbed outcome model's ATE as benchmark; $U=0$: debiasing without the update.}
  \label{tab:app-T16}
  \centering
  \small
  \setlength{\tabcolsep}{5pt}
  \begin{tabular}{@{}llccc@{}}
    \toprule
    Data & Error type & Benchmark & \method{} & $U=0$ \\
    \midrule
    Synthetic & Random & 0.016 / 0.019 / 0.032 & 0.030 / 0.030 / 0.074 & 0.001 / 0.006 / 0.018 \\
    Synthetic & Shift & 1.79 / 7.30 / 20.97 & \textbf{0.76 / 0.72 / 0.52} & 1.56 / 3.87 / 4.78 \\
    Synthetic & Propensity-corr. & 0.015 / 0.015 / 0.015 & 0.100 / 0.244 / 0.408 & 0.009 / 0.015 / 0.011 \\
    ACIC & Random & 0.038 / 0.045 / 0.084 & 0.030 / 0.038 / 0.091 & 0.014 / 0.031 / 0.076 \\
    ACIC & Shift & 18.6 / 62.9 / 169.9 & \textbf{0.094 / 0.088 / 0.086} & 6.2 / 12.7 / 12.4 \\
    ACIC & Propensity-corr. & 0.034 / 0.034 / 0.034 & 0.332 / 0.793 / 2.543 & 0.069 / 0.181 / 0.429 \\
    \bottomrule
  \end{tabular}
\end{table}

\paragraph{Role of the posterior ATE.} Under propensity-correlated errors on ACIC at $s=0.2$, the selected candidate is
a direct regression in 397 of 560 experiments. Its evaluation error is then zero,
because the error leaves the outcome model's ATE exact (\Cref{thm:components}(e)).
Over all 560 selections the median absolute evaluation error of the selected
candidate is below $10^{-16}$, the largest is $1.51$, and each equals
$\sum_iw_{\hat ji}\delta_c(X_i)$ to floating-point precision (\Cref{sec:exp-mech}).
Meanwhile $c_\pi^\top\delta$ is $18$--$35$ times
$\pi^\top\nu$, moving $\thetapost$ from the truth (ACIC location error $0$, $1.8$,
$4.9$, $15.5$). The selected and the best candidate shift by almost the same
$\tilde b$ ($0.150$ and $0.150$ at $s=0.2$). Replacing $\thetapost$ by $\theta$
lowers ACIC regret from $0.33$, $0.79$, $2.54$ to $0.07$, $0.18$, $0.24$.
The controlled errors do not identify the error pattern of a fitted outcome
model. Prior-data fitted networks used as Bayesian ATE estimators can also
carry prior-induced confounding bias \citep{melnychuk2026}.

\paragraph{Mechanism check for \Cref{lem:eval-full}(c).} Fixing $X$ and varying
the outcome model's error and the propensity model's error on a grid, with repeated
draws of the treatment assignment, the Monte Carlo means match the theoretical
surface $\frac1n\sum_i(e_i-q_i)h_i$ ($|z|\le1.73$) and the ratios of standard
deviations lie in $0.988$--$1.013$: with a correct propensity model the mean
evaluation error is zero but single evaluations fluctuate at $\Op(n^{-1/2})$. With a misspecified one, by contrast, the systematic error soon dominates.

\FloatBarrier

\subsection{Candidate Weights and the Posterior Update}
\label{app:components}
\pdfbookmark[1]{F.5  Candidate weights and the posterior update}{guide-components}

\paragraph{Own and shared weights.} To test candidate-specific weights without
synthetic perturbations, we replace the weights of each candidate with a single
shared correction estimated from the same training sample. Candidate-specific
weights achieve lower regret on both the synthetic suite ($-0.233$,
$[-0.392,-0.101]$) and ACIC ($-0.441$, $[-0.943,-0.042]$; \Cref{tab:app-T6}).
This comparison also changes where the residuals come from. With the same
evaluation residuals for both, on the 44 exactly affine candidates with
CausalPFN, we compare $\hat b_j^2+\bar V_{jj}$ with the noise-corrected score of
\Cref{app:proof-benchmark} against the shared reference
$\hat\theta_0-\hat b_0=\thetaE+w_0^\top(Y-\bar m_A)$, the ATE of the outcome
model corrected by the weighted evaluation residuals of the default. The
normalized regret of the candidate-specific score minus that of the shared one is $+0.114$ $[-0.035,0.328]$ on the
synthetic suite, $-0.048$ $[-0.531,0.357]$ on ACIC and $+0.399$ $[0.136,0.748]$
on C-IHDP (\Cref{tab:app-own-shared}; 10{,}000 paired resamples, synthetic clustered by
data-generating process), and the two select different candidates in 76\%--84\%
of designs. The initial scores alone therefore show no advantage of
candidate-specific weights over this shared correction. Adding the prior
uncertainty $U$ (the prior-only score of \Cref{tab:app-T15}) lowers regret
relative to $\hat b_j^2+\bar V_{jj}$ on ACIC ($-0.707$ $[-1.098,-0.385]$) and
C-IHDP ($-0.963$ $[-1.965,-0.015]$), with an interval just reaching zero on the
synthetic suite ($-0.100$ $[-0.208,0.0002]$), and the complete score of \method{}
is better than the shared correction on ACIC ($-1.204$ $[-1.790,-0.834]$), with
no detected difference on the synthetic suite ($-0.104$ $[-0.243,0.104]$) and
C-IHDP ($-0.719$ $[-1.736,0.166]$); it selects a different candidate in
61\%--78\% of designs. The held-out evidence for candidate-specific weights
therefore comes from the complete score, which combines them with the prior
uncertainty and the posterior update (\Cref{tab:app-T15,tab:x4}).

\begin{table}[!htbp]
  \caption{Components of \method{} on the held-out suites (normalized regret; lower is better). The last two columns are the paired differences with T0-b (negative favours the row). Debias, no uncertainty $-$ one-step benchmark: $-0.233$ $[-0.392,-0.101]$ (synthetic), $-0.441$ $[-0.943,-0.042]$ (ACIC). Both debiasing rows use the estimated variance $\bar V_{jj}$, the diagonal of $W\operatorname{diag}(\bar s)W^\top$; T0-b adds only $c_j^\top\Sigma_{\mathrm{boot}}c_j$. Truncated scores break ties by distance to their own benchmark; the oracle rule has positive regret because it ranks by a noise-corrected single-draw score.}
  \label{tab:app-T6}
  \centering
  \footnotesize
  \setlength{\tabcolsep}{3pt}
  \begin{tabular}{@{}l>{\raggedright}p{0.2\textwidth}cccc@{}}
    \toprule
    Rule & Score & Synthetic & ACIC & Row $-$ T0-b: synthetic & Row $-$ T0-b: ACIC \\
    \midrule
    Oracle-ref & noise-corrected distance to $\theta$ & 0.015 & 0.034 & --- & --- \\
    Benchmark selection (CausalPFN) & $(\hat\theta_j-\bar\theta_{E})^2$ & 1.394 & 4.928 & --- & --- \\
    Rothenhäusler (CausalPFN benchmark) & noise-corrected distance to CausalPFN's ATE & 0.700 & 2.612 & --- & --- \\
    Rothenhäusler (AIPW benchmark) & noise-corrected distance to AIPW & 0.697 & 0.887 & --- & --- \\
    Rothenhäusler (one-step benchmark) & noise-corrected distance to one-step CausalPFN (shared correction) & 0.933 & 2.234 & \begin{tabular}[c]{@{}c@{}}+0.370\\{\scriptsize [0.211, 0.561]}\end{tabular} & \begin{tabular}[c]{@{}c@{}}+0.882\\{\scriptsize [0.459, 1.416]}\end{tabular} \\
    Debias, no uncertainty & $\hat b_j^2+\bar V_{jj}$ & 0.700 & 1.793 & \begin{tabular}[c]{@{}c@{}}+0.137\\{\scriptsize [0.054, 0.230]}\end{tabular} & \begin{tabular}[c]{@{}c@{}}+0.441\\{\scriptsize [0.253, 0.696]}\end{tabular} \\
    Debias + sampling uncertainty (T0-b) & $\hat b_j^2+c_j^\top\Sigma_{\mathrm{boot}}c_j+\bar V_{jj}$ & 0.563 & 1.351 & --- & --- \\
    Debias + mismatch (T0-f) & T0-b $+\lambda(c_j^\top\hat d)^2$ & 0.566 & 0.948 & \begin{tabular}[c]{@{}c@{}}+0.002\\{\scriptsize [−0.109, 0.097]}\end{tabular} & \begin{tabular}[c]{@{}c@{}}−0.404\\{\scriptsize [−0.649, −0.196]}\end{tabular} \\
    \method{} & Sec.~\ref{sec:fusion} & \textbf{0.450} & \textbf{0.618} & \begin{tabular}[c]{@{}c@{}}−0.113\\{\scriptsize [−0.234, 0.001]}\end{tabular} & \begin{tabular}[c]{@{}c@{}}−0.733\\{\scriptsize [−1.090, −0.495]}\end{tabular} \\
    \methodc{} & Secs.~\ref{sec:fusion}--\ref{sec:conservative} & \textbf{0.556} & \textbf{0.677} & --- & --- \\
    Always AIPW & --- & 0.939 & 0.911 & --- & --- \\
    \bottomrule
  \end{tabular}
\end{table}

Debiasing without uncertainty scores a noise-free bias estimate plus the estimated variance $\bar V_{jj}$, whereas the one-step benchmark scores a noise-corrected distance plus variance, so its bias estimate still carries the evaluation noise of each candidate. They also differ in whether the correction uses each candidate's own
weights or the default's weights for all candidates (and in that the shared
correction is estimated on the training sample).

\begin{table}[!htbp]
  \caption{Candidate-specific and shared corrections on the 44 exactly affine candidates with CausalPFN (normalized regret, lower is better). Shared: the noise-corrected score of \Cref{app:proof-benchmark} against $\thetaE+w_0^\top(Y-\bar m_A)$. Paired differences A $-$ B (negative favours A) subtract the true risks of the two selected candidates in each design; uncorrected 95\% percentile intervals.}
  \label{tab:app-own-shared}
  \centering
  \small
  \setlength{\tabcolsep}{5pt}
  \begin{tabular}{@{}lccc@{}}
    \toprule
    & Synthetic (200) & ACIC (560) & C-IHDP (100) \\
    \midrule
    \multicolumn{4}{@{}l}{\emph{Normalized regret}} \\
    \method{} & 0.480 {\scriptsize[0.376, 0.636]} & 0.640 {\scriptsize[0.515, 0.792]} & 0.626 {\scriptsize[0.399, 0.912]} \\
    Prior only, $\hat b_j^2+U_{jj}+\bar V_{jj}$ & 0.599 {\scriptsize[0.513, 0.718]} & 1.089 {\scriptsize[0.849, 1.463]} & 0.781 {\scriptsize[0.542, 1.099]} \\
    Candidate-specific, $\hat b_j^2+\bar V_{jj}$ & 0.698 {\scriptsize[0.588, 0.850]} & 1.796 {\scriptsize[1.429, 2.311]} & 1.743 {\scriptsize[0.921, 2.586]} \\
    Shared correction & 0.584 {\scriptsize[0.461, 0.690]} & 1.845 {\scriptsize[1.466, 2.453]} & 1.345 {\scriptsize[0.526, 2.244]} \\
    \midrule
    \multicolumn{4}{@{}l}{\emph{Paired differences}} \\
    \method{} $-$ shared & $-0.104$ {\scriptsize[$-0.243$, 0.104]} & $-1.204$ {\scriptsize[$-1.790$, $-0.834$]} & $-0.719$ {\scriptsize[$-1.736$, 0.166]} \\
    \method{} $-$ candidate-specific & $-0.219$ {\scriptsize[$-0.310$, $-0.142$]} & $-1.156$ {\scriptsize[$-1.612$, $-0.832$]} & $-1.117$ {\scriptsize[$-2.070$, $-0.244$]} \\
    Prior only $-$ candidate-specific & $-0.100$ {\scriptsize[$-0.208$, 0.0002]} & $-0.707$ {\scriptsize[$-1.098$, $-0.385$]} & $-0.963$ {\scriptsize[$-1.965$, $-0.015$]} \\
    \midrule
    \method{} and shared select different candidates & 77.5\% {\scriptsize[71.0, 83.0]} & 75.5\% {\scriptsize[72.0, 79.1]} & 61.0\% {\scriptsize[51.0, 70.0]} \\
    \bottomrule
  \end{tabular}
\end{table}

\begin{table}[!htbp]
  \caption{Posterior update with $U$ fixed (normalized regret, 44 / 70 candidates): (i) prior only, $\hat b_j^2+U_{jj}+\bar V_{jj}$; (ii) \method{}; (iii) \methodc{}. The 44-candidate columns use the best of the 44 as benchmark and reselect the generators within them; the rows (i) $-$ (ii) refer to the 44 candidates; intervals from 10{,}000 resamples, synthetic clustered by data-generating process.}
  \label{tab:app-T15}
  \centering
  \small
  \setlength{\tabcolsep}{5pt}
  \begin{tabular}{@{}llcc@{}}
    \toprule
    Outcome model & Score & Synthetic: 44 / 70 & ACIC: 44 / 70 \\
    \midrule
    CausalPFN & (i) prior only & 0.599 / 0.566 & 1.089 / 0.957 \\
    CausalPFN & (ii) \method{} & \textbf{0.480} / \textbf{0.450} & \textbf{0.640} / \textbf{0.618} \\
    CausalPFN & (iii) conservative & 0.597 / 0.556 & 0.694 / 0.677 \\
    BART & (i) prior only & 0.744 / 0.654 & 0.748 / 0.700 \\
    BART & (ii) \method{} & \textbf{0.456} / \textbf{0.516} & \textbf{0.613} / \textbf{0.632} \\
    BART & (iii) conservative & 0.660 / 0.653 & 0.763 / 0.757 \\
    CausalPFN & (i) $-$ (ii) & +0.119 [0.031, 0.199] & +0.449 [0.199, 0.800] \\
    BART & (i) $-$ (ii) & +0.288 [0.192, 0.416] & +0.135 [0.071, 0.202] \\
    \bottomrule
  \end{tabular}
\end{table}
\begin{table}[!htbp]
  \caption{Fixed-$U$ update for all outcome models (44 exact candidates): (i) prior only / (ii) \method{} / (iii) \methodc{}, followed by the verdict of (i) $-$ (ii); ``(ii) better'' means the update lowers regret significantly. n.d.: no detected difference.}
  \label{tab:app-T15b}
  \centering
  \small
  \setlength{\tabcolsep}{5pt}
  \begin{tabular}{@{}lccc@{}}
    \toprule
    Outcome model & Synthetic & ACIC & C-IHDP \\
    \midrule
    CausalPFN & 0.599 / 0.480 / 0.597; (ii) better & 1.089 / 0.640 / 0.694; (ii) better & 0.781 / 0.626 / 0.692; n.d. \\
    BART & 0.744 / 0.456 / 0.660; (ii) better & 0.748 / 0.613 / 0.763; (ii) better & 0.862 / 1.502 / 0.875; n.d. \\
    XGBoost & 0.798 / 0.617 / 0.726; (ii) better & 0.791 / 0.698 / 0.796; (ii) better & 1.140 / 1.711 / 0.869; n.d. \\
    Super Learner & 0.874 / 0.719 / 0.773; n.d. & 0.799 / 0.690 / 0.821; (ii) better & 1.135 / 1.600 / 0.859; n.d. \\
    TabPFN (S) & 0.564 / 0.454 / 0.547; (ii) better & 0.413 / 0.350 / 0.355; (ii) better & 0.963 / 1.274 / 0.791; n.d. \\
    TabPFN (T) & 0.671 / 0.539 / 0.666; (ii) better & 0.736 / 0.631 / 0.629; (ii) better & 0.720 / 1.340 / 0.723; n.d. \\
    CatBoost & 0.779 / 0.594 / 0.693; (ii) better & 0.764 / 0.633 / 0.725; (ii) better & 1.149 / 1.616 / 0.802; n.d. \\
    Ridge & 0.761 / 0.437 / 0.580; (ii) better & 4.424 / 1.064 / 0.961; (ii) better & 0.757 / 1.432 / 0.819; n.d. \\
    Do-PFN & 0.719 / 0.476 / 0.575; (ii) better & 4.011 / 1.670 / 0.918; (ii) better & 9.089 / 5.787 / 0.977; n.d. \\
    \bottomrule
  \end{tabular}
\end{table}

The fixed-$U$ comparison uses the 44 exactly affine candidates, refitting the
update after removing TMLE and residual balancing. This is the setting in which the exact-affine requirement of \Cref{thm:regret}(b) holds. The AIPW bound in \Cref{app:proof-regret} further requires an AIPW-only library with $U=0$ and
\Cref{ass:assign}. On the 44 candidates, \methodc{} is
significantly worse than \method{} in 3 of 4 comparisons, so the threshold's cost is not caused by
nonlinear candidates. On C-IHDP no update gain is detected and, except for
CausalPFN and Do-PFN, point estimates favour the prior-only score.

\FloatBarrier
\subsection{Decision Targets and Shared References}
\label{app:targets}
\pdfbookmark[1]{F.6  Decision targets and shared references}{guide-targets}

The main text scores a rule by the conditional risk $R_{\hat j}$ of the selected
candidate, its mean squared error over a fresh draw of the evaluation outcomes
given $\cG$. The reported value $\hat\theta_{\hat j}$ reuses the outcomes that
chose $\hat j$, so its mean squared error
$L=\E[(\hat\theta_{\hat j}-\theta)^2\mid\cG]$ is a second target. This
subsection shows how the update treats the two, derives the Bayes rule for
each, and reports both on the held-out data.

\paragraph{Estimation and evaluation references.} Write
$M=\Omega^{-1}-\tau^{-2}\pi\pi^\top$, so that $P=U-UMU$. For $a$ with
$\one^\top a=1$, let $T_a=a^\top r$ be a reference built from the candidate
estimates, $A(a)=\E[(T_a-\theta)^2]$ its error as an estimate of the ATE, and
$B_j(a)=\E[(\hat\theta_j-T_a-b_j)^2]$ its error when used to evaluate the bias
of candidate $j$.

\begin{proposition}
\label{prop:references}
Under the working model \eqref{eq:model} with $\bar V=V$, $A$ is minimized by
$\pi$ and $B_j$ by $a_j=\pi+MVe_j$, where $e_j$ is the $j$th coordinate vector.
Moreover $\thetapost=T_\pi$, $\tilde b_j=\hat\theta_j-T_{a_j}$, $B_j(a_j)=P_{jj}$,
and
\[
  A(a_j)-A(\pi)=B_j(\pi)-B_j(a_j)=(VMV)_{jj}.
\]
For weights $\lambda_j\ge0$ summing to one, a reference common to all candidates
satisfies
$\min_{\one^\top a=1}\sum_j\lambda_jB_j(a)=\sum_j\lambda_jP_{jj}
+\frac12\sum_{j,k}\lambda_j\lambda_k(e_j-e_k)^\top VMV(e_j-e_k)$.
\end{proposition}
The two minimizers can differ: $a_j=\pi$ exactly when $MVe_j=0$, for example for a
direct regression, whose $Ve_j=0$.

\begin{proof}
Let $\epsilon=b-\hat b$. Since $\one^\top a=1$, $T_a-\theta=a^\top(\epsilon+\nu)$
and $\hat\theta_j-T_a-b_j=(e_j-a)^\top\nu-a^\top\epsilon$, so
$A(a)=a^\top\Omega a$ and $B_j(a)=a^\top Ua+(e_j-a)^\top V(e_j-a)$. The matrix
$M$ satisfies $M\one=0$, $M\Omega M=M$, $\Omega M=\Omega\Omega^{-1}-\one\pi^\top$ and
$\Omega\pi=\tau^2\one$. When $\Omega$ is singular, $\Omega^{-1}$ is the
Moore--Penrose inverse of \Cref{prop:posterior}, and $\Omega\Omega^{-1}$ is the
projection onto the range of $\Omega$, which contains $\one$; because $U$ and $V$
are positive semidefinite, the null space of $\Omega$ lies in that of $V$, so
$\Omega\Omega^{-1}V=V$. Because $\Omega\pi$ and $\Omega a_j-Ve_j=(\tau^2-\pi^\top
Ve_j)\one$ are proportional to $\one$, completing squares on $\one^\top a=1$
gives $A(a)=\tau^2+\|a-\pi\|_\Omega^2$ and
$B_j(a)=B_j(a_j)+\|a-a_j\|_\Omega^2$ with the seminorm $\|x\|_\Omega^2=x^\top\Omega x$;
when $\Omega$ is singular, $\pi$ and $a_j$ are minimizers that need not be unique. The
common gap is $\|MVe_j\|_\Omega^2=(VMV)_{jj}$. Substituting $a_j$ gives
$B_j(a_j)=V_{jj}+\tau^2-2\pi^\top Ve_j-(VMV)_{jj}$, which equals
$U_{jj}-(UMU)_{jj}=P_{jj}$ after expanding $UMU$ with $U=\Omega-V$. The posterior
mean in \eqref{eq:posterior} satisfies
$\tilde b=\hat\theta-\thetapost\one-\bar V\Omega^{-1}(r-\thetapost\one)$, and
$\Omega^{-1}(I-\one\pi^\top)=M$ gives
$\tilde b_j=\hat\theta_j-\pi^\top r-e_j^\top\bar VMr=\hat\theta_j-T_{a_j}$. For the
last claim, $\sum_j\lambda_j\|a-a_j\|_\Omega^2$ is minimized at
$\sum_j\lambda_ja_j$, where it equals
$\frac12\sum_{j,k}\lambda_j\lambda_k\|a_j-a_k\|_\Omega^2$, and
$\|a_j-a_k\|_\Omega^2=(e_j-e_k)^\top VMV(e_j-e_k)$.
\end{proof}

The common location $\thetapost$ is therefore the reference that best estimates
the ATE, but it is not the reference that best evaluates a given candidate. The
reference $a_j$ shares more evaluation noise with $\hat\theta_j$, which cancels
in the difference $\hat\theta_j-T_{a_j}$, and it gains in bias evaluation exactly
what it loses in estimating the ATE. Any reference shared by all candidates pays the excess in the last display, which is positive whenever some pair with $\lambda_j\lambda_k>0$ has $(e_j-e_k)^\top VMV(e_j-e_k)>0$. With $\bar V$ estimated, the size of this gain is an empirical question; below we evaluate the resulting selections rather than this difference itself.

\paragraph{Two Bayes decisions.} The same posterior answers both targets.
Write $\E_{\mathrm w}$ for the posterior expectation under the working model
\eqref{eq:model}.

\begin{proposition}
\label{prop:two-decisions}
Let $\hat\theta^{\mathrm{new}}$ be the candidate estimates on an independent
redraw of the evaluation outcomes given $\cG$. Under the working model,
\[
  \E_{\mathrm w}[(\hat\theta^{\mathrm{new}}_j-\theta)^2\mid\hat\theta]
  =\tilde b_j^2+P_{jj}+\bar V_{jj},\qquad
  \E_{\mathrm w}[(\hat\theta_j-\theta)^2\mid\hat\theta]
  =(\hat\theta_j-\thetapost)^2+\tau^2.
\]
The first is minimized by the candidate selected by \method{} and the second by
the candidate nearest to $\thetapost$. Among all real numbers, the second is
minimized by reporting $\thetapost$.
\end{proposition}

\begin{proof}
On a redraw, $\hat\theta^{\mathrm{new}}_j-\theta=b_j+\nu^{\mathrm{new}}_j$, where
$\nu^{\mathrm{new}}\sim N(0,\bar V)$ is independent of $(\theta,b,\hat\theta)$, and
the posterior of $b_j$ has mean $\tilde b_j$ and variance $P_{jj}$. On the
current draw, $\hat\theta_j$ is fixed given $\hat\theta$, and the posterior of
$\theta$ has mean $\thetapost$ and variance $\tau^2$ (\Cref{prop:posterior}), so
$\E_{\mathrm w}[(c-\theta)^2\mid\hat\theta]=(c-\thetapost)^2+\tau^2$ for every
real $c$.
\end{proof}

The first target is the conditional risk used throughout the paper, the risk of
the selected candidate as an estimator. The second is the error of the value
reported from the current draw. The two rules differ because the second rewards
a candidate whose evaluation noise happens to bring it close to $\thetapost$, and
this closeness says nothing about its risk on another draw.

\paragraph{Conditional risk on the held-out suites.} \Cref{tab:targets-b1}
compares \method{} with rules built from the same update. The \emph{nearest}
rule selects the candidate closest to $\thetapost$. The \emph{common reference}
rules estimate the bias of every candidate by $\hat\theta_j-\thetapost$, with a
correction for evaluation noise computed from $\bar V$ or, given extra
information, from the true $V$, so that they differ from \method{} only in the
reference. Reported values are scored by their squared error at the observed
outcomes, which estimates their mean squared error after aggregation; for
linearized candidates the weights, and hence $\thetapost$, depend on the
evaluation outcomes, so no per-experiment conditional value is available.
Across the 27 combinations of suite and outcome model (\Cref{tab:targets-counts}),
\method{} is better than the nearest rule in 21 and never worse, and better than
the common reference with $\bar V$ in 5 and never worse. On the same
single-draw loss, the reported $\thetapost$ is more accurate than the value
reported by \method{} in 6 of the 27 combinations and less accurate in 2, as
\Cref{prop:two-decisions} predicts, and it is far more accurate than the ATE of
the outcome model (\Cref{tab:app-T5b}).

\begin{table}[!htbp]
  \caption{Conditional risk (selection rules) or squared error (reported values)
  relative to always using AIPW, CausalPFN as outcome model, 70 candidates
  (setting-average of summed values over the summed risk of the default; the
  normalized regret of \Cref{tab:main} subtracts the same ratio for the best
  candidate).}
  \label{tab:targets-b1}
  \centering
  \small
  \setlength{\tabcolsep}{5pt}
  \begin{tabular}{@{}llccc@{}}
    \toprule
    & Rule or value & Synthetic & ACIC & C-IHDP \\
    \midrule
    Selection & \method{} & 0.511 & 0.708 & 0.814 \\
     & \methodc{} & 0.616 & 0.766 & 0.771 \\
     & Common reference, $\bar V$ & 0.549 & 0.764 & 0.874 \\
     & Common reference, true $V$ & 0.540 & 0.779 & 0.922 \\
     & Nearest to $\thetapost$ & 4.873 & 2.497 & 1.353 \\
     & Always AIPW & 1 & 1 & 1 \\
    Reported & $\thetapost$ & 0.539 & 0.728 & 0.690 \\
     & ATE of CausalPFN & 0.719 & 2.678 & 1.005 \\
    \bottomrule
  \end{tabular}
\end{table}

\begin{table}[!htbp]
  \caption{Paired comparisons over the 27 combinations of held-out suite and
  outcome model: number of combinations in which \method{} or \methodc{} is
  better / shows no detected difference / is worse than the comparator (95\%
  setting-stratified bootstrap intervals, 2{,}000 resamples). In the last row
  both sides are scored by the single-draw squared error of the reported value
  (C-IHDP with BART: 98 experiments).}
  \label{tab:targets-counts}
  \centering
  \small
  \setlength{\tabcolsep}{5pt}
  \begin{tabular}{@{}lcc@{}}
    \toprule
    Comparator & \method{} & \methodc{} \\
    \midrule
    Nearest to $\thetapost$ & 21 / 6 / 0 & 25 / 2 / 0 \\
    Common reference, $\bar V$ & 5 / 22 / 0 & 4 / 15 / 8 \\
    Common reference, true $V$ & 3 / 24 / 0 & 4 / 15 / 8 \\
    Reported $\thetapost$ & 2 / 19 / 6 & 3 / 18 / 6 \\
    \bottomrule
  \end{tabular}
\end{table}

\FloatBarrier
\paragraph{The reported value.}
For each design we fix the 44 affine candidates and CausalPFN fit.
On each of 200 independent Gaussian draws with the true means and variances,
all rules reselect on the same outcomes. We record the current squared error
and the selected candidate's risk $R_{\hat j}$ (\Cref{tab:targets-b2}).
Reporting $\thetapost$ selects no index. The denoised $\thetaE$ score
subtracts the candidate variance and bootstrap variance of $\thetaE$ from
the squared distance, truncates at zero and adds back the candidate variance.

\begin{table}[!htbp]
  \caption{Mean squared error on the selection draw ($L$) and mean
  conditional risk of the selected candidate ($R$), each normalized by
  the conditional risk of always using AIPW within settings (CausalPFN, 44 affine candidates). With 200
  redraws per design the Monte Carlo standard errors of the default's
  $L$ ratios are $0.007$, $0.002$, $0.009$, respectively.}
  \label{tab:targets-b2}
  \centering\small
  \setlength{\tabcolsep}{6pt}
  \begin{tabular}{@{}lcccccc@{}}
    \toprule
    & \multicolumn{2}{c}{Synthetic} & \multicolumn{2}{c}{ACIC} & \multicolumn{2}{c}{C-IHDP} \\
    \cmidrule(lr){2-3}\cmidrule(lr){4-5}\cmidrule(l){6-7}
    Rule & $L$ & $R$ & $L$ & $R$ & $L$ & $R$ \\
    \midrule
Nearest to $\thetaE$ & $0.729$ & $3.107$ & $2.650$ & $4.703$ & $1.018$ & $3.971$ \\
Denoised $\thetaE$ & $0.761$ & $0.761$ & $2.602$ & $2.621$ & $1.925$ & $1.925$ \\
$Q_0$ (default weights) & $0.718$ & $0.668$ & $2.052$ & $2.021$ & $1.631$ & $1.613$ \\
$Q_\pi$ (pooled weights) & $0.526$ & $0.532$ & $0.791$ & $0.797$ & $1.307$ & $1.333$ \\
$S_\pi$ (\method{} penalties) & $0.517$ & $0.530$ & $0.780$ & $0.796$ & $0.869$ & $0.899$ \\
\method{} & $0.527$ & $0.513$ & $0.769$ & $0.771$ & $0.850$ & $0.845$ \\
\methodc{} & $0.641$ & $0.633$ & $0.777$ & $0.785$ & $0.850$ & $0.852$ \\
    \midrule
Common reference, untruncated & $0.517$ & $0.534$ & $0.778$ & $0.796$ & $0.931$ & $1.434$ \\
Nearest to $\thetapost$ & $0.494$ & $2.451$ & $0.758$ & $2.386$ & $0.672$ & $3.184$ \\
Report $\thetapost$ & $0.491$ & --- & $0.742$ & --- & $0.662$ & --- \\
    \midrule
\citet{rothenhausler2024} & $0.861$ & $0.797$ & $1.011$ & $0.991$ & $1.773$ & $1.752$ \\
Full residuals & $0.722$ & $0.722$ & $0.917$ & $0.918$ & $1.076$ & $1.077$ \\
Full residuals, conservative & $0.719$ & $0.720$ & $0.878$ & $0.883$ & $0.993$ & $0.983$ \\
Always AIPW & $0.996$ & $1.000$ & $1.000$ & $1.000$ & $0.988$ & $1.000$ \\
    \bottomrule
  \end{tabular}
\end{table}

Selecting the candidate nearest to $\thetapost$ yields higher conditional
risk than \method{} on every suite. The paired differences in $L$ for
\method{} minus direct reporting of $\thetapost$ are $0.036\;[0.013,0.055]$, $0.027\;[-0.015,0.070]$, $0.188\;[0.022,0.386]$.
The difference is detected on the synthetic and C-IHDP suites after
adjustment across the three suites. Relative to always using AIPW,
\methodc{} lowers $L$ on all three suites, while for \method{} the
difference on C-IHDP is inconclusive.

\FloatBarrier
\paragraph{Shared references and the selected candidate.} \Cref{prop:references}
compares bias-evaluation errors, not selections. Fix the penalties
$p_j=P_{jj}+\bar V_{jj}$ of \eqref{eq:score} and score every candidate against
one real number $t$ by $S_j(t)=(\hat\theta_j-t)^2+p_j$; with $t=\thetapost$,
this scores every candidate against the common reference with the penalties of
\method{}. Let $\mathcal C$ be the set of candidates that minimize $S_j(t)$ for
some real $t$, ties included.

\begin{proposition}
\label{prop:common-reach}
Candidate $j$ belongs to $\mathcal C$ if and only if some real $t$ satisfies
$2(\hat\theta_k-\hat\theta_j)(t-\hat\theta_j)\le(\hat\theta_k-\hat\theta_j)^2+p_k-p_j$
for every $k$. In particular, if $\hat\theta_\ell<\hat\theta_j<\hat\theta_h$ and
\[
  p_j>\frac{(\hat\theta_h-\hat\theta_j)p_\ell+(\hat\theta_j-\hat\theta_\ell)p_h}
  {\hat\theta_h-\hat\theta_\ell}+(\hat\theta_j-\hat\theta_\ell)(\hat\theta_h-\hat\theta_j),
\]
then $j\notin\mathcal C$. Every rule that selects a minimizer of $S_j(t)$, with
$t$ computed from any data, has regret at least
$\min_{k\in\mathcal C}R_k-\min_kR_k$.
\end{proposition}

\begin{proof}
Expanding both squares around $\hat\theta_j$, $S_j(t)\le S_k(t)$ is the stated
inequality. For the second claim let
$\lambda=(\hat\theta_h-\hat\theta_j)/(\hat\theta_h-\hat\theta_\ell)$, so that
$\lambda\hat\theta_\ell+(1-\lambda)\hat\theta_h=\hat\theta_j$. For every $t$,
\[
  \lambda S_\ell(t)+(1-\lambda)S_h(t)=(\hat\theta_j-t)^2+\lambda p_\ell+(1-\lambda)p_h
  +(\hat\theta_j-\hat\theta_\ell)(\hat\theta_h-\hat\theta_j)<S_j(t),
\]
so $S_\ell(t)$ or $S_h(t)$ lies below $S_j(t)$. The last claim holds because the
selected candidate lies in $\mathcal C$.
\end{proof}

The result holds the penalties fixed. Without penalties, $t=\hat\theta_j$ selects
any $j$, and rules whose noise correction changes with $t$, such as the
truncated scores of \Cref{app:proof-benchmark}, are not covered. \method{} is
not of this form, since its score $(\hat\theta_j-T_{a_j})^2+p_j$ uses a
reference that differs across candidates (\Cref{prop:references}).

\emph{Example.} Take two evaluation units with treatments $1$ and $0$,
propensity $1/2$, true conditional means and outcome-model predictions all
equal to zero, and independent Gaussian noise with variance $1/8$. The library holds two
direct regressions with estimates $1$ and $3/2$ and the difference in means
$Z=Y_1-Y_2\sim N(0,1/4)$, so $\hat b=b=(1,3/2,0)$ and $R=(1,9/4,1/4)$. In the
order $(\mu_0(X_1),\mu_1(X_1),\mu_0(X_2),\mu_1(X_2))$, let
$\Sigma_\delta=u\,hh^\top+gg^\top/16$ with $u>0$, $h=(1,0,0,-1)^\top$ and
$g=(1,1,-1,-1)^\top/2$, which gives $U=u\one\one^\top+e_3e_3^\top/16$, and let
$\bar V=V=e_3e_3^\top/4$. The update gives $\thetapost=0$,
$\tilde b=(1,3/2,Z/5)$ and $P=u\one\one^\top+e_3e_3^\top/20$, so the scores
minus $u$ are $1$, $9/4$ and $3/10+Z^2/25$. \method{} selects the difference in
means unless $|Z|\ge\sqrt{35/2}$, with expected regret
$\frac32\Phi(-\sqrt{70})\approx4.4\times10^{-17}$. For $1<Z<3/2$,
$p_3-p_1=3/10>(Z-1)(3/2-Z)$, so by \Cref{prop:common-reach} no shared $t$
selects it, and every such rule has expected regret at least
$\frac34[\Phi(3)-\Phi(2)]\approx0.016$. The prior-only score
$\hat b_j^2+U_{jj}+\bar V_{jj}$ also selects the difference in means here, so
the example isolates the limitation of a shared reference.
For the rules defined below, $\pi_3=0$. On $1<Z<3/2$, the third candidate
scores $Z^2$ under $Q_\pi$ and $3/10+Z^2$ under $S_\pi$ after removing
the common $u$ from $S_\pi$. Both select the first candidate, whereas
\method{} selects the third.

\paragraph{Shared references on the held-out suites.}
Restricting \method{} to $\mathcal C$ rarely changes the choice
(\Cref{tab:shared-ref}). The location of the reference matters more.
Moving it from $T_\pi=\thetapost$ to $T_c$ changes each score difference
by $-2(T_c-T_\pi)(\hat\theta_j-\hat\theta_k)$. Taking
$a_c=\frac{1}{J+1}\sum_j a_j$ minimizes the average bias-evaluation error
of a shared reference $T_c=a_c^\top r$ under the working model
(\Cref{prop:references}). Yet $T_c$ changes $80\%$--$91\%$ of selections
and raises normalized regret by $1.84$--$2.00$. Designs where \method{}
already selects within $\mathcal C$ account for $97.0\%$--$98.1\%$ of this
increase. Using $\thetapost$ instead leaves a gap of $0.012$--$0.108$,
with an interval above zero on ACIC.

\begin{table}[!htbp]
  \caption{Shared references with the posterior and penalties of \method{}
  (44 exactly affine candidates, CausalPFN). Differences are in
  normalized regret, rule $-$ \method{}, so positive values favour \method{};
  unadjusted 95\% percentile intervals from 10{,}000 paired resamples, synthetic
  clustered by data-generating process. Rows with score $S_j$ keep the penalties
  $p_j$ fixed; the noise-corrected row uses the truncated score of
  \Cref{app:proof-benchmark}; restriction to $\mathcal C$ reselects by $\hat R_j$
  within $\mathcal C$.}
  \label{tab:shared-ref}
  \centering
  \small
  \setlength{\tabcolsep}{4pt}
  \begin{tabular}{@{}lccc@{}}
    \toprule
    & Synthetic & ACIC & C-IHDP \\
    \midrule
    Reference $T_c=a_c^\top r$, score $S_j$ & $+2.003$ {\scriptsize$[1.089,2.912]$} & $+1.890$ {\scriptsize$[1.203,2.891]$} & $+1.841$ {\scriptsize$[1.108,2.786]$} \\
    \quad selections changed & $91.0\%$ & $80.2\%$ & $86.0\%$ \\
    Reference $\thetapost$, score $S_j$ & $+0.012$ {\scriptsize$[-0.005,0.035]$} & $+0.040$ {\scriptsize$[0.005,0.091]$} & $+0.108$ {\scriptsize$[-0.036,0.296]$} \\
    Reference $\thetapost$, noise-corrected & $+0.021$ {\scriptsize$[0.001,0.041]$} & $+0.031$ {\scriptsize$[-0.008,0.089]$} & $+0.574$ {\scriptsize$[0.018,1.160]$} \\
    \method{} outside $\mathcal C$ & $1.5\%$ {\scriptsize$[0.0,3.0]$} & $4.6\%$ {\scriptsize$[3.0,6.4]$} & $3.0\%$ {\scriptsize$[0.0,7.0]$} \\
    \method{} restricted to $\mathcal C$ & $+0.015$ {\scriptsize$[0.000,0.036]$} & $+0.019$ {\scriptsize$[-0.014,0.074]$} & $+0.078$ {\scriptsize$[0.000,0.198]$} \\
    \bottomrule
  \end{tabular}
\end{table}

\FloatBarrier
\paragraph{Conditioning on all evaluation residuals.}
Let $H$ select the observed treatment arm of each unit, so $Hm=m_A$, and write
$u=Y-H\bar m=-H\delta+\varepsilon$. For the 44 exactly affine candidates,
$r=\thetaE\one+Wu$, so the update in \eqref{eq:posterior} uses only
$\Pi Wu$. The alternative update, Full, conditions on $u$ itself.
Both rules use the same fitted outcome model, matrix $C$ with rows
$c_j^\top$, and working covariances from \Cref{alg:fusion}.
Under independent Gaussian working distributions
$\delta\sim N(0,\Sigma_\delta)$ and
$\varepsilon\sim N(0,\operatorname{diag}(\bar s))$, where
$\Sigma_\delta=\Sboot+8\hat d\hat d^\top+\hat\rho$, the conditional mean
and covariance of $b=\hat b-C\delta$ given $u$ are
\[
  \tilde b_{\mathrm F}=\hat b+C\Sigma_\delta H^\top
    D_u^{-1}u,\qquad
  P_{\mathrm F}=U-C\Sigma_\delta H^\top D_u^{-1}H\Sigma_\delta C^\top,\qquad
  D_u=H\Sigma_\delta H^\top+\operatorname{diag}(\bar s).
\]
Full uses these moments in \eqref{eq:score}. Full-C also uses them in the
threshold of \methodc{}, with the same default and $z=1.645$.
After Holm adjustment, \method{} has lower conditional risk than Full for
eight models on the synthetic suite and seven on ACIC (\Cref{tab:add-full}).
On C-IHDP, three point estimates favour Full and no difference is detected.
The only detected difference between conservative rules favours \methodc{}
with XGBoost on the synthetic suite.

\begin{table}[!htbp]
  \caption{Paired differences in normalized conditional risk after selection
  on the observed outcomes (44 candidates). Negative values favour \method{}
  or \methodc{}. Stars mark differences detected after Holm adjustment over
  the 27 comparisons per pair of rules. The last row gives the percentage
  of designs with different selections, averaged over the nine models.}
  \label{tab:add-full}
  \centering
  \small
  \setlength{\tabcolsep}{5pt}
  \begin{tabular*}{\linewidth}{@{\extracolsep{\fill}}lcccccc@{}}
    \toprule
    & \multicolumn{3}{c}{\method{} $-$ Full}
    & \multicolumn{3}{c}{\methodc{} $-$ Full-C} \\
    \cmidrule(lr){2-4}\cmidrule(l){5-7}
    Outcome model & Synthetic & ACIC & C-IHDP & Synthetic & ACIC & C-IHDP \\
    \midrule
    CausalPFN & $-0.183^{*}$ & $-0.197^{*}$ & $-0.215$ & $-0.065$ & $-0.104$ & $-0.020$ \\
    BART & $-0.250^{*}$ & $-0.135^{*}$ & $-0.338$ & $-0.042$ & $+0.012$ & $-0.977$ \\
    XGBoost & $-0.564^{*}$ & $-0.129^{*}$ & $-0.202$ & $-0.452^{*}$ & $+0.012$ & $-0.181$ \\
    Super Learner & $-0.396^{*}$ & $-0.192^{*}$ & $-0.689$ & $-0.258$ & $-0.018$ & $-0.272$ \\
    TabPFN (S) & $-0.223^{*}$ & $-0.114$ & $+0.218$ & $-0.133$ & $-0.110$ & $-0.065$ \\
    TabPFN (T) & $-0.190^{*}$ & $-0.146^{*}$ & $+0.439$ & $-0.045$ & $-0.130$ & $-0.086$ \\
    CatBoost & $-0.330^{*}$ & $-0.087$ & $-0.208$ & $-0.230$ & $+0.007$ & $-0.056$ \\
    Ridge & $-0.057$ & $-0.216^{*}$ & $-0.946$ & $+0.066$ & $-0.081$ & $+0.028$ \\
    Do-PFN & $-0.327^{*}$ & $-0.700^{*}$ & $+0.373$ & $-0.149$ & $-0.131$ & $-0.039$ \\
    \midrule
    Different selections & 72.2\% & 56.6\% & 60.1\% & 79.4\% & 56.5\% & 61.8\% \\
    \bottomrule
  \end{tabular*}
\end{table}

\paragraph{Shared references across outcome models.}
Let $e_j$ denote the $j$th coordinate vector. The rules $Q_0$ and $Q_\pi$ use $a=e_0$ and $a=\pi$, respectively, to
minimize the truncated score
\[
  Q_{a,j}=\big[(\hat\theta_j-T_a)^2-(e_j-a)^\top\bar V(e_j-a)\big]_+
                +\bar V_{jj},
  \qquad T_{e_0}=\hat\theta_0-\hat b_0,\quad T_\pi=\thetapost .
\]
Ties favour the estimate nearest $T_a$. The untruncated common reference in
\Cref{tab:targets-b1,tab:targets-b2} uses $a=\pi$.
The third rule, $S_\pi$, minimizes $S_j(\thetapost)$ and thus holds the
penalties of \method{} fixed. \Cref{tab:add-shared} subtracts each shared
rule from \method{}, reversing the sign in \Cref{tab:shared-ref}.

On the observed outcomes, \method{} has lower conditional risk than $Q_0$
in 10 of 27 comparisons after adjustment. No difference from $Q_\pi$ or
$S_\pi$ is detected. When we average conditional risk over 200 redraws per design,
\method{} improves on $Q_\pi$ and $S_\pi$
in 8 and 10 comparisons, respectively, including 7 and 6 on C-IHDP.
For CausalPFN, \method{} and $S_\pi$ disagree on $5.5\%$, $13.3\%$ and
$5.7\%$ of draws (synthetic, ACIC, C-IHDP). On these draws the mean
risk reductions are $0.300$, $0.185$ and $0.937$ in units of each
setting's mean default risk (\Cref{tab:targets-b2}).
For the reported value, no difference from $Q_\pi$ is detected, and
$S_\pi$ has lower mean squared error than \method{} with BART and Do-PFN
on the synthetic suite.

\begin{table}[!htbp]
  \caption{Paired differences in normalized conditional risk, \method{}
  minus each shared rule (44 candidates). Each model has one row for
  the observed outcomes and one for the mean over 200 redraws with
  reselection. Stars and selection percentages follow \Cref{tab:add-full}.
  Counts give the number of models for which \method{} has lower loss /
  no detected difference / higher loss after Holm adjustment, applied
  separately to each comparator, loss and draw regime. $L$ measures
  the error of the value reported on the selection draw.}
  \label{tab:add-shared}
  \centering
  \scriptsize
  \setlength{\tabcolsep}{2.5pt}
  \begin{tabular*}{\linewidth}{@{\extracolsep{\fill}}llccccccccc@{}}
    \toprule
    & & \multicolumn{3}{c}{\method{} $-Q_0$}
      & \multicolumn{3}{c}{\method{} $-Q_\pi$}
      & \multicolumn{3}{c}{\method{} $-S_\pi$} \\
    \cmidrule(lr){3-5}\cmidrule(lr){6-8}\cmidrule(l){9-11}
    Outcome model & Draws & Synthetic & ACIC & C-IHDP & Synthetic & ACIC & C-IHDP & Synthetic & ACIC & C-IHDP \\
    \midrule
    CausalPFN & Observed & $-0.104$ & $-1.204^{*}$ & $-0.719$ & $-0.021$ & $-0.031$ & $-0.574$ & $-0.012$ & $-0.040$ & $-0.108$ \\
    & 200 & $-0.155$ & $-1.249^{*}$ & $-0.768$ & $-0.018$ & $-0.026$ & $-0.488^{*}$ & $-0.016$ & $-0.025$ & $-0.053^{*}$ \\
    \addlinespace[1.5pt]
    BART & Observed & $-0.201$ & $-0.199^{*}$ & $+0.132$ & $+0.020$ & $-0.026$ & $-0.285$ & $-0.011$ & $+0.008$ & $-0.060$ \\
    & 200 & $-0.236^{*}$ & $-0.168^{*}$ & $-0.130$ & $-0.002$ & $-0.022$ & $-0.210^{*}$ & $-0.004$ & $-0.020$ & $-0.046^{*}$ \\
    \addlinespace[1.5pt]
    XGBoost & Observed & $-0.143$ & $-0.193^{*}$ & $+0.310$ & $-0.026$ & $+0.014$ & $-0.037$ & $-0.010$ & $+0.004$ & $-0.004$ \\
    & 200 & $-0.129$ & $-0.174^{*}$ & $-0.063$ & $-0.021$ & $+0.001$ & $-0.188$ & $-0.018^{*}$ & $+0.003$ & $-0.022$ \\
    \addlinespace[1.5pt]
    Super Learner & Observed & $+0.047$ & $-0.245^{*}$ & $+0.357$ & $-0.068$ & $+0.012$ & $-0.255$ & $+0.020$ & $+0.015$ & $-0.072$ \\
    & 200 & $-0.054$ & $-0.272^{*}$ & $+0.051$ & $-0.031$ & $-0.008$ & $-0.236^{*}$ & $-0.035^{*}$ & $+0.005$ & $-0.095^{*}$ \\
    \addlinespace[1.5pt]
    TabPFN (S) & Observed & $-0.135$ & $-0.194^{*}$ & $+0.013$ & $-0.026$ & $-0.019$ & $-0.296$ & $-0.016$ & $-0.006$ & $-0.046$ \\
    & 200 & $-0.167^{*}$ & $-0.228^{*}$ & $-0.032$ & $-0.012^{*}$ & $-0.011$ & $-0.229^{*}$ & $-0.012^{*}$ & $-0.003$ & $-0.066^{*}$ \\
    \addlinespace[1.5pt]
    TabPFN (T) & Observed & $-0.106$ & $-0.184^{*}$ & $+0.121$ & $+0.001$ & $-0.024$ & $-0.248$ & $+0.020$ & $-0.017$ & $-0.102$ \\
    & 200 & $-0.147$ & $-0.221^{*}$ & $-0.259$ & $-0.014$ & $-0.015$ & $-0.235^{*}$ & $-0.017$ & $-0.014$ & $-0.043$ \\
    \addlinespace[1.5pt]
    CatBoost & Observed & $-0.087$ & $-0.170$ & $+0.059$ & $-0.016$ & $+0.022$ & $+0.002$ & $-0.004$ & $+0.017$ & $-0.008$ \\
    & 200 & $-0.117$ & $-0.189^{*}$ & $-0.036$ & $-0.015$ & $+0.008$ & $-0.079^{*}$ & $-0.015$ & $+0.012$ & $-0.050^{*}$ \\
    \addlinespace[1.5pt]
    Ridge & Observed & $-0.353^{*}$ & $-18.299^{*}$ & $+0.059$ & $-0.026$ & $+0.001$ & $-0.251$ & $-0.002$ & $+0.003$ & $-0.061$ \\
    & 200 & $-0.354^{*}$ & $-18.284^{*}$ & $-0.207$ & $-0.008$ & $+0.005$ & $-0.165^{*}$ & $-0.011$ & $-0.003$ & $-0.056^{*}$ \\
    \addlinespace[1.5pt]
    Do-PFN & Observed & $-0.139$ & $-21.955^{*}$ & $-12.462^{*}$ & $-0.015$ & $+0.024$ & $-1.108$ & $+0.008$ & $-0.006$ & $-0.982$ \\
    & 200 & $-0.233^{*}$ & $-22.119^{*}$ & $-11.989$ & $-0.011$ & $-0.020$ & $-0.877$ & $-0.017$ & $-0.024^{*}$ & $-0.065$ \\
    \midrule
    Different selections & Observed & 77.2\% & 71.2\% & 68.7\% & 11.2\% & 14.0\% & 11.0\% & 9.7\% & 10.9\% & 9.2\% \\
    & 200 & 76.9\% & 71.0\% & 67.4\% & 11.8\% & 14.4\% & 10.3\% & 9.8\% & 11.2\% & 7.9\% \\
    \midrule
    Counts, $R_{\hat j}$ & Observed & 1/8/0 & 8/1/0 & 1/8/0 & 0/9/0 & 0/9/0 & 0/9/0 & 0/9/0 & 0/9/0 & 0/9/0 \\
    & 200 & 4/5/0 & 9/0/0 & 0/9/0 & 1/8/0 & 0/9/0 & 7/2/0 & 3/6/0 & 1/8/0 & 6/3/0 \\
    Counts, $L$ & 200 & 5/4/0 & 9/0/0 & 1/8/0 & 0/9/0 & 0/9/0 & 0/9/0 & 0/7/2 & 0/9/0 & 0/9/0 \\
    \bottomrule
  \end{tabular*}
\end{table}

\FloatBarrier
\subsection{Sensitivity}
\label{app:sensitivity}
\pdfbookmark[1]{F.7  Sensitivity}{guide-sensitivity}

\paragraph{Threshold.} $z=0$, $1$, $1.645$ and $2.33$ give $0.450$, $0.481$,
$0.556$, $0.636$ on the synthetic suite and $0.618$, $0.588$, $0.677$, $0.706$ on ACIC. We did not change the frozen value. $z=1.28$ is slightly better on the
synthetic and ACIC suites ($-0.056$, $-0.051$), $z\ge1.96$ slightly worse on some
($+0.075$ on C-IHDP for $z=2.33$). The departure rate decreases with $z$.

\paragraph{Mismatch weight.} For $\lambda$ from 2 to 32, nothing changes
detectably except \method{} on the synthetic suite at $\lambda=4$ ($\lambda=4$ $-$
$\lambda=8$: $-0.007$, $[-0.017,-0.0003]$). Setting $\lambda=0$ worsens only ACIC,
\method{} $0.618\to1.318$, and is decisive for inaccurate outcome models (ridge
$1.08\to17.1$).

\paragraph{Calibration of the estimated improvement.} The Spearman correlation
between estimated and realized risk improvement is $0.49$, $0.37$, $0.18$, $0.86$
and $0.74$ on the synthetic, ACIC, C-IHDP, Hahn et al.\ and Kang--Schafer data. Except on C-IHDP, the quarter of experiments with the largest estimated
improvement also has the largest realized one.

\paragraph{Library.} With only the 44 exact candidates, without bias-corrected
matching, or with only AIPW and TMLE candidates, \method{} and \methodc{}
remain better than always using AIPW on all three held-out suites, except \method{} on C-IHDP with 44 or 69 candidates, which shows no detected difference, as with the full library. With only AIPW and TMLE candidates, \method{} is better on C-IHDP ($-0.323$, $[-0.468,-0.146]$).
Removing bias-corrected matching barely changes regret (synthetic $0.446$ vs
$0.450$, ACIC $0.598$ vs $0.618$).

\paragraph{Matched affine library.} We recompute the update on the 44 affine
candidates. Each CausalPFN generator selects the candidate of lowest
simulated mean squared error in the same library, using the original 80
simulations. The first five rows give normalized regret. The paired
differences below them compare the risks of the selected candidates
using the same default denominator throughout.
\begin{center}\small
\setlength{\tabcolsep}{4pt}
\begin{tabular}{@{}lccc@{}}
\toprule
Rule & Synthetic & ACIC & C-IHDP \\
\midrule
\method{} & $0.480$ & $0.640$ & $0.626$ \\
\methodc{} & $0.597$ & $0.694$ & $0.692$ \\
CausalPFN generator & $0.508$ & $0.824$ & $0.934$ \\
Targeted generator & $0.618$ & $0.810$ & $0.839$ \\
Always AIPW & $0.938$ & $0.897$ & $0.839$ \\
\midrule
\method{} $-$ AIPW & $-0.458\;[-0.567,-0.291]$ & $-0.257\;[-0.386,-0.096]$ & $-0.213\;[-0.456,0.097]$ \\
\method{} $-$ generator & $-0.029\;[-0.123,0.095]$ & $-0.184\;[-0.331,-0.029]$ & $-0.308\;[-0.524,-0.044]$ \\
\method{} $-$ targeted & $-0.138\;[-0.237,-0.022]$ & $-0.169\;[-0.329,-0.011]$ & $-0.213\;[-0.462,0.091]$ \\
\methodc{} $-$ AIPW & $-0.340\;[-0.447,-0.167]$ & $-0.203\;[-0.316,-0.059]$ & $-0.146\;[-0.261,-0.053]$ \\
\methodc{} $-$ generator & $0.089\;[-0.036,0.229]$ & $-0.130\;[-0.269,0.012]$ & $-0.241\;[-0.427,-0.098]$ \\
\methodc{} $-$ targeted & $-0.020\;[-0.156,0.124]$ & $-0.115\;[-0.261,0.022]$ & $-0.147\;[-0.273,-0.040]$ \\
\midrule
\method{}, 70 $-$ 44 & $-0.031\;[-0.093,0.030]$ & $-0.035\;[-0.111,0.039]$ & $0.027\;[-0.087,0.140]$ \\
\methodc{}, 70 $-$ 44 & $-0.043\;[-0.096,0.006]$ & $-0.031\;[-0.058,-0.003]$ & $-0.083\;[-0.224,0.059]$ \\
\bottomrule
\end{tabular}
\end{center}
After adjustment across suites, \methodc{} improves on the default
throughout and on both generators on C-IHDP. All six point estimates
favour \method{} over the generators, but none of those six differences
survives adjustment. The last two rows compare risks directly because
the best candidate can change when the library expands. None of these
cross-library differences survives adjustment.

\paragraph{Simulation budget.}
For the 70 candidates we partition each generator's 80 simulations into
eight consecutive blocks of ten. We use the first one, two or five per
block, the last five per block, or all ten. The table gives normalized
regret and the percentage of designs where the two sets of 40 select
different candidates. The halves share the generator fit.
\begin{center}\small
\begin{tabular}{@{}llrrrrrr@{}}\toprule
Generator & Suite & 8 & 16 & 40 (first) & 40 (last) & 80 & Different \\
\midrule
Mean & Synthetic & 0.673 & 0.551 & 0.530 & 0.565 & 0.507 & 66.0\% \\
 & ACIC & 56.973 & 56.527 & 0.883 & 0.893 & 0.826 & 76.4\% \\
 & C-IHDP & 21.058 & 1.017 & 0.838 & 0.881 & 0.887 & 83.0\% \\
\midrule
Targeted & Synthetic & 0.697 & 0.639 & 0.623 & 0.717 & 0.578 & 68.5\% \\
 & ACIC & 56.958 & 1.561 & 0.916 & 0.892 & 0.822 & 80.7\% \\
 & C-IHDP & 1.200 & 1.107 & 0.922 & 0.977 & 0.885 & 80.0\% \\
\bottomrule\end{tabular}
\end{center}
The two halves often select different estimators even when their
average regrets are close. These comparisons do not establish convergence
at 80 simulations.

\paragraph{Pseudo-inverse cutoff.} Cutoffs $10^{-10}$ and $10^{-8}$ change $14\%$
and $27\%$ of \method{}'s ACIC selections, with no consistent effect on regret
($0.583$, $0.598$ vs $0.618$). \methodc{} keeps $97\%$ and $90\%$ of its
selections.

\FloatBarrier
\subsection{Numerical Checks}
\label{app:numerics}
\pdfbookmark[1]{F.8  Numerical checks}{guide-numerics}

\begin{itemize}[leftmargin=*,itemsep=1pt]
  \item \textbf{Affine forms.} On the held-out and external data, the affine forms of the 44
  exact candidates reproduce the stored estimates to at most
  $1.1\times10^{-12}$ (Kang--Schafer; synthetic $5.3\times10^{-15}$, Hahn et
  al.\ $2.5\times10^{-14}$). On ACIC and C-IHDP, the bias-correction
  regression of matching is nearly singular in one-hot columns and solved by a
  generalized inverse, with relative error at most about $2\times10^{-5}$.
  \item \textbf{Elastic net.} Five held-out experiments have KKT residuals above $10^{-2}$. They are flagged and kept.
  \item \textbf{Leakage.} Replacing every truth-dependent quantity with random
  numbers leaves all scores, $\thetapost$ and selections unchanged in all 760
synthetic and ACIC held-out experiments. Refitting candidates and affine forms in 24 experiments
  reproduces them exactly. The truth enters only the evaluation.
  \item \textbf{Duplicate rows.} Merging identical direct-regression rows instead
  of using the pseudo-inverse leaves all 760 synthetic and ACIC selections unchanged, with maximal
  relative difference in $\hat R$ of $3.1\times10^{-4}$.
  \item \textbf{Pointwise term.} Using only the diagonal of
  $\sum_a\hat\rho_aC_aC_a^\top$, or $\hat\rho=0$, changes \methodc{}'s
  ACIC regret by $+0.001$ $[-0.036,0.042]$ and $-0.040$ $[-0.098,0.018]$, though
  $16\%$--$27\%$ of ACIC selections change.
  \item \textbf{Theory.} The identities of \Cref{lem:fusion} hold up to
  $8.5\times10^{-7}$. \Cref{thm:regret}(a)(c) holds in all three comparisons
  for the 44 exact candidates in the 760 synthetic and ACIC experiments
  (analytic $b$, $V$), with CausalPFN and BART as outcome models. On selections with
  a positive root-risk gap, the median ratio of bound to gap is $2.6$--$2.9$ for
  the minimizer against the best candidate, $2.5$--$3.0$ for
  \methodc{} against the best candidate and $5.5$--$7.8$ against the
  default ($13$--$27$ such selections per outcome model and suite). The penalty term is zero in $81\%$--$95\%$ of the minimizer's selections.
  $\|G\|_\infty$ has median $80$--$4{,}000$ owing to near-singular directions,
  while $|(GC\delta)_j|$ is far smaller than $\|G\|_\infty\max_k|c_k^\top\delta|$.
  The threshold $T$ has median $1.0$--$1.6$ times $R_0$. On retention, $L/T$ has median $0.49$--$0.60$.
  \item \textbf{Size of the probability bound.}
  For \method{} with CausalPFN and 44 affine candidates, divide every term
  in \Cref{thm:regret-main} by $\sqrt{R_0}$. At $\alpha=0.05$ the median
  bound is $26.87$ and $35.99$ on the synthetic and ACIC suites
  (200 and 560 designs with known propensities), respectively. The median
  noise term $(S+\sigma_{j^\ast})/\sqrt{\alpha R_0}$ is $24.51$ and $33.42$,
  compared with $0.33$ and $0.32$ for the observed root-risk gap.
  This bound is loose on both suites. The preceding item concerns the
  deterministic bounds.
\end{itemize}

\FloatBarrier
\subsection{Cross-Fitting}
\label{app:cf}
\pdfbookmark[1]{F.9  Cross-fitting}{guide-cf}

We checked two-fold cross-fitting on 310 held-out experiments (ACIC settings 1,
41 and 71, replications 31--100; synthetic settings S03 and S07 on
data-generating processes 15--19, replications 1--10). These results do not replace the main ones. The second fold swaps training and evaluation samples
and retunes the nuisances. The cross-fitted estimate averages the two folds and
targets the full-sample ATE. \method{} averages the two folds' $\hat R$ (the
conservative variance is $(v^1+v^2)/4$), the generators average simulated errors, benchmark selection averages squared distances, Cui--Tchetgen Tchetgen use their two-fold criterion, and Super Learner and BART are fitted per fold. We
evaluate by single-draw error only and keep the strongest comparators, since the
others need 500--2{,}300 CPU seconds per experiment and fold.

\begin{table}[!htbp]
  \caption{Cross-fitting check: ratio of summed squared errors to always using AIPW / setting-normalized. Single split uses fold 1 only, with the evaluation-half ATE as truth; bold: best per column.}
  \label{tab:app-F1}
  \centering
  \small
  \setlength{\tabcolsep}{5pt}
  \begin{tabular}{@{}lcccc@{}}
    \toprule
    Method & Synth.: cross-fit & Synth.: single split & ACIC: cross-fit & ACIC: single split \\
    \midrule
    \methodc{} & 0.808 / 0.823 & 0.581 / 0.576 & 0.589 / 0.757 & 0.440 / 0.593 \\
    \method{} & 0.788 / 0.794 & 0.590 / 0.583 & \textbf{0.570 / 0.750} & \textbf{0.411 / 0.549} \\
    CausalPFN generator & 0.797 / 0.785 & 0.593 / 0.591 & 0.780 / 0.845 & 0.728 / 0.742 \\
    CausalPFN gen.-targeted & 0.893 / 0.887 & 0.630 / 0.636 & 0.933 / 0.903 & 0.781 / 0.797 \\
    Benchmark selection (CausalPFN) & 0.655 / 0.660 & 0.599 / 0.601 & 1.331 / 3.077 & 1.204 / 2.544 \\
    Cui--Tchetgen Tchetgen, AIPW grid & 1.058 / 1.026 & 1.118 / 1.104 & 1.061 / 1.005 & 1.478 / 1.914 \\
    Cui--Tchetgen Tchetgen, TMLE grid & 0.906 / 0.903 & 0.827 / 0.832 & 1.004 / 0.899 & 0.899 / 0.824 \\
    AIPW with Super Learner & 0.977 / 0.943 & 0.869 / 0.850 & 0.937 / 0.905 & 0.813 / 0.791 \\
    TMLE with Super Learner & 1.081 / 1.076 & 1.419 / 1.422 & 0.967 / 0.914 & 0.808 / 0.787 \\
    Always AIPW & 1 & 1 & 1 & 1 \\
    \emph{Always BART} & 0.683 / 0.687 & 0.610 / 0.606 & 1.020 / 0.814 & 1.105 / 0.856 \\
    \emph{Best fixed candidate in hindsight (infeasible)} & \textbf{0.642 / 0.642} & \textbf{0.550 / 0.542} & 0.934 / 0.834 & 0.852 / 0.750 \\
    \bottomrule
  \end{tabular}
\end{table}
\begin{table}[!htbp]
  \caption{Cross-fitting check: paired differences \methodc{} $-$ row (setting-normalized; negative favours \methodc{}), 95\% setting-stratified bootstrap intervals, unadjusted.}
  \label{tab:app-F2}
  \centering
  \small
  \setlength{\tabcolsep}{5pt}
  \begin{tabular}{@{}lcccc@{}}
    \toprule
    Method & Synth.: cross-fit & Synth.: single split & ACIC: cross-fit & ACIC: single split \\
    \midrule
    \method{} & \begin{tabular}[c]{@{}c@{}}+0.029\\{\scriptsize [−0.116, 0.131]}\end{tabular} & \begin{tabular}[c]{@{}c@{}}−0.007\\{\scriptsize [−0.149, 0.106]}\end{tabular} & \begin{tabular}[c]{@{}c@{}}+0.007\\{\scriptsize [−0.120, 0.117]}\end{tabular} & \begin{tabular}[c]{@{}c@{}}+0.045\\{\scriptsize [−0.087, 0.159]}\end{tabular} \\
    CausalPFN generator & \begin{tabular}[c]{@{}c@{}}+0.037\\{\scriptsize [−0.185, 0.217]}\end{tabular} & \begin{tabular}[c]{@{}c@{}}−0.015\\{\scriptsize [−0.220, 0.166]}\end{tabular} & \begin{tabular}[c]{@{}c@{}}−0.088\\{\scriptsize [−0.192, −0.005]}\end{tabular} & \begin{tabular}[c]{@{}c@{}}−0.148\\{\scriptsize [−0.265, −0.025]}\end{tabular} \\
    CausalPFN gen.-targeted & \begin{tabular}[c]{@{}c@{}}−0.065\\{\scriptsize [−0.286, 0.162]}\end{tabular} & \begin{tabular}[c]{@{}c@{}}−0.060\\{\scriptsize [−0.280, 0.168]}\end{tabular} & \begin{tabular}[c]{@{}c@{}}−0.146\\{\scriptsize [−0.238, −0.046]}\end{tabular} & \begin{tabular}[c]{@{}c@{}}−0.204\\{\scriptsize [−0.335, −0.072]}\end{tabular} \\
    Benchmark selection (CausalPFN) & \begin{tabular}[c]{@{}c@{}}\textbf{+0.163}\\{\scriptsize\bfseries [0.024, 0.320]}\end{tabular} & \begin{tabular}[c]{@{}c@{}}−0.025\\{\scriptsize [−0.201, 0.120]}\end{tabular} & \begin{tabular}[c]{@{}c@{}}−2.320\\{\scriptsize [−4.151, −1.332]}\end{tabular} & \begin{tabular}[c]{@{}c@{}}−1.950\\{\scriptsize [−3.585, −1.103]}\end{tabular} \\
    Cui--Tchetgen Tchetgen, AIPW grid & \begin{tabular}[c]{@{}c@{}}−0.204\\{\scriptsize [−0.542, 0.136]}\end{tabular} & \begin{tabular}[c]{@{}c@{}}−0.528\\{\scriptsize [−1.103, −0.152]}\end{tabular} & \begin{tabular}[c]{@{}c@{}}−0.248\\{\scriptsize [−0.395, −0.113]}\end{tabular} & \begin{tabular}[c]{@{}c@{}}−1.320\\{\scriptsize [−2.413, −0.602]}\end{tabular} \\
    Cui--Tchetgen Tchetgen, TMLE grid & \begin{tabular}[c]{@{}c@{}}−0.080\\{\scriptsize [−0.324, 0.193]}\end{tabular} & \begin{tabular}[c]{@{}c@{}}−0.256\\{\scriptsize [−0.512, −0.025]}\end{tabular} & \begin{tabular}[c]{@{}c@{}}−0.142\\{\scriptsize [−0.249, −0.034]}\end{tabular} & \begin{tabular}[c]{@{}c@{}}−0.231\\{\scriptsize [−0.372, −0.099]}\end{tabular} \\
    AIPW with Super Learner & \begin{tabular}[c]{@{}c@{}}−0.120\\{\scriptsize [−0.347, 0.208]}\end{tabular} & \begin{tabular}[c]{@{}c@{}}−0.274\\{\scriptsize [−0.526, 0.109]}\end{tabular} & \begin{tabular}[c]{@{}c@{}}−0.148\\{\scriptsize [−0.242, −0.039]}\end{tabular} & \begin{tabular}[c]{@{}c@{}}−0.198\\{\scriptsize [−0.298, −0.090]}\end{tabular} \\
    TMLE with Super Learner & \begin{tabular}[c]{@{}c@{}}−0.254\\{\scriptsize [−0.514, −0.004]}\end{tabular} & \begin{tabular}[c]{@{}c@{}}−0.846\\{\scriptsize [−1.429, −0.470]}\end{tabular} & \begin{tabular}[c]{@{}c@{}}−0.157\\{\scriptsize [−0.263, −0.030]}\end{tabular} & \begin{tabular}[c]{@{}c@{}}−0.194\\{\scriptsize [−0.288, −0.107]}\end{tabular} \\
    Always AIPW & \begin{tabular}[c]{@{}c@{}}−0.177\\{\scriptsize [−0.392, 0.139]}\end{tabular} & \begin{tabular}[c]{@{}c@{}}−0.424\\{\scriptsize [−0.596, −0.100]}\end{tabular} & \begin{tabular}[c]{@{}c@{}}−0.243\\{\scriptsize [−0.336, −0.147]}\end{tabular} & \begin{tabular}[c]{@{}c@{}}−0.407\\{\scriptsize [−0.525, −0.264]}\end{tabular} \\
    \emph{Always BART} & \begin{tabular}[c]{@{}c@{}}+0.136\\{\scriptsize [−0.010, 0.307]}\end{tabular} & \begin{tabular}[c]{@{}c@{}}−0.030\\{\scriptsize [−0.208, 0.123]}\end{tabular} & \begin{tabular}[c]{@{}c@{}}−0.057\\{\scriptsize [−0.919, 0.281]}\end{tabular} & \begin{tabular}[c]{@{}c@{}}−0.263\\{\scriptsize [−1.144, 0.123]}\end{tabular} \\
    \emph{Best fixed candidate in hindsight} & \begin{tabular}[c]{@{}c@{}}+0.180\\{\scriptsize [0.031, 0.374]}\end{tabular} & \begin{tabular}[c]{@{}c@{}}+0.034\\{\scriptsize [−0.151, 0.238]}\end{tabular} & \begin{tabular}[c]{@{}c@{}}−0.078\\{\scriptsize [−0.158, 0.022]}\end{tabular} & \begin{tabular}[c]{@{}c@{}}−0.157\\{\scriptsize [−0.266, −0.040]}\end{tabular} \\
    \bottomrule
  \end{tabular}
\end{table}
The Kendall $\tau$ between the orderings of the 12 methods under cross-fitting
and a single split is $0.727$ (synthetic) and $0.606$ (ACIC). On ACIC the
conclusions are unchanged: \method{} and \methodc{} rank first, and
\methodc{} is better than always using AIPW, both generators, both
Super Learners, both Cui--Tchetgen Tchetgen grids and benchmark selection. On the
synthetic suite the advantage disappears: \methodc{} $-$ always AIPW
moves from $-0.424$ to $-0.177$ (interval containing zero), benchmark selection
is better than \methodc{} ($+0.163$, $[0.024,0.320]$), and BART is nearly
so. The synthetic part has only 2 settings and 100 experiments, and the
comparisons are not adjusted for multiplicity.

\FloatBarrier
\FloatBarrier
\section{Results Across Outcome Models}
\label{app:crossfull}
\pdfbookmark[0]{G. Results across outcome models}{guide-crossfull}

\begin{figure*}[!htbp]
  \centering
  \IfFileExists{figures/fig4_forest_cross_outcome_model.pdf}{%
    \includegraphics[width=\textwidth]{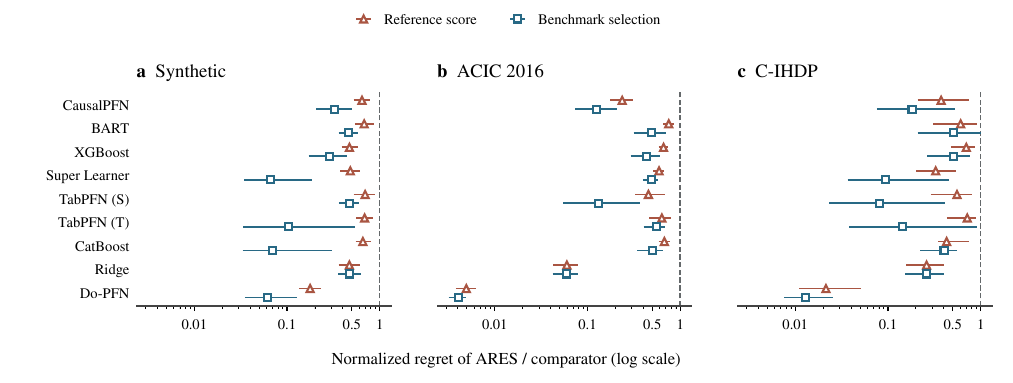}%
  }{%
    \fbox{\parbox[c][1.8in][c]{0.95\textwidth}{\centering
      Figure 4 placeholder (cross-outcome model forest plot)}}%
  }
  \caption{Normalized regret of \method{} divided by that of each benchmark rule
  built from the same outcome model, for nine outcome models on the three held-out suites
  (log scale; values below 1 favour \method{}; lines are 95\% bootstrap
  intervals). Triangles denote the reference score and squares denote benchmark selection.}
  \label{fig:cross}
\end{figure*}

\FloatBarrier
\subsection{Selection by Outcome Model and Use}
\pdfbookmark[1]{G.1  Selection by model and use}{guide-g1}

On C-IHDP, BART cannot be fitted in 2 experiments (one half of the training
sample has 24 treated units, fewer than the 25 covariates, and dbarts cannot
estimate the noise variance). Following the frozen settings, BART rows use the
other 98 experiments. Super Learner, TabPFN (T) and CatBoost on C-IHDP were run
later with the same settings.

\begingroup
\setlength{\intextsep}{7pt}
\setlength{\floatsep}{7pt}
\setlength{\textfloatsep}{7pt}
\begin{table}[!htbp]
  \caption{Outcome model $\times$ use on the held-out suites (normalized regret). Columns per suite: benchmark selection (Sel.), benchmark score (Score), \method{} and \methodc{} (Cons.); bold: smallest of the four. $^\dagger$: paired interval against always AIPW below zero; $^\ddagger$: above zero; no mark: no detected difference.}
  \label{tab:app-T13}
  \centering
  \footnotesize
  \setlength{\tabcolsep}{2pt}
  \begin{tabular}{@{}lcccccccccccc@{}}
    \toprule
    & \multicolumn{4}{c}{Synthetic} & \multicolumn{4}{c}{ACIC} & \multicolumn{4}{c}{C-IHDP} \\
    \cmidrule(lr){2-5}\cmidrule(lr){6-9}\cmidrule(lr){10-13}
    Outcome model & Sel. & Score & \method{} & Cons. & Sel. & Score & \method{} & Cons. & Sel. & Score & \method{} & Cons. \\
    \midrule
    \textbf{CausalPFN} & 1.394$^\ddagger$ & 0.700$^\dagger$ & \textbf{0.450}$^\dagger$ & 0.556$^\dagger$ & 4.928$^\ddagger$ & 2.612$^\ddagger$ & \textbf{0.618}$^\dagger$ & 0.677$^\dagger$ & 3.676$^\ddagger$ & 1.784$^\ddagger$ & 0.668 & \textbf{0.625}$^\dagger$ \\
    \textbf{BART} & 1.125$^\ddagger$ & 0.760 & \textbf{0.516}$^\dagger$ & 0.653$^\dagger$ & 1.295 & 0.840 & \textbf{0.632}$^\dagger$ & 0.757$^\dagger$ & 3.058$^\ddagger$ & 2.561$^\ddagger$ & 1.558 & \textbf{0.892} \\
    XGBoost & 2.148$^\ddagger$ & 1.297$^\ddagger$ & \textbf{0.611}$^\dagger$ & 0.725$^\dagger$ & 1.544$^\ddagger$ & 1.017 & \textbf{0.672}$^\dagger$ & 0.793$^\dagger$ & 3.053$^\ddagger$ & 2.236$^\ddagger$ & 1.565 & \textbf{0.900} \\
    Super Learner & 11.14$^\ddagger$ & 1.540$^\ddagger$ & \textbf{0.742}$^\dagger$ & 0.777$^\dagger$ & 1.315$^\ddagger$ & 1.091$^\ddagger$ & \textbf{0.646}$^\dagger$ & 0.771$^\dagger$ & 9.980$^\ddagger$ & 2.897$^\ddagger$ & 0.949 & \textbf{0.865} \\
    TabPFN (S) & 0.969 & 0.658$^\dagger$ & \textbf{0.458}$^\dagger$ & 0.546$^\dagger$ & 2.639$^\ddagger$ & 0.759 & \textbf{0.344}$^\dagger$ & 0.362$^\dagger$ & 14.90$^\ddagger$ & 2.169$^\ddagger$ & 1.205 & \textbf{0.779} \\
    TabPFN (T) & 4.941$^\ddagger$ & 0.746 & \textbf{0.513}$^\dagger$ & 0.636$^\dagger$ & 1.125 & 0.989 & \textbf{0.627}$^\dagger$ & 0.653$^\dagger$ & 9.364$^\ddagger$ & 1.888$^\ddagger$ & 1.353 & \textbf{0.723}$^\dagger$ \\
    CatBoost & 8.661$^\ddagger$ & 0.914 & \textbf{0.601}$^\dagger$ & 0.687$^\dagger$ & 1.240$^\ddagger$ & 0.916 & \textbf{0.618}$^\dagger$ & 0.697$^\dagger$ & 3.560$^\ddagger$ & 3.339$^\ddagger$ & 1.432 & \textbf{0.759}$^\dagger$ \\
    Ridge & 0.909 & 0.909 & \textbf{0.427}$^\dagger$ & 0.560$^\dagger$ & 18.01$^\ddagger$ & 18.01$^\ddagger$ & 1.080 & \textbf{0.996} & 5.170$^\ddagger$ & 5.170$^\ddagger$ & 1.348 & \textbf{0.821} \\
    Do-PFN & 7.228$^\ddagger$ & 2.506$^\ddagger$ & \textbf{0.445}$^\dagger$ & 0.554$^\dagger$ & 420.3$^\ddagger$ & 345.4$^\ddagger$ & 1.703$^\ddagger$ & \textbf{0.931} & 359.3$^\ddagger$ & 215.7$^\ddagger$ & 4.625$^\ddagger$ & \textbf{0.993} \\
    \emph{Always AIPW} & \multicolumn{4}{c}{0.939} & \multicolumn{4}{c}{0.911} & \multicolumn{4}{c}{0.854} \\
    \emph{CausalPFN generator} & \multicolumn{4}{c}{0.507} & \multicolumn{4}{c}{0.826} & \multicolumn{4}{c}{0.887} \\
    Oracle ($\bar m=m$, $U=0$, variance $\bar V$) & \multicolumn{4}{c}{0.001} & \multicolumn{4}{c}{0.011} & \multicolumn{4}{c}{0.187} \\
    \bottomrule
  \end{tabular}
\end{table}
\begin{table}[!htbp]
  \caption{Setting-normalized regret on the two external simulations. Cells and marks follow \Cref{tab:app-T13}.}
  \label{tab:app-T13b}
  \centering
  \footnotesize
  \setlength{\tabcolsep}{5pt}
  \begin{tabular}{@{}lcccccccc@{}}
    \toprule
    & \multicolumn{4}{c}{Hahn et al.} & \multicolumn{4}{c}{Kang--Schafer} \\
    \cmidrule(lr){2-5}\cmidrule(lr){6-9}
    Outcome model & Sel. & Score & \method{} & Cons. & Sel. & Score & \method{} & Cons. \\
    \midrule
    CausalPFN & 0.386$^\dagger$ & 0.173$^\dagger$ & \textbf{0.081}$^\dagger$ & 0.144$^\dagger$ & 0.042$^\dagger$ & 0.034$^\dagger$ & \textbf{0.032}$^\dagger$ & 0.033$^\dagger$ \\
    BART & 0.579$^\dagger$ & 0.433$^\dagger$ & \textbf{0.168}$^\dagger$ & 0.343$^\dagger$ & 0.415$^\dagger$ & 0.421$^\dagger$ & \textbf{0.273}$^\dagger$ & 0.382$^\dagger$ \\
    XGBoost & 1.139 & 1.013 & \textbf{0.349}$^\dagger$ & 0.506$^\dagger$ & 1.071 & 1.083 & \textbf{0.343}$^\dagger$ & 0.540$^\dagger$ \\
    Super Learner & 0.973 & 0.777 & \textbf{0.260}$^\dagger$ & 0.380$^\dagger$ & 0.796 & 0.839 & \textbf{0.182}$^\dagger$ & 0.369$^\dagger$ \\
    TabPFN (S) & 0.555 & 0.094$^\dagger$ & \textbf{0.051}$^\dagger$ & 0.100$^\dagger$ & \textbf{0.006}$^\dagger$ & \textbf{0.006}$^\dagger$ & \textbf{0.006}$^\dagger$ & \textbf{0.006}$^\dagger$ \\
    TabPFN (T) & 0.987 & 0.236$^\dagger$ & \textbf{0.103}$^\dagger$ & 0.274$^\dagger$ & 0.040$^\dagger$ & 0.034$^\dagger$ & \textbf{0.029}$^\dagger$ & 0.035$^\dagger$ \\
    CatBoost & 0.831 & 0.783 & \textbf{0.279}$^\dagger$ & 0.406$^\dagger$ & 0.714$^\dagger$ & 0.757 & \textbf{0.285}$^\dagger$ & 0.410$^\dagger$ \\
    Ridge & 1.076 & 1.076 & \textbf{0.239}$^\dagger$ & 0.482$^\dagger$ & 3.657$^\ddagger$ & 3.657$^\ddagger$ & \textbf{0.242}$^\dagger$ & 0.513$^\dagger$ \\
    Do-PFN & 0.560$^\dagger$ & 0.387$^\dagger$ & \textbf{0.069}$^\dagger$ & 0.162$^\dagger$ & 0.108$^\dagger$ & 0.101$^\dagger$ & \textbf{0.058}$^\dagger$ & 0.068$^\dagger$ \\
    \emph{Always AIPW} & \multicolumn{4}{c}{0.979} & \multicolumn{4}{c}{0.994} \\
    \emph{CausalPFN generator} & \multicolumn{4}{c}{0.489} & \multicolumn{4}{c}{0.013} \\
    \bottomrule
  \end{tabular}
\end{table}

\begin{table}[!htbp]
  \caption{Comparisons across outcome models, paired differences with 95\% intervals (10{,}000 multinomial bootstrap resamples; synthetic clustered by data-generating process, ACIC and C-IHDP resampling experiments). Negative values favour the first term.}
  \label{tab:app-T14}
  \centering
  \small
  \setlength{\tabcolsep}{5pt}
  \begin{tabular}{@{}lccc@{}}
    \toprule
    Comparison & Synthetic & ACIC & C-IHDP \\
    \midrule
    CausalPFN: \method{} $-$ ref.\ score & −0.250 [−0.342, −0.155] & −1.993 [−2.746, −1.492] & −1.115 [−2.007, −0.253] \\
    CausalPFN: cons.\ $-$ ref.\ score & −0.145 [−0.234, −0.050] & −1.935 [−2.720, −1.406] & −1.158 [−2.048, −0.285] \\
    BART: \method{} $-$ ref.\ score & −0.244 [−0.421, −0.111] & −0.209 [−0.319, −0.116] & −1.002 [−2.313, −0.180] \\
    BART: cons.\ $-$ ref.\ score & −0.107 [−0.297, 0.059] & −0.084 [−0.216, 0.028] & −1.668 [−2.943, −0.483] \\
    CausalPFN $-$ BART (ref.\ score) & −0.060 [−0.160, 0.033] & +1.771 [1.239, 2.536] & −0.757 [−2.065, 0.094] \\
    CausalPFN $-$ BART (\method{}) & −0.066 [−0.165, 0.068] & −0.013 [−0.157, 0.154] & −0.883 [−1.788, −0.062] \\
    CausalPFN $-$ BART (cons.) & −0.097 [−0.179, 0.019] & −0.080 [−0.200, 0.068] & −0.266 [−0.453, −0.065] \\
    \bottomrule
  \end{tabular}
\end{table}

\FloatBarrier
\endgroup
\clearpage
\subsection{Paired Differences with the Reference Rules}
\pdfbookmark[1]{G.2  Paired differences}{guide-g2}

\begingroup
\setlength{\intextsep}{5pt}
\renewcommand{\arraystretch}{0.92}
\begin{table}[ht]
\centering
\caption{Paired differences of setting-normalized relative regret, method $-$ benchmark rule (negative: the method is better), for the nine outcome models on the three held-out sets; cells are ``difference [95\% interval]'', intervals from 2{,}000 setting-stratified bootstrap resamples of experiments. Benchmark score uses Rothenh\"ausler's tie rule. $^\dagger$: interval excludes 0, but the Holm-corrected decision (36 comparisons per data set, defined after the analysis; $p$ values from 20{,}000 resamples) is no detected difference.}
\label{tab:cross-pairs}
\footnotesize
\setlength{\tabcolsep}{3pt}
\begin{tabular}{lllll}
\toprule
Outcome model & \method{} $-$ ref.\ selection & Conservative $-$ ref.\ selection & \method{} $-$ ref.\ score & Conservative $-$ ref.\ score \\
\midrule
\multicolumn{5}{l}{\textit{Synthetic ($n=200$)}} \\
CausalPFN & $-0.943$ {\scriptsize [$-1.740$, $-0.511$]} & $-0.838$ {\scriptsize [$-1.676$, $-0.410$]} & $-0.250$ {\scriptsize [$-0.375$, $-0.136$]} & $-0.145$ {\scriptsize [$-0.274$, $-0.017$]}$^\dagger$ \\
BART & $-0.608$ {\scriptsize [$-0.820$, $-0.428$]} & $-0.472$ {\scriptsize [$-0.673$, $-0.295$]} & $-0.244$ {\scriptsize [$-0.414$, $-0.084$]} & $-0.107$ {\scriptsize [$-0.282$, $0.061$]} \\
XGBoost & $-1.536$ {\scriptsize [$-2.964$, $-0.807$]} & $-1.423$ {\scriptsize [$-2.847$, $-0.694$]} & $-0.686$ {\scriptsize [$-0.903$, $-0.476$]} & $-0.572$ {\scriptsize [$-0.815$, $-0.360$]} \\
Super Learner & $-10.40$ {\scriptsize [$-19.81$, $-3.506$]} & $-10.36$ {\scriptsize [$-19.34$, $-3.266$]} & $-0.798$ {\scriptsize [$-1.229$, $-0.464$]} & $-0.764$ {\scriptsize [$-1.243$, $-0.392$]} \\
TabPFN (S) & $-0.511$ {\scriptsize [$-0.745$, $-0.336$]} & $-0.423$ {\scriptsize [$-0.662$, $-0.245$]} & $-0.200$ {\scriptsize [$-0.390$, $-0.057$]} & $-0.113$ {\scriptsize [$-0.316$, $0.042$]} \\
TabPFN (T) & $-4.428$ {\scriptsize [$-13.14$, $-0.486$]} & $-4.305$ {\scriptsize [$-12.63$, $-0.360$]} & $-0.234$ {\scriptsize [$-0.376$, $-0.104$]} & $-0.110$ {\scriptsize [$-0.281$, $0.039$]} \\
CatBoost & $-8.059$ {\scriptsize [$-18.09$, $-1.344$]} & $-7.974$ {\scriptsize [$-17.68$, $-1.284$]} & $-0.312$ {\scriptsize [$-0.467$, $-0.163$]} & $-0.227$ {\scriptsize [$-0.407$, $-0.047$]} \\
Ridge & $-0.481$ {\scriptsize [$-0.699$, $-0.287$]} & $-0.349$ {\scriptsize [$-0.609$, $-0.132$]} & $-0.481$ {\scriptsize [$-0.718$, $-0.296$]} & $-0.349$ {\scriptsize [$-0.620$, $-0.140$]} \\
Do-PFN & $-6.783$ {\scriptsize [$-12.30$, $-3.179$]} & $-6.674$ {\scriptsize [$-12.47$, $-3.051$]} & $-2.061$ {\scriptsize [$-2.688$, $-1.580$]} & $-1.952$ {\scriptsize [$-2.557$, $-1.483$]} \\
\midrule
\multicolumn{5}{l}{\textit{ACIC 2016 ($n=560$)}} \\
CausalPFN & $-4.310$ {\scriptsize [$-7.505$, $-2.292$]} & $-4.251$ {\scriptsize [$-7.443$, $-2.278$]} & $-1.993$ {\scriptsize [$-2.761$, $-1.469$]} & $-1.935$ {\scriptsize [$-2.714$, $-1.415$]} \\
BART & $-0.663$ {\scriptsize [$-1.334$, $-0.263$]} & $-0.538$ {\scriptsize [$-1.277$, $-0.131$]} & $-0.209$ {\scriptsize [$-0.321$, $-0.116$]} & $-0.084$ {\scriptsize [$-0.211$, $0.025$]} \\
XGBoost & $-0.872$ {\scriptsize [$-1.635$, $-0.448$]} & $-0.751$ {\scriptsize [$-1.509$, $-0.328$]} & $-0.345$ {\scriptsize [$-0.458$, $-0.258$]} & $-0.223$ {\scriptsize [$-0.353$, $-0.123$]} \\
Super Learner & $-0.669$ {\scriptsize [$-0.966$, $-0.492$]} & $-0.544$ {\scriptsize [$-0.852$, $-0.358$]} & $-0.445$ {\scriptsize [$-0.595$, $-0.340$]} & $-0.320$ {\scriptsize [$-0.476$, $-0.203$]} \\
TabPFN (S) & $-2.294$ {\scriptsize [$-5.717$, $-0.629$]} & $-2.277$ {\scriptsize [$-5.730$, $-0.562$]} & $-0.414$ {\scriptsize [$-0.630$, $-0.227$]} & $-0.397$ {\scriptsize [$-0.623$, $-0.241$]} \\
TabPFN (T) & $-0.498$ {\scriptsize [$-0.787$, $-0.310$]} & $-0.472$ {\scriptsize [$-0.773$, $-0.288$]} & $-0.363$ {\scriptsize [$-0.636$, $-0.175$]} & $-0.337$ {\scriptsize [$-0.609$, $-0.156$]} \\
CatBoost & $-0.623$ {\scriptsize [$-1.107$, $-0.351$]} & $-0.543$ {\scriptsize [$-1.065$, $-0.259$]} & $-0.299$ {\scriptsize [$-0.413$, $-0.206$]} & $-0.219$ {\scriptsize [$-0.338$, $-0.115$]} \\
Ridge & $-16.93$ {\scriptsize [$-23.37$, $-13.41$]} & $-17.02$ {\scriptsize [$-23.05$, $-13.49$]} & $-16.93$ {\scriptsize [$-22.85$, $-13.37$]} & $-17.02$ {\scriptsize [$-23.41$, $-13.30$]} \\
Do-PFN & $-418.6$ {\scriptsize [$-543.2$, $-343.7$]} & $-419.3$ {\scriptsize [$-549.1$, $-343.0$]} & $-343.7$ {\scriptsize [$-464.0$, $-276.2$]} & $-344.5$ {\scriptsize [$-458.8$, $-279.1$]} \\
\midrule
\multicolumn{5}{l}{\textit{C-IHDP ($n=100$; BART 98)}} \\
CausalPFN & $-3.008$ {\scriptsize [$-8.215$, $-0.682$]} & $-3.051$ {\scriptsize [$-8.369$, $-0.750$]} & $-1.115$ {\scriptsize [$-2.009$, $-0.253$]} & $-1.158$ {\scriptsize [$-2.092$, $-0.272$]} \\
BART & $-1.500$ {\scriptsize [$-3.614$, $-0.004$]}$^\dagger$ & $-2.166$ {\scriptsize [$-3.920$, $-0.887$]} & $-1.002$ {\scriptsize [$-2.231$, $-0.180$]} & $-1.668$ {\scriptsize [$-2.916$, $-0.488$]} \\
XGBoost & $-1.489$ {\scriptsize [$-2.971$, $-0.580$]} & $-2.153$ {\scriptsize [$-3.575$, $-1.045$]} & $-0.672$ {\scriptsize [$-1.195$, $-0.302$]} & $-1.336$ {\scriptsize [$-2.095$, $-0.480$]} \\
Super Learner & $-9.032$ {\scriptsize [$-22.81$, $-1.217$]} & $-9.115$ {\scriptsize [$-22.40$, $-1.384$]} & $-1.948$ {\scriptsize [$-3.043$, $-0.897$]} & $-2.032$ {\scriptsize [$-3.176$, $-0.993$]} \\
TabPFN (S) & $-13.69$ {\scriptsize [$-32.55$, $-1.782$]} & $-14.12$ {\scriptsize [$-34.10$, $-2.265$]} & $-0.965$ {\scriptsize [$-1.737$, $-0.402$]} & $-1.391$ {\scriptsize [$-2.299$, $-0.458$]} \\
TabPFN (T) & $-8.010$ {\scriptsize [$-21.39$, $-0.161$]}$^\dagger$ & $-8.640$ {\scriptsize [$-21.71$, $-0.972$]} & $-0.535$ {\scriptsize [$-1.093$, $-0.178$]} & $-1.165$ {\scriptsize [$-1.932$, $-0.376$]} \\
CatBoost & $-2.128$ {\scriptsize [$-3.511$, $-1.107$]} & $-2.802$ {\scriptsize [$-4.326$, $-1.290$]} & $-1.907$ {\scriptsize [$-3.990$, $-0.325$]} & $-2.580$ {\scriptsize [$-5.406$, $-0.361$]} \\
Ridge & $-3.822$ {\scriptsize [$-6.513$, $-1.144$]} & $-4.349$ {\scriptsize [$-7.633$, $-1.085$]} & $-3.822$ {\scriptsize [$-6.639$, $-1.130$]} & $-4.349$ {\scriptsize [$-7.825$, $-1.043$]} \\
Do-PFN & $-354.7$ {\scriptsize [$-519.5$, $-179.7$]} & $-358.4$ {\scriptsize [$-520.9$, $-197.2$]} & $-211.1$ {\scriptsize [$-350.4$, $-96.16$]} & $-214.7$ {\scriptsize [$-342.2$, $-96.05$]} \\
\bottomrule
\end{tabular}
\end{table}

\FloatBarrier

\subsection{Location Errors}
\pdfbookmark[1]{G.3  Location errors}{guide-g3}

\begin{table}[!htbp]
  \renewcommand{\arraystretch}{0.89}
  \caption{Location errors for all outcome models: $\thetapost$ / outcome model's ATE $\thetaE$ (summed squared error over summed $R_0$). In parentheses, the verdict for $\thetapost-\thetaE$; ``better'' means the posterior location is more accurate. n.d.: no detected difference.}
  \label{tab:app-T5b}
  \centering
  \footnotesize
  \setlength{\tabcolsep}{5pt}
  \begin{tabular}{@{}lccccc@{}}
    \toprule
    Outcome model & Synthetic & ACIC & C-IHDP & Hahn et al. & Kang--Schafer \\
    \midrule
    CausalPFN & \begin{tabular}[c]{@{}c@{}}0.520 / 0.682\\{\scriptsize (better)}\end{tabular} & \begin{tabular}[c]{@{}c@{}}0.362 / 0.817\\{\scriptsize (better)}\end{tabular} & \begin{tabular}[c]{@{}c@{}}0.690 / 1.005\\{\scriptsize (better)}\end{tabular} & \begin{tabular}[c]{@{}c@{}}0.041 / 0.073\\{\scriptsize (better)}\end{tabular} & \begin{tabular}[c]{@{}c@{}}0.037 / 0.049\\{\scriptsize (better)}\end{tabular} \\
    BART & \begin{tabular}[c]{@{}c@{}}0.544 / 0.822\\{\scriptsize (better)}\end{tabular} & \begin{tabular}[c]{@{}c@{}}0.886 / 0.956\\{\scriptsize (better)}\end{tabular} & \begin{tabular}[c]{@{}c@{}}1.626 / 2.512\\{\scriptsize (n.d.)}\end{tabular} & \begin{tabular}[c]{@{}c@{}}0.085 / 0.212\\{\scriptsize (better)}\end{tabular} & \begin{tabular}[c]{@{}c@{}}0.271 / 0.421\\{\scriptsize (better)}\end{tabular} \\
    XGBoost & \begin{tabular}[c]{@{}c@{}}0.740 / 1.557\\{\scriptsize (better)}\end{tabular} & \begin{tabular}[c]{@{}c@{}}0.866 / 1.053\\{\scriptsize (better)}\end{tabular} & \begin{tabular}[c]{@{}c@{}}1.370 / 2.357\\{\scriptsize (better)}\end{tabular} & \begin{tabular}[c]{@{}c@{}}0.146 / 0.515\\{\scriptsize (better)}\end{tabular} & \begin{tabular}[c]{@{}c@{}}0.354 / 1.067\\{\scriptsize (better)}\end{tabular} \\
    Super Learner & \begin{tabular}[c]{@{}c@{}}0.777 / 1.455\\{\scriptsize (better)}\end{tabular} & \begin{tabular}[c]{@{}c@{}}0.806 / 1.105\\{\scriptsize (better)}\end{tabular} & \begin{tabular}[c]{@{}c@{}}1.332 / 2.180\\{\scriptsize (better)}\end{tabular} & \begin{tabular}[c]{@{}c@{}}0.155 / 0.575\\{\scriptsize (better)}\end{tabular} & \begin{tabular}[c]{@{}c@{}}0.205 / 0.799\\{\scriptsize (better)}\end{tabular} \\
    TabPFN (S) & \begin{tabular}[c]{@{}c@{}}0.452 / 0.556\\{\scriptsize (better)}\end{tabular} & \begin{tabular}[c]{@{}c@{}}0.149 / 0.265\\{\scriptsize (better)}\end{tabular} & \begin{tabular}[c]{@{}c@{}}1.185 / 2.728\\{\scriptsize (better)}\end{tabular} & \begin{tabular}[c]{@{}c@{}}0.027 / 0.042\\{\scriptsize (better)}\end{tabular} & \begin{tabular}[c]{@{}c@{}}0.005 / 0.003\\{\scriptsize (worse)}\end{tabular} \\
    TabPFN (T) & \begin{tabular}[c]{@{}c@{}}0.614 / 0.754\\{\scriptsize (better)}\end{tabular} & \begin{tabular}[c]{@{}c@{}}0.473 / 0.558\\{\scriptsize (better)}\end{tabular} & \begin{tabular}[c]{@{}c@{}}0.804 / 1.465\\{\scriptsize (better)}\end{tabular} & \begin{tabular}[c]{@{}c@{}}0.051 / 0.091\\{\scriptsize (better)}\end{tabular} & \begin{tabular}[c]{@{}c@{}}0.038 / 0.047\\{\scriptsize (better)}\end{tabular} \\
    CatBoost & \begin{tabular}[c]{@{}c@{}}0.677 / 1.002\\{\scriptsize (better)}\end{tabular} & \begin{tabular}[c]{@{}c@{}}0.723 / 0.883\\{\scriptsize (better)}\end{tabular} & \begin{tabular}[c]{@{}c@{}}0.975 / 3.241\\{\scriptsize (better)}\end{tabular} & \begin{tabular}[c]{@{}c@{}}0.141 / 0.468\\{\scriptsize (better)}\end{tabular} & \begin{tabular}[c]{@{}c@{}}0.275 / 0.720\\{\scriptsize (better)}\end{tabular} \\
    Ridge & \begin{tabular}[c]{@{}c@{}}0.501 / 0.932\\{\scriptsize (better)}\end{tabular} & \begin{tabular}[c]{@{}c@{}}0.829 / 5.458\\{\scriptsize (better)}\end{tabular} & \begin{tabular}[c]{@{}c@{}}1.158 / 5.316\\{\scriptsize (better)}\end{tabular} & \begin{tabular}[c]{@{}c@{}}0.211 / 1.160\\{\scriptsize (better)}\end{tabular} & \begin{tabular}[c]{@{}c@{}}0.239 / 3.663\\{\scriptsize (better)}\end{tabular} \\
    Do-PFN & \begin{tabular}[c]{@{}c@{}}0.496 / 3.872\\{\scriptsize (better)}\end{tabular} & \begin{tabular}[c]{@{}c@{}}1.332 / 152.5\\{\scriptsize (better)}\end{tabular} & \begin{tabular}[c]{@{}c@{}}6.588 / 411.5\\{\scriptsize (better)}\end{tabular} & \begin{tabular}[c]{@{}c@{}}0.048 / 0.222\\{\scriptsize (better)}\end{tabular} & \begin{tabular}[c]{@{}c@{}}0.075 / 0.109\\{\scriptsize (better)}\end{tabular} \\
    \bottomrule
  \end{tabular}
\end{table}

The posterior location $\thetapost$ is significantly more accurate than the model's ATE in 43 of 45 comparisons.
We detect no difference for BART on C-IHDP and higher error for TabPFN (S) on Kang--Schafer.

\FloatBarrier
\endgroup
\subsection{Posterior Updates Across Models and Alternative Metrics on ACIC}
\pdfbookmark[1]{G.4  Posterior updates and ACIC metrics}{guide-g4}

The two tables below give the posterior update with $U$ held fixed for every
outcome model (\Cref{tab:x4}) and four aggregation metrics on ACIC for every
outcome model and use (\Cref{tab:x8-acic}). C-IHDP uses 98 experiments for BART.

\begin{table}[!htbp]
\centering
\caption{Posterior update with $U$ held fixed, all outcome models (normalized regret; each cell 44 / 70 candidates). Prior only: $\hat b_j^2+U_{jj}+\bar V_{jj}$; the last two columns are \method{} $-$ prior only (negative: the update lowers regret), 10{,}000 resamples, synthetic clustered by data-generating process; Holm within the 18 comparisons of each data set in parentheses.}
\label{tab:x4}
\scriptsize
\setlength{\tabcolsep}{3pt}
\begin{tabular}{@{}lccccc@{}}
\toprule
Outcome model & Prior only & \method{} & \methodc{} & \method{} $-$ prior (44) & \method{} $-$ prior (70) \\
\midrule
\multicolumn{6}{l}{\textit{Synthetic}} \\
CausalPFN & 0.599 / 0.566 & 0.480 / 0.450 & 0.597 / 0.556 & $-$0.119 [$-$0.199, $-$0.031] better (n.d.) & $-$0.115 [$-$0.222, 0.011] n.d. (n.d.) \\
BART & 0.744 / 0.654 & 0.456 / 0.516 & 0.660 / 0.653 & $-$0.288 [$-$0.416, $-$0.192] better (better) & $-$0.138 [$-$0.266, $-$0.043] better (better) \\
XGBoost & 0.798 / 0.764 & 0.617 / 0.611 & 0.726 / 0.725 & $-$0.180 [$-$0.336, $-$0.040] better (n.d.) & $-$0.153 [$-$0.297, $-$0.002] better (n.d.) \\
Super Learner & 0.874 / 0.834 & 0.719 / 0.742 & 0.773 / 0.777 & $-$0.155 [$-$0.412, 0.068] n.d. (n.d.) & $-$0.091 [$-$0.337, 0.126] n.d. (n.d.) \\
TabPFN (S) & 0.564 / 0.532 & 0.454 / 0.458 & 0.547 / 0.546 & $-$0.110 [$-$0.214, $-$0.021] better (n.d.) & $-$0.073 [$-$0.182, 0.021] n.d. (n.d.) \\
TabPFN (T) & 0.671 / 0.571 & 0.539 / 0.513 & 0.666 / 0.636 & $-$0.132 [$-$0.265, $-$0.020] better (n.d.) & $-$0.059 [$-$0.153, 0.031] n.d. (n.d.) \\
CatBoost & 0.779 / 0.729 & 0.594 / 0.601 & 0.693 / 0.687 & $-$0.185 [$-$0.334, $-$0.069] better (better) & $-$0.128 [$-$0.242, $-$0.031] better (n.d.) \\
Ridge & 0.761 / 0.715 & 0.437 / 0.427 & 0.580 / 0.560 & $-$0.324 [$-$0.469, $-$0.208] better (better) & $-$0.288 [$-$0.419, $-$0.178] better (better) \\
Do-PFN & 0.719 / 0.680 & 0.476 / 0.445 & 0.575 / 0.554 & $-$0.243 [$-$0.369, $-$0.125] better (better) & $-$0.235 [$-$0.348, $-$0.151] better (better) \\
\midrule
\multicolumn{6}{l}{\textit{ACIC 2016}} \\
CausalPFN & 1.089 / 0.957 & 0.640 / 0.618 & 0.694 / 0.677 & $-$0.449 [$-$0.800, $-$0.199] better (better) & $-$0.339 [$-$0.606, $-$0.129] better (better) \\
BART & 0.748 / 0.700 & 0.613 / 0.632 & 0.763 / 0.757 & $-$0.135 [$-$0.202, $-$0.071] better (better) & $-$0.068 [$-$0.130, $-$0.002] better (n.d.) \\
XGBoost & 0.791 / 0.745 & 0.698 / 0.672 & 0.796 / 0.793 & $-$0.093 [$-$0.175, $-$0.010] better (n.d.) & $-$0.074 [$-$0.154, 0.006] n.d. (n.d.) \\
Super Learner & 0.799 / 0.735 & 0.690 / 0.646 & 0.821 / 0.771 & $-$0.109 [$-$0.203, $-$0.012] better (n.d.) & $-$0.090 [$-$0.187, 0.000] n.d. (n.d.) \\
TabPFN (S) & 0.413 / 0.388 & 0.350 / 0.344 & 0.355 / 0.362 & $-$0.063 [$-$0.127, $-$0.002] better (n.d.) & $-$0.044 [$-$0.133, 0.096] n.d. (n.d.) \\
TabPFN (T) & 0.736 / 0.710 & 0.631 / 0.627 & 0.629 / 0.653 & $-$0.105 [$-$0.197, $-$0.022] better (n.d.) & $-$0.083 [$-$0.164, $-$0.006] better (n.d.) \\
CatBoost & 0.764 / 0.684 & 0.633 / 0.618 & 0.725 / 0.697 & $-$0.131 [$-$0.242, $-$0.003] better (n.d.) & $-$0.066 [$-$0.150, 0.036] n.d. (n.d.) \\
Ridge & 4.424 / 4.212 & 1.064 / 1.080 & 0.961 / 0.996 & $-$3.360 [$-$4.545, $-$2.617] better (better) & $-$3.132 [$-$4.233, $-$2.451] better (better) \\
Do-PFN & 4.011 / 3.674 & 1.670 / 1.703 & 0.918 / 0.931 & $-$2.341 [$-$3.457, $-$1.620] better (better) & $-$1.971 [$-$3.040, $-$1.252] better (better) \\
\midrule
\multicolumn{6}{l}{\textit{C-IHDP}} \\
CausalPFN & 0.781 / 0.718 & 0.626 / 0.668 & 0.692 / 0.625 & $-$0.155 [$-$0.451, 0.125] n.d. (n.d.) & $-$0.049 [$-$0.325, 0.221] n.d. (n.d.) \\
BART & 0.862 / 0.912 & 1.502 / 1.558 & 0.875 / 0.892 & +0.640 [$-$0.180, 1.549] n.d. (n.d.) & +0.646 [$-$0.196, 1.576] n.d. (n.d.) \\
XGBoost & 1.140 / 0.880 & 1.711 / 1.565 & 0.869 / 0.900 & +0.572 [$-$0.257, 1.392] n.d. (n.d.) & +0.685 [$-$0.135, 1.613] n.d. (n.d.) \\
Super Learner & 1.135 / 0.815 & 1.600 / 0.949 & 0.859 / 0.865 & +0.465 [$-$0.284, 1.189] n.d. (n.d.) & +0.133 [$-$0.208, 0.576] n.d. (n.d.) \\
TabPFN (S) & 0.963 / 0.772 & 1.274 / 1.205 & 0.791 / 0.779 & +0.310 [$-$0.449, 1.183] n.d. (n.d.) & +0.433 [$-$0.243, 1.260] n.d. (n.d.) \\
TabPFN (T) & 0.720 / 0.759 & 1.340 / 1.353 & 0.723 / 0.723 & +0.620 [$-$0.195, 1.620] n.d. (n.d.) & +0.594 [$-$0.199, 1.550] n.d. (n.d.) \\
CatBoost & 1.149 / 0.828 & 1.616 / 1.432 & 0.802 / 0.759 & +0.467 [$-$0.520, 1.476] n.d. (n.d.) & +0.605 [$-$0.193, 1.556] n.d. (n.d.) \\
Ridge & 0.757 / 0.853 & 1.432 / 1.348 & 0.819 / 0.821 & +0.675 [$-$0.208, 1.691] n.d. (n.d.) & +0.495 [$-$0.317, 1.455] n.d. (n.d.) \\
Do-PFN & 9.089 / 8.380 & 5.787 / 4.625 & 0.977 / 0.993 & $-$3.302 [$-$9.311, 2.247] n.d. (n.d.) & $-$3.754 [$-$10.07, 1.822] n.d. (n.d.) \\
\bottomrule
\end{tabular}
\end{table}

\begin{table}[!htbp]
\centering
\caption{ACIC 2016: four aggregation metrics for every outcome model and use (setting-normalized / ratio of sums / per experiment / ratio of summed squared error). For reporting the outcome model's ATE the first three use $(\bar\theta_E-\theta)^2-\min_j R_j$ and the last $(\bar\theta_E-\theta)^2$.}
\label{tab:x8-acic}
\scriptsize
\setlength{\tabcolsep}{3pt}
\begin{tabular}{@{}lccccc@{}}
\toprule
Outcome model & Ref.\ selection & Ref.\ score & Reporting ATE & \method{} & \methodc{} \\
\midrule
CausalPFN & 4.928 / 1.274 / 12.41 / 0.826 & 2.612 / 0.776 / 5.485 / 0.836 & 2.589 / 0.774 / 5.479 / 0.837 & 0.618 / 0.302 / 1.062 / 0.351 & 0.677 / 0.335 / 0.870 / 0.385 \\
BART & 1.295 / 1.066 / 2.117 / 0.979 & 0.840 / 0.924 / 1.177 / 0.990 & 0.795 / 0.913 / 1.168 / 0.979 & 0.632 / 0.836 / 0.868 / 0.894 & 0.757 / 0.886 / 0.852 / 0.923 \\
XGBoost & 1.544 / 1.223 / 3.324 / 1.078 & 1.017 / 1.029 / 1.683 / 1.098 & 0.996 / 1.010 / 1.593 / 1.078 & 0.672 / 0.809 / 0.771 / 0.862 & 0.793 / 0.909 / 0.806 / 0.952 \\
Super Learner & 1.315 / 1.198 / 3.248 / 1.133 & 1.091 / 1.084 / 1.904 / 1.155 & 1.101 / 1.062 / 1.912 / 1.132 & 0.646 / 0.773 / 0.826 / 0.824 & 0.771 / 0.846 / 0.811 / 0.889 \\
TabPFN (S) & 2.639 / 0.669 / 6.577 / 0.276 & 0.759 / 0.222 / 1.770 / 0.268 & 0.787 / 0.222 / 1.781 / 0.271 & 0.344 / 0.163 / 0.643 / 0.209 & 0.362 / 0.139 / 0.629 / 0.181 \\
TabPFN (T) & 1.125 / 0.622 / 2.335 / 0.579 & 0.989 / 0.547 / 1.763 / 0.596 & 0.906 / 0.515 / 1.594 / 0.572 & 0.627 / 0.447 / 0.668 / 0.495 & 0.653 / 0.455 / 0.727 / 0.501 \\
CatBoost & 1.240 / 1.047 / 3.362 / 0.909 & 0.916 / 0.890 / 1.582 / 0.945 & 0.860 / 0.840 / 1.398 / 0.905 & 0.618 / 0.689 / 0.731 / 0.743 & 0.697 / 0.752 / 0.784 / 0.794 \\
Ridge & 18.01 / 5.415 / 51.23 / 5.591 & 18.01 / 5.415 / 51.23 / 5.591 & 18.01 / 5.415 / 51.23 / 5.591 & 1.080 / 0.782 / 1.678 / 0.848 & 0.996 / 0.799 / 0.982 / 0.840 \\
Do-PFN & 420.3 / 109.7 / 1212.7 / 101.2 & 345.4 / 91.84 / 1044.2 / 86.98 & 590.0 / 152.5 / 1714.3 / 156.2 & 1.703 / 1.268 / 3.063 / 1.338 & 0.931 / 0.947 / 0.892 / 0.986 \\
\bottomrule
\end{tabular}
\end{table}

\end{document}